\documentclass{article} 
\usepackage{iclr2027_conference,times}

\usepackage{amsmath,amsfonts,bm}

\def\eqref#1{equation~\ref{#1}}

\def\1{\bm{1}}

\DeclareMathAlphabet{\mathsfit}{\encodingdefault}{\sfdefault}{m}{sl}
\SetMathAlphabet{\mathsfit}{bold}{\encodingdefault}{\sfdefault}{bx}{n}

\usepackage{url}            
\usepackage{fontawesome5}   
\usepackage{booktabs}       
\usepackage{amsfonts}       
\usepackage{nicefrac}       
\usepackage{microtype}      
\usepackage{xcolor}         

\usepackage{xspace}
\usepackage{color}
\usepackage{amssymb}
\usepackage{amsmath}
\usepackage{multirow}
\usepackage{colortbl}
\usepackage{makecell,array}
\usepackage{enumitem}
\usepackage{graphicx}
\usepackage{caption}
\usepackage{wrapfig}
\usepackage[most]{tcolorbox}
\usepackage{tikz}
\usepackage{titletoc}
\usepackage{tabularx}

\usepackage{subcaption}
\definecolor{cvprblue}{RGB}{94,84,185}

\definecolor{tableblue}{RGB}{220,235,249}    
\definecolor{tablepurple}{RGB}{228,229,247}  
\definecolor{tablerose}{RGB}{243,225,235}  
\definecolor{tablegray}{RGB}{242,242,242}

\definecolor{textblue}{RGB}{105,145,181}    
\definecolor{textpurple}{RGB}{119,121,168}  
\definecolor{textrose}{RGB}{170,112,142}    
\definecolor{textgray}{RGB}{80,80,80}

\definecolor{gainblue}{RGB}{66,82,160}

\definecolor{TaskA}{HTML}{D7E8FB}
\definecolor{TaskB}{HTML}{DEE1F6}
\definecolor{TaskC}{HTML}{E6E0F4}
\definecolor{TaskD}{HTML}{F0DEF4}
\definecolor{TaskE}{HTML}{F8D9EB}

\definecolor{TaskAText}{HTML}{3C576E}
\definecolor{TaskBText}{HTML}{475468}
\definecolor{TaskCText}{HTML}{544C61}
\definecolor{TaskDText}{HTML}{634A57}
\definecolor{TaskEText}{HTML}{704552}

\definecolor{TaskDEMid}{HTML}{F5DDE7}
\definecolor{TaskDEMidText}{HTML}{7C5463}

\usepackage[colorlinks=true,
            citecolor=cvprblue,
            linkcolor=cvprblue,
            urlcolor=cvprblue]{hyperref}

\definecolor{ContinueColor}{HTML}{3C3CA3}
\definecolor{StopColor}{HTML}{AC3D5C}

\newcommand{\cont}[1]{\textit{\textcolor{ContinueColor}{#1}}}
\newcommand{\stopc}[1]{\textit{\textcolor{StopColor}{#1}}}

\ExplSyntaxOn
\NewDocumentCommand{\gradienttext}{mmm}
 {
  \stream_gradient:nnn { #1 } { #2 } { #3 }
 }
\cs_new_protected:Nn \stream_gradient:nnn
 {
  \tl_set:Nn \l_tmpa_tl { #1 }
  \int_zero:N \l_tmpa_int
  \int_set:Nn \l_tmpb_int { \tl_count:N \l_tmpa_tl }
  \tl_map_inline:Nn \l_tmpa_tl
   {
    \int_incr:N \l_tmpa_int
    \fp_set:Nn \l_tmpa_fp
      { 100 * (\l_tmpa_int - 1) / (\l_tmpb_int - 1) }
    \textcolor{
      #3 ! \fp_to_decimal:N \l_tmpa_fp ! #2
    }{##1}
   }
 }

\int_new:N \l_stream_mid_int
\NewDocumentCommand{\streamurltext}{m}
 {
  \int_set:Nn \l_stream_mid_int { \tl_count:n {#1} / 2 }
  \exp_args:Ne \gradienttext
    { \tl_range:nnn {#1} {1} {\l_stream_mid_int} } {StreamBlue} {StreamLightBlue}
  \exp_args:Ne \gradienttext
    { \tl_range:nnn {#1} {\l_stream_mid_int + 1} {-1} } {StreamLightPink} {StreamRed}
 }
\ExplSyntaxOff

\newcommand{\streamlink}[3]{%
  \makebox[\dimexpr\textwidth-2\tabcolsep\relax][c]{%
    \href{#3}{%
      \textcolor{black}{#1\hspace{0.4em}\textbf{#2:  }}%
      {\normalfont\fontfamily{lmtt}\selectfont\streamurltext{#3}}%
    }%
  }%
}

\DeclareRobustCommand{\streamrefinetitle}{%
    \kern-0.60em%
    \raisebox{-0.25\height}{
      \includegraphics[height=1.6em]{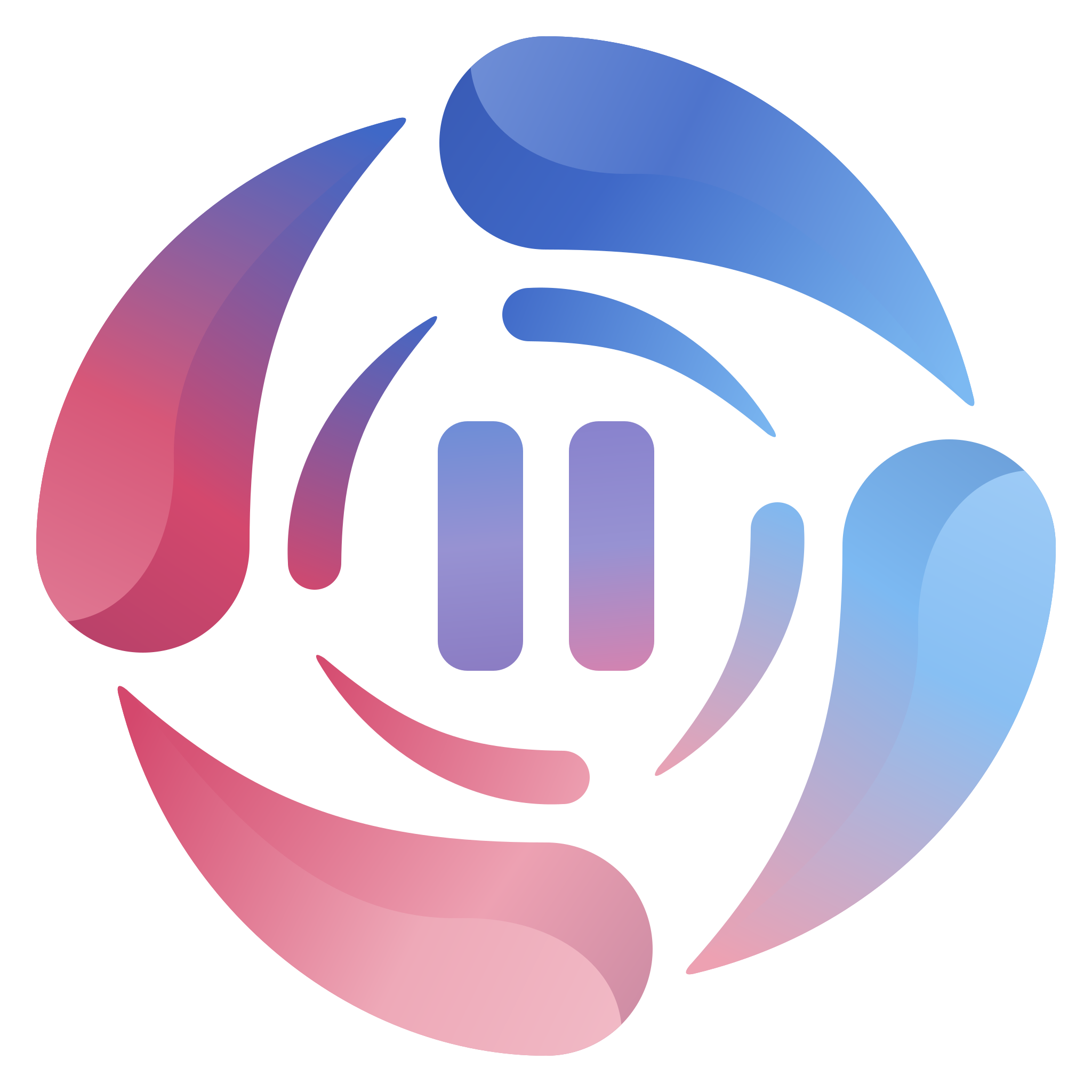}
    }%
    \kern-0.35em%
  \texorpdfstring{%
  \scalebox{1.10}{
    \textbf{%
      \gradienttext{Stream}{StreamBlue}{StreamLightBlue}%
      \gradienttext{Refine}{StreamLightPink}{StreamRed}%
    }%
    }
  }{StreamRefine}%
}

\DeclareRobustCommand{\streamrefinecolor}{%
  \texorpdfstring{%
    \textbf{%
      \gradienttext{Stream}{StreamBlue}{StreamLightBlue}%
      \gradienttext{Refine}{StreamLightPink}{StreamRed}%
    }%
  }{StreamRefine}%
}

\newcommand{\streamrefine}{\textbf{\texttt{StreamRefine}}\xspace}

\newcommand{\pcolor}[2]{%
  \raisebox{0.65ex}{%
    \makebox[0pt][l]{\textcolor{#1}{\scriptsize #2}}%
  }%
}

\newcommand{\stdcolor}[2]{%
  \raisebox{-0.30ex}{%
    \textcolor{#1}{\scriptsize $\pm$#2}%
  }%
}

\newcommand{\statcellblue}[3]{%
  #1\hspace{0.20em}\pcolor{textblue}{#2}\stdcolor{textblue}{#3}%
}

\newcommand{\statcellpurple}[3]{%
  #1\hspace{0.20em}\pcolor{textpurple}{#2}\stdcolor{textpurple}{#3}%
}

\newcommand{\statcellgray}[3]{%
  #1\hspace{0.20em}\pcolor{textgray}{#2}\stdcolor{textgray}{#3}%
}

\newcommand{\ourcellrose}[2]{%
  #1\hspace{0.20em}\stdcolor{textrose}{#2}%
}

\newcommand{\seedcellblue}[2]{%
  #1\hspace{0.20em}\stdcolor{textblue}{#2}%
}

\newcommand{\seedcellpurple}[2]{%
  #1\hspace{0.20em}\stdcolor{textpurple}{#2}%
}

\newcommand{\seedcellrose}[2]{%
  #1\hspace{0.20em}\stdcolor{textrose}{#2}%
}

\definecolor{StreamBandBaseBlue}{HTML}{436AC7}
\definecolor{StreamBandBaseLightBlue}{HTML}{79B3EE}
\definecolor{StreamBandBaseLightPink}{HTML}{EC9EB0}
\definecolor{StreamBandBaseRed}{HTML}{D04B70}

\definecolor{StreamBlue}{HTML}{3565DE}
\definecolor{StreamLightBlue}{HTML}{5DA6F8}
\definecolor{StreamLightPink}{HTML}{F888A5}
\definecolor{StreamRed}{HTML}{E1386A}

\pgfdeclarehorizontalshading{StreamGradient}{100bp}{
  color(0bp)=(StreamBlue);
  color(46bp)=(StreamLightBlue);
  color(54bp)=(StreamLightPink);
  color(100bp)=(StreamRed)
}

\colorlet{StreamPaleBlue}{StreamBlue!10!white}
\colorlet{StreamPaleLightBlue}{StreamLightBlue!15!white}
\colorlet{StreamPaleLightPink}{StreamLightPink!15!white}
\colorlet{StreamPaleRed}{StreamRed!10!white}

\pgfdeclarehorizontalshading{StreamBodyGradient}{100bp}{
  color(0bp)=(StreamPaleBlue);
  color(38bp)=(StreamPaleLightBlue);
  color(62bp)=(StreamPaleLightPink);
  color(100bp)=(StreamPaleRed)
}

\pgfdeclarehorizontalshading{StreamGradient}{100bp}{
  color(0bp)=(StreamBlue);
  color(44bp)=(StreamLightBlue);
  color(56bp)=(StreamLightPink);
  color(100bp)=(StreamRed)
}

\pgfdeclarehorizontalshading{StreamBodyGradient}{100bp}{
  color(0bp)=(StreamPaleBlue);
  color(46bp)=(StreamPaleLightBlue);
  color(54bp)=(StreamPaleLightPink);
  color(100bp)=(StreamPaleRed)
}

\colorlet{StreamBandBlue}{StreamBandBaseBlue!80!white}
\colorlet{StreamBandLightBlue}{StreamBandBaseLightBlue!80!white}
\colorlet{StreamBandLightPink}{StreamBandBaseLightPink!80!white}
\colorlet{StreamBandRed}{StreamBandBaseRed!80!white}

\pgfdeclarehorizontalshading{StreamBandGradient}{100bp}{
  color(0bp)=(StreamBandBlue);
  color(46bp)=(StreamBandLightBlue);
  color(54bp)=(StreamBandLightPink);
  color(100bp)=(StreamBandRed)
}

\newtcolorbox{streamhighlight}[1][Takeaway]{
  enhanced jigsaw,
  breakable,
  boxrule=0.6pt,
  arc=1.2mm,
  outer arc=1.2mm,
  boxsep=0pt,
  left=4mm,
  right=4mm,
  top=6.4mm,
  bottom=1.4mm,
  before skip=5pt,
  after skip=5pt,
  colframe=white,
  frame style={shading=StreamGradient},
  interior style={shading=StreamBodyGradient},
  overlay unbroken and first={
    \begin{scope}
      \clip[rounded corners=1.2mm]
        (frame.north west)
        rectangle
        (frame.south east);
    
      \shade[shading=StreamBandGradient]
        ([yshift=0.2pt]frame.north west)
        rectangle
        ([yshift=-4.8mm]frame.north east);
    \end{scope}
    \node[
      anchor=west,
      text=white,
      font=\bfseries\normalsize
    ] at ([xshift=3mm,yshift=-2.4mm]frame.north west)
      {#1};
  },
}

\newtcolorbox{streamhighlightplain}{
  enhanced jigsaw,
  breakable,
  boxrule=0.6pt,
  arc=1.2mm,
  outer arc=1.2mm,
  boxsep=0pt,
  left=4mm,
  right=4mm,
  top=1.8mm,
  bottom=1.8mm,
  before skip=5pt,
  after skip=5pt,
  colframe=white,
  frame style={shading=StreamGradient},
  interior style={shading=StreamBodyGradient},
}

\definecolor{StreamRQText}{HTML}{353535}

\newtcolorbox{streamrqbox}[3]{
  enhanced,
  breakable,
  width=\linewidth,
  boxrule=0.65pt,
  arc=1.2mm,
  outer arc=1.2mm,
  boxsep=0pt,
  left=2.6mm,
  right=2.6mm,
  top=1.2mm,
  bottom=1.2mm,
  lefttitle=3.0mm,
  righttitle=3.0mm,
  toptitle=0.8mm,
  bottomtitle=0.8mm,
  before skip=4pt,
  after skip=4pt,
  colframe=#1!64!white,
  colback=#1!4!white,
  colbacktitle=#1!36!white,
  titlerule=0pt,
  fonttitle=\footnotesize,
  fontupper=\small,
  title={
    \textcolor{#1!88!black}{\bfseries #2}
    \hspace{0.1em}
    \textcolor{StreamRQText}{\bfseries #3}
  },
}

\newenvironment{rqone}[1]
  {\begin{streamrqbox}{StreamBlue}{RQ1}{#1}}
  {\end{streamrqbox}}

\newenvironment{rqtwo}[1]
  {\begin{streamrqbox}{StreamLightBlue}{RQ2}{#1}}
  {\end{streamrqbox}}

\newenvironment{rqthree}[1]
  {\begin{streamrqbox}{StreamLightPink}{RQ3}{#1}}
  {\end{streamrqbox}}

\newenvironment{rqfour}[1]
  {\begin{streamrqbox}{StreamRed}{RQ4}{#1}}
  {\end{streamrqbox}}

\usepackage{pifont}
\newcommand{\cmark}{\ding{51}}
\newcommand{\xmark}{\ding{55}}

\setlist[itemize]{topsep=-1pt, itemsep=1pt, parsep=0pt, partopsep=0pt,left=1pt}

\title{
\streamrefinetitle:
Learning When to Stop by Occasionally Continuing in Medical Image Translation
}

\author{%
  Junkai Liu$^1$\;\;\; 
  Xiyuan Wang$^2$\;\;\;
  Anghong Du$^1$\;\;\; 
  Le Zhang$^{1}$ \\[3pt]
    $^1$ School of Engineering, University of Birmingham \\
    $^2$ School of Biological Science and Medical Engineering, Southeast University \\[7pt]
    \streamlink{\faGlobe}{Homepage}{https://streamrefine.github.io/}\\[3pt]
    \streamlink{\faGithub}{Code}{https://github.com/JK-Liu7/StreamRefine}
}

\iclrfinalcopy 
\begin{document}

\maketitle

\begin{abstract}
3D medical image translation synthesizes a target modality while preserving patient anatomy. Iterative refinement can improve predictions, but useful refinement varies across modality pairs and cases, motivating learned stopping. However, when stopping also truncates training trajectories, it hides the outcomes of later refinements and removes their direct supervision. Poorly trained later refinements can then reinforce premature stopping. In this work, we propose \streamrefinecolor, which learns \emph{when to stop without stopping refinement learning}. It models translation as an autoregressive stream of 3D refinement states conditioned on the source and preceding model predictions. Our \textbf{\emph{Continue-to-Check}} training occasionally continues beyond proposed stops. These continuations train otherwise skipped refinements and teach a lightweight head whether further refinement is still worthwhile, balancing translation improvement, anatomical drift, and computation cost. At inference, the head decides when to stop without additional checks or ground truth targets. We evaluate \streamrefine across diverse 3D medical translation tasks for translation quality, anatomy-related performance, and computational efficiency. Further analyses show that occasional continuation strengthens later refinements, contributing to translation quality gains and better stopping decisions. 

\end{abstract}

\section{Introduction}

\begin{figure*}[t]
\centering
\includegraphics[width=1.00\linewidth]{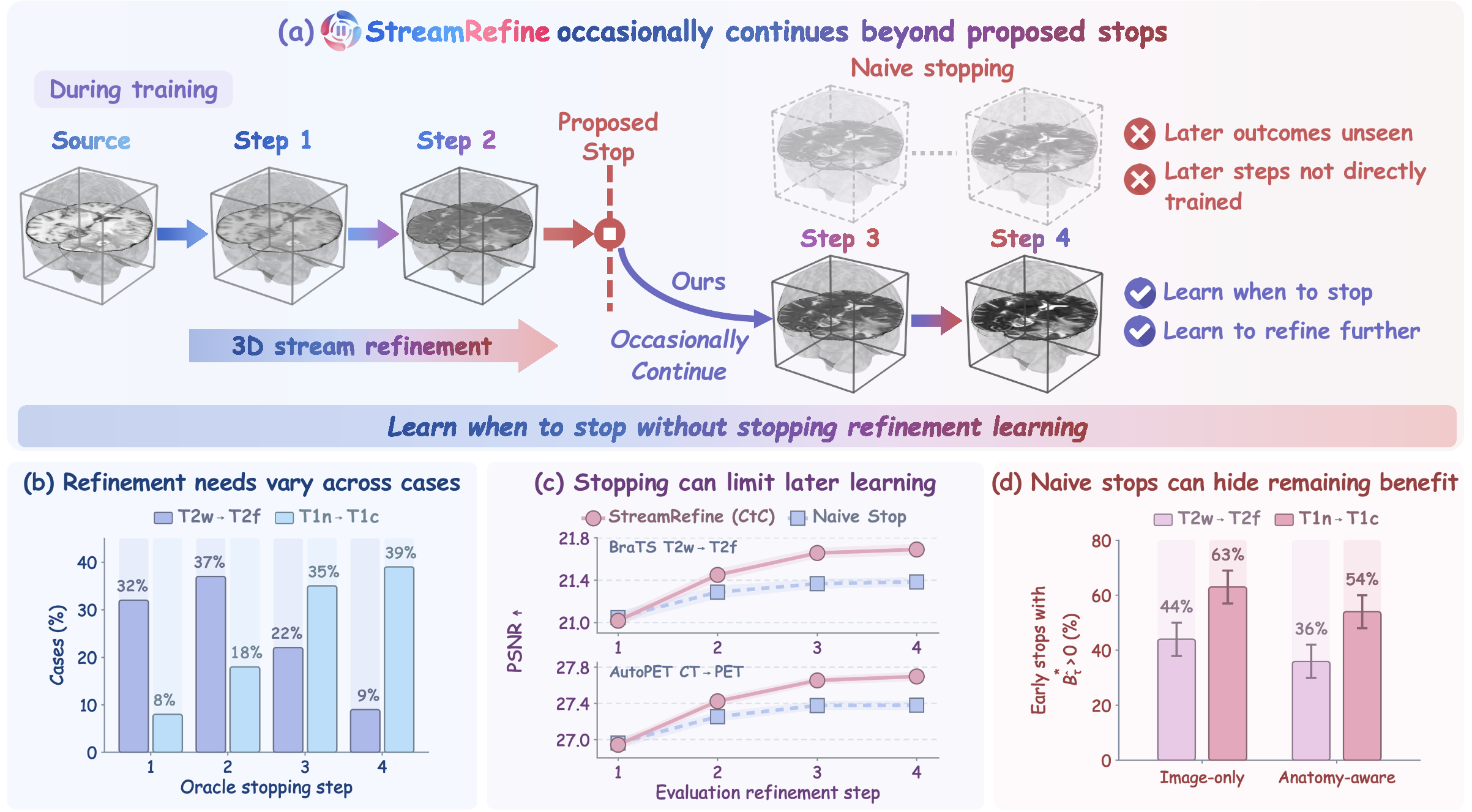}
\vspace{-14pt}
\caption{\textbf{(a)} During training, \streamrefine \textbf{\cont{occasionally continues}} beyond \stopc{proposed stops} to learn when to \stopc{stop} while still training later refinements.
\textbf{(b)} Full rollouts show that different cases prefer different stopping steps.
\textbf{(c)} At the same evaluation steps, \textbf{\cont{Continue-to-Check}} produces better later refinements than \emph{Naive Stop}.
\textbf{(d)} \emph{Naive stopping} can terminate while useful refinement still remains 
(Experimental details in Appendix~\ref{app:stopping_refinement}).}
\vspace{-12pt}
\label{fig:teaser}
\end{figure*}

Medical image translation should change modality-specific appearance
while preserving patient anatomy
~\citep{Zhan_2024_CVPR, romoli2026cross}.
The amount of refinement needed to synthesize the target modality from a source volume varies across cases (Fig.~\ref{fig:teaser}(b)), with some translations requiring only a single pass~\citep{11322583}, while subtle contrast changes or residual artifacts may benefit from repeated refinement~\citep{10.1145/3746027.3754923, liu2026exploiting, li2026proto}.
Iterative methods support such corrections~\citep{bell2026generative, 11558466}, but a fixed number of steps can waste computation or miss useful refinements~\citep{Schusterbauer_2026_CVPR}. A natural alternative lets the model decide, per case, when further refinement is no longer worthwhile. Importantly, whether further refinement remains worthwhile in medical translation depends not only on improving target appearance but also on avoiding unnecessary changes to patient anatomy~\citep{11316538}.

Learning such case-dependent stopping, however, creates a training challenge. Running every trajectory to the maximum horizon is costly, so a learned stop naturally truncates training as well. This saves computation, but later refinement states are then neither observed nor directly trained. They may therefore remain weak, causing the model to stop early partly because it has not learned to refine further, as illustrated in Fig.~\ref{fig:teaser}(c). Alternatively, training every case to the maximum horizon before learning to stop pays the full refinement cost. This creates a tension between efficient training and learning strong later refinements, leading to our central question:

\begin{streamhighlight}[Key Question]
\emph{How can a model learn when to \stopc{stop} while still learning to make later refinements useful?}
\end{streamhighlight}


To answer this question, we let the model \cont{occasionally continue}
beyond its \stopc{proposed stops}, as shown in Fig.~\ref{fig:teaser}(a). Doing so reveals whether later refinements would improve the prediction or distort anatomy (Fig.~\ref{fig:teaser}(d)), providing feedback on whether the model should have \stopc{stopped}. At the same time, the continued states receive supervision from the paired target, allowing the model to learn refinements that would otherwise be skipped. The same continuation therefore teaches both when to stop and how to refine, without requiring every training trajectory to run to the maximum horizon.

\begin{streamhighlight}[Key Insight]
Occasionally \cont{continuing} teaches both when to
\stopc{stop} and how to refine further.
\end{streamhighlight}

Guided by this insight, we propose \streamrefinecolor, which models medical image translation as an autoregressive (AR) stream of successive 3D refinement states. Following streaming video generation~\citep{Yin_2025_CVPR, NEURIPS2025_f4823f83, yang2026longlive}, \streamrefine conditions each step on the source and generated history, but progresses through refinement states of a single 3D volume, with each step producing the next 3D refinement state. Our \textbf{\emph{Continue-to-Check}} training uses the continued trajectories to train both later refinements and a lightweight head that estimates whether further refinement is still worthwhile. The stopping target balances translation improvement, anatomical drift, and computation cost. A simple reach correction reweights losses for later states that are observed less frequently during training. 
At inference, the head decides when to stop without continuation checks or ground truth (GT) targets. Our contributions are summarized as follows:

\begin{itemize}

\item \textbf{Conceptually}, we study learned stopping as a decision about both computation and learning. Truncation removes both feedback about later refinements and the supervision needed to learn them, and we distinguish these two effects.

\item \textbf{Technically}, we introduce \streamrefine for medical image translation with \emph{Continue-to-Check} training, which \cont{occasionally continues} beyond \stopc{proposed stops} so that the same trajectories supervise both \emph{continue benefit} prediction and otherwise skipped refinements.

\item \textbf{Empirically}, across diverse 3D medical translation tasks, we evaluate \streamrefine under matched training budgets, demonstrating quality--efficiency gains and using mechanism analyses to explain how later-refinement learning and stopping decisions improve translation performance.

\end{itemize}

\section{Related Work}

\textbf{Medical Image Translation.}
Medical image translation synthesizes a target modality from an available source while preserving patient-specific anatomy~\citep{Shin_2025_CVPR, zhu2025introducing, Wu_2026_CVPR, CHEN2025103605, du2026improving, liu2026focus, kim2026posterior}. Existing methods commonly use GANs or diffusion models for direct or iterative translation~\citep{10444695, PANG2026114148, zhao2026synermedgen, 11197215, li2026spectral, WANG2027104420}, while recent AR formulations progressively refine predictions through evolving generated context~\citep{NEURIPS2024_9a24e284, Ren_2025_ICCV, he2026medvar, liu2026source}. Nevertheless, these approaches typically follow predetermined generation schedules shared across cases, despite varying refinement needs across modalities and subjects~\citep{ARSLAN2025103747, Schusterbauer_2026_CVPR, fabian2024adapt, du2026rare}.
While this motivates case-dependent stopping, how such stopping affects later-refinement learning when it also truncates training trajectories remains largely underexplored.

\textbf{Streaming Video Generation.}
Recent streaming video generators use causal or self-generated rollouts
for progressive long-horizon generation~\citep{NEURIPS2025_f4823f83, Yin_2025_CVPR, NEURIPS2025_3a9468a9, yang2026longlive, zhu2026causal, ICLR2026_94bbcb74, mao2026packforcing}. \streamrefine adopts this self-generated rollout formulation, but progresses through refinement states of a single 3D volume rather than video frames, with each AR step producing the next 3D refinement state.

\textbf{Learned Stopping and Iterative Generation.}
Learned stopping and adaptive generation allocate computation based on the input or current generation state~\citep{graves2016adaptive, pmlr-v119-chen20c, banino2021pondernet, Qu_2026_CVPR, Ye_2025_CVPR, le2026dsa}. Randomized truncation methods use stochastic continuation and reweighting to reduce bias from truncated computation~\citep{tallec2017unbiasing, pmlr-v97-beatson19a}. \streamrefine instead addresses the selective observation caused by learned stopping, using continued trajectories to train both later refinements and stopping decisions.


\section{Methodology}
\label{sec:method}

\begin{figure*}[t]
\centering
\includegraphics[width=1.00\linewidth]{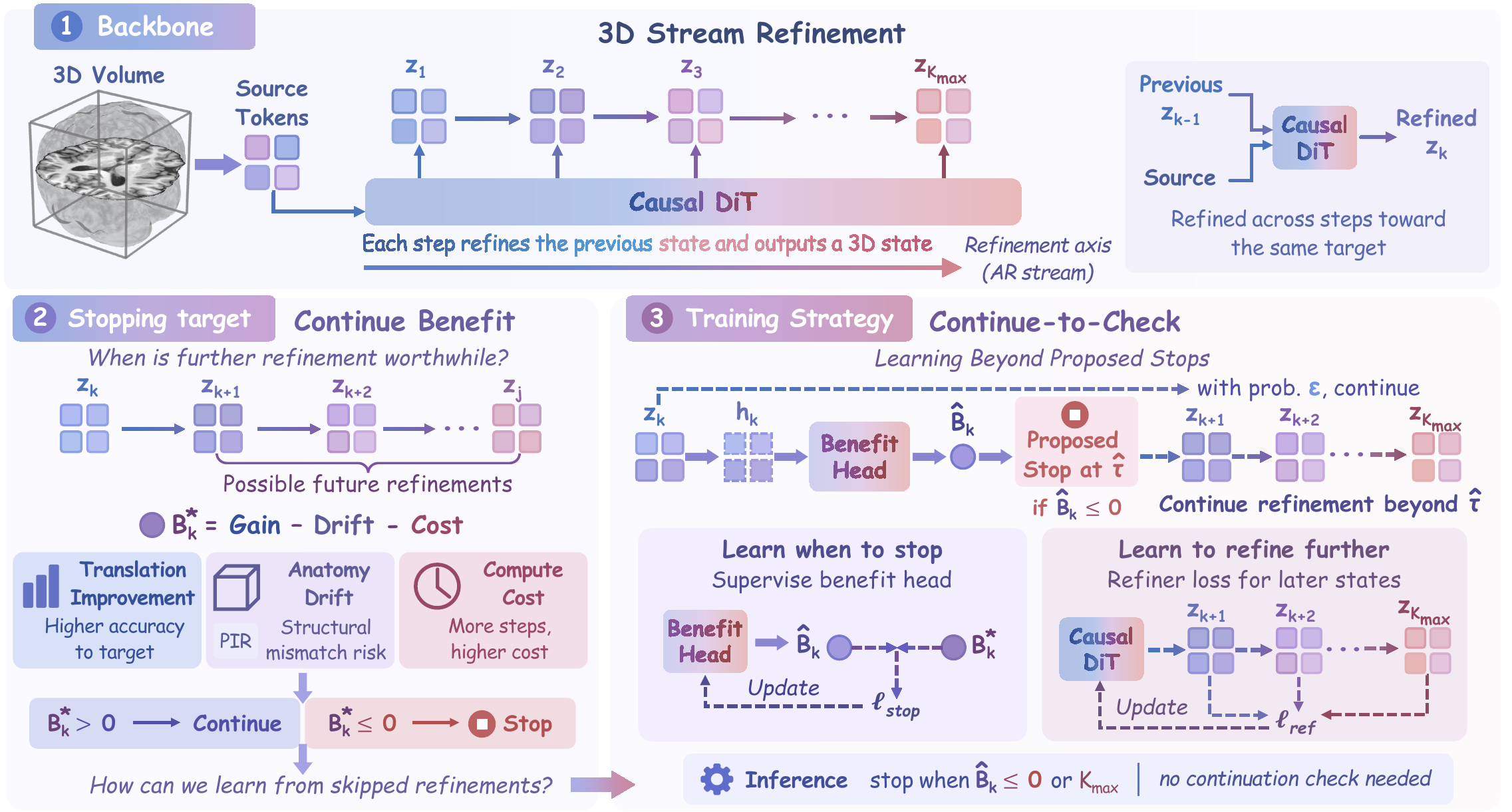}
\vspace{-14pt}
\caption{\textbf{Overview of \streamrefine.}
A 3D Causal DiT produces a stream of 3D refinement states. \textbf{\cont{Continue Benefit}} determines whether further refinement is worthwhile by balancing translation improvement, anatomical drift, and computation cost. \textbf{\cont{Continue-to-Check}} \cont{occasionally continues} beyond \stopc{proposed stops} during training to learn both when to \stopc{stop} and how to refine further.}
\vspace{-10pt}
\label{fig:framework}
\end{figure*}

Fig.~\ref{fig:framework} provides an overview of \streamrefine as an AR stream of 3D refinement states with occasional continuation beyond proposed stops to supervise both stopping and later refinement.
Sec.~\ref{sec:stream_3D} introduces the refinement stream, Sec.~\ref{sec:continue_benefit} defines \emph{Continue Benefit}, Sec.~\ref{sec:continue-to-check} presents \emph{Continue-to-Check}, and Sec.~\ref{sec:train_infer} summarizes training and inference.

\subsection{Stream of 3D Refinement States}
\label{sec:stream_3D}

Given a source volume $\mathbf{x}$, we encode it into source tokens that serve as conditioning throughout the refinement stream, and the model generates
\begin{equation}
    \mathbf{z}_k = G_{\theta}(\mathbf{x}, \mathbf{z}_{<k}),
    \qquad k = 1, \ldots, K_{\max},
\end{equation}
where $\mathbf{z}_k$ denotes the $k$-th 3D latent refinement state and $\mathbf{z}_{<k}$ denotes previous states. 
During training, each state corresponds to a latent crop, while whole-volume inference fuses synchronized window-level states into a full-volume state.
We implement $G_{\theta}$ as a 3D Causal DiT with spatial modeling within each state and causal dependence across refinement steps.
The first state starts from Gaussian noise~\citep{liu2023flow, lipman2023flow}, while later states start from the detached previous prediction and refine it conditioned on the source and history (Appendix~\ref{app:stream_arch}). The resulting stream is used to determine whether further refinement is worthwhile.

\subsection{Continue Benefit: When Is Further Refinement Worthwhile?}
\label{sec:continue_benefit}

Useful refinement can vary across cases, so a fixed horizon may stop too early or refine longer than needed. To determine when to stop, we quantify \textbf{\cont{Continue Benefit}} as the remaining gain from further refinement after accounting for anatomical drift and computation cost.

Let $L_k$ denote the translation error of state $\mathbf{z}_k$, measured as the mean absolute error to the paired target in latent space, and $A_k$ a structural-error proxy. Since useful refinement should improve target appearance without unnecessarily altering patient anatomy, we also account for structural change. We compute $A_k$ using Pair-Invariant Relations (PIR), a pair-calibrated latent structural proxy used only to define the stopping target (Appendix~\ref{app:pir}).

We use normalized quantities $\bar L_k=L_k/s_L$ and $\bar A_k=A_k/s_A$, where $s_L,s_A>0$ are fixed scales estimated from training trajectories. For a completed trajectory and $k<K_{\max}$, \emph{Continue Benefit} is
\begin{equation}
\label{eq:continue_benefit}
    B_k^* = \max_{k<j\leq K_{\max}} \left[
    \underbrace{\bar L_k-\bar L_j}_{\text{Translation improvement}}
    -\underbrace{\lambda_a(\bar A_j-\bar A_k)}_{\text{Anatomical drift}}
    -\underbrace{\lambda_c(j-k)}_{\text{Compute cost}}
    \right],
\end{equation}
where $j$ indexes a later state and $\lambda_a,\lambda_c \geq 0$ control anatomy and computation. 
The maximum over future states captures delayed improvements. 
$B_k^*>0$ favors \cont{continuation}, while $B_k^*\leq0$ favors \stopc{stopping}; $B^*_{K_{\max}}=0$ is used only as a boundary convention. 
We call $B_k^*$ the \emph{hindsight benefit}, computed from a completed trajectory for supervision, and $\widehat B_k$ the \emph{predicted benefit}, estimated from the current state and used at inference.

A lightweight head $b_\phi$ predicts \emph{Continue Benefit} from the current-state features $\mathbf{h}_k$, which encode the source and refinement history, as $\widehat B_k=b_\phi(\mathbf{h}_k)$. The model proposes \stopc{stopping} when $\widehat B_k\leq 0$ and always stops at $K_{\max}$, without requiring future states or the paired target at inference. The challenge is then: \emph{how can the head learn from later refinements that an early stop would otherwise hide?} We address this with \emph{Continue-to-Check} in the next section.

\subsection{Continue-to-Check: Learning Beyond Proposed Stops}
\label{sec:continue-to-check}

\stopc{Stopping early} hides later outcomes and leaves later refinement states without direct supervision. We introduce \textbf{\cont{Continue-to-Check}}, which \cont{occasionally continues} beyond \stopc{proposed stops} during training. The core idea is to use these continued trajectories to learn whether further refinement is worthwhile while also training the otherwise skipped refinements.

Let $\hat{\tau}$ denote the first proposed stopping step, with $\hat{\tau}=K_{\max}$ if no early stop is proposed. A single random draw determines the executed horizon $\tilde{\tau}$,
\begin{equation}
    S \sim \operatorname{Bernoulli}(\epsilon),
    \qquad
    \tilde{\tau} =
    \begin{cases}
        K_{\max}, & S=1,\\
        \hat{\tau}, & S=0,
    \end{cases}
\end{equation}
where $\epsilon \in (0,1]$ denotes the continuation probability, meaning that an $\epsilon$ fraction of proposed stops are overridden to continue stream refinement until $K_{\max}$. Otherwise, the trajectory stops as proposed, while all preceding states remain unchanged.

\textbf{Learning When to Stop.}
Completing the trajectory reveals otherwise unavailable benefit targets $B_k^*$, which supervise the benefit head through a per-state regression loss
\begin{equation}
\ell_k^{\mathrm{stop}}
=
\operatorname{SmoothL1}(\widehat B_k,B_k^*),
\qquad k<K_{\max}.
\end{equation}
where $\operatorname{SmoothL1}$ measures the prediction error. By matching $\widehat{B}_k$ to $B_k^*$, the head learns whether further refinement is worthwhile at each state and thus when to stop. We detach $\mathbf{h}_k$ and $B_k^*$, so this loss updates only $\phi$. Naturally completed trajectories provide supervision, while incomplete ones are skipped rather than assigned zero benefit.

\textbf{Learning to Refine Further.}
The same continuation trains otherwise skipped refinements through paired supervision and distribution matching (Appendix~\ref{app:refiner_loss}). These additional state-wise losses update $G_{\theta}$ together with the preceding steps, allowing continuation to both assess and improve later refinements.

\textbf{Reach Correction.}
States up to the proposed stop are always reached, while later states are observed only when continuation is selected. We apply inverse-reach weighting separately to the paired refinement and DMD losses, yielding $\mathcal L_{\mathrm{ref}}$ and $\mathcal L_{\mathrm{DMD}}$, respectively. Reached states receive weight 1 up to the proposed stop and $1/\epsilon$ beyond it. Stopping losses are reweighted when complete benefit targets are available to form $\mathcal{L}_{\mathrm{stop}}$ (details in Appendix~\ref{app:reach_correction}).



\subsection{Training and Inference}
\label{sec:train_infer}

\textbf{Training.}
We jointly train $G_\theta$ and $b_\phi$ on \emph{Continue-to-Check} trajectories using
$\mathcal{L}=\mathcal L_{\mathrm{DMD}} + \lambda_{\mathrm{aux}}(\mathcal{L}_{\mathrm{ref}}+\mathcal{L}_{\mathrm{stop}})$, where $\lambda_{\mathrm{aux}}$ balances the paired refinement and stopping objectives against the DMD loss. Following~\cite{Yin_2025_CVPR, NEURIPS2025_f4823f83}, we apply DMD~\citep{NEURIPS2024_54dcf253, Yin_2024_CVPR} to each self-generated 3D refinement state using a frozen teacher model and a separately trained fake-score network. The paired refinement and DMD losses use the same inverse-reach correction and update $G_\theta$, while $\mathcal L_{\mathrm{stop}}$ updates only $b_\phi$ using detached features and targets.

\textbf{Inference.}
At inference, the model generates successive states until $\widehat B_k\leq 0$ or $K_{\max}$ is reached, and returns the corresponding prediction. No continuation checks or PIR computations are required. 
\section{Experiments}

\begin{table}[t]
\centering
\setlength{\tabcolsep}{1.0mm}
\renewcommand\arraystretch{1.0}
\caption{\textbf{Quantitative results for brain MRI translation on BraTS 2024}.}
\vspace{-8pt}

\resizebox{\linewidth}{!}{
\begin{tabular}{lccc|ccc|ccc|ccc|ccc}
\toprule

\multirow{2}{*}{\textbf{Methods}}
&
\multicolumn{3}{c|}{
  \cellcolor{TaskA}
  \textcolor{TaskAText}{\textbf{T2w$\to$T2f}}
}
&
\multicolumn{3}{c|}{
  \cellcolor{TaskB}
  \textcolor{TaskBText}{\textbf{T1c$\to$T1n}}
}
&
\multicolumn{3}{c|}{
  \cellcolor{TaskC}
  \textcolor{TaskCText}{\textbf{T2f$\to$T2w}}
}
&
\multicolumn{3}{c|}{
  \cellcolor{TaskD}
  \textcolor{TaskDText}{\textbf{T1n$\to$T2w}}
}
&
\multicolumn{3}{c}{
  \cellcolor{TaskE}
  \textcolor{TaskEText}{\textbf{T1n$\to$T1c}}
}
\\

&
\cellcolor{TaskA}\textcolor{TaskAText}{PSNR$\uparrow$} &
\cellcolor{TaskA}\textcolor{TaskAText}{SSIM$\uparrow$} &
\cellcolor{TaskA}\textcolor{TaskAText}{FID$\downarrow$} &

\cellcolor{TaskB}\textcolor{TaskBText}{PSNR$\uparrow$} &
\cellcolor{TaskB}\textcolor{TaskBText}{SSIM$\uparrow$} &
\cellcolor{TaskB}\textcolor{TaskBText}{FID$\downarrow$} &

\cellcolor{TaskC}\textcolor{TaskCText}{PSNR$\uparrow$} &
\cellcolor{TaskC}\textcolor{TaskCText}{SSIM$\uparrow$} &
\cellcolor{TaskC}\textcolor{TaskCText}{FID$\downarrow$} &

\cellcolor{TaskD}\textcolor{TaskDText}{PSNR$\uparrow$} &
\cellcolor{TaskD}\textcolor{TaskDText}{SSIM$\uparrow$} &
\cellcolor{TaskD}\textcolor{TaskDText}{FID$\downarrow$} &

\cellcolor{TaskE}\textcolor{TaskEText}{PSNR$\uparrow$} &
\cellcolor{TaskE}\textcolor{TaskEText}{SSIM$\uparrow$} &
\cellcolor{TaskE}\textcolor{TaskEText}{FID$\downarrow$}
\\
\midrule

I$^2$SB~\citep{pmlr-v202-liu23ai}
& 20.88 & 0.656 & 60.2
& 24.72 & 0.821 & 39.5
& 22.12 & 0.735 & 41.8
& 22.25 & 0.739 & 43.6
& 21.44 & 0.681 & 49.3
\\

DBIM~\citep{ICLR2025_cb8a878d}
& 21.08 & 0.664 & 55.4
& 24.97 & 0.827 & 36.8
& 22.31 & 0.742 & 42.6
& 22.46 & 0.746 & 40.7
& 21.76 & 0.688 & 47.9
\\

selfRDB~\citep{ARSLAN2025103747}
& 21.42 & 0.674 & 49.9
& 25.16 & 0.834 & 34.0
& 22.48 & 0.748 & 38.7
& 22.68 & 0.761 & 38.0
& 22.03 & 0.695 & 44.8
\\

DM-SAM~\citep{PANG2026114148}
& 21.35 & 0.671 & 48.6
& 25.23 & 0.832 & 35.2
& 22.94 & 0.771 & 35.8
& 22.83 & 0.766 & 38.1
& 22.08 & 0.697 & 46.5
\\

CRSG~\citep{11559110}
& 21.19 & 0.670 & 54.8
& 25.31 & 0.834 & 33.6
& 22.77 & 0.762 & 37.9
& 22.78 & 0.759 & 37.2
& 21.85 & 0.691 & 46.1
\\

\midrule

\rowcolor{tableblue!50}
Fixed-$K$ Refine
& 21.41 & 0.679 & 46.9
& 25.52 & 0.835 & 32.6
& 22.89 & 0.766 & 34.0
& 23.25 & \textbf{0.779} & 33.4
& 22.34 & 0.702 & 41.8
\\

\rowcolor{tablepurple!50}
Post-hoc Stop
& 21.52 & 0.678 & 44.7
& 25.64 & 0.840 & \textbf{31.2}
& 23.02 & 0.769 & 34.3
& 23.18 & \textbf{0.779} & 32.9
& 22.36 & 0.700 & 42.5
\\

\rowcolor{tablerose!50}
\textbf{\streamrefine}
& \textbf{21.68} & \textbf{0.681} & \textbf{43.5}
& \textbf{25.76} & \textbf{0.841} & 31.7
& \textbf{23.14} & \textbf{0.776} & \textbf{31.3}
& \textbf{23.31} & 0.778 & \textbf{32.3}
& \textbf{22.61} & \textbf{0.704} & \textbf{39.4}
\\

\bottomrule
\end{tabular}
}
\vspace{-6pt}
\label{tab:brats24}
\end{table}

\begin{table}[t]
\centering
\setlength{\tabcolsep}{1.0mm}
\renewcommand\arraystretch{1.0}
\caption{\textbf{Quantitative results for medical image translation on SynthRAD 2025 and AutoPET}.}
\vspace{-8pt}

\resizebox{\linewidth}{!}{
\begin{tabular}{lccc|ccc|ccc|ccc|ccc}
\toprule

\multirow{3}{*}{\textbf{Methods}}

& \multicolumn{9}{c|}{
    \cellcolor{TaskB}
    \textcolor{TaskBText}{
        \textbf{SynthRAD 2025}
    }
}

& \multicolumn{6}{c}{
    \cellcolor{TaskDEMid}
    \textcolor{TaskDEMidText}{
        \textbf{AutoPET}
    }
}
\\

& \multicolumn{3}{c|}{
    \cellcolor{TaskA}
    \textcolor{TaskAText}{
        \textbf{MRI$\rightarrow$CT}
    }
}

& \multicolumn{3}{c|}{
    \cellcolor{TaskB}
    \textcolor{TaskBText}{
        \textbf{CBCT$\rightarrow$CT}
    }
}

& \multicolumn{3}{c|}{
    \cellcolor{TaskC}
    \textcolor{TaskCText}{
        \textbf{CT$\rightarrow$MRI}
    }
}

& \multicolumn{3}{c|}{
    \cellcolor{TaskD}
    \textcolor{TaskDText}{
        \textbf{CT$\rightarrow$PET}
    }
}

& \multicolumn{3}{c}{
    \cellcolor{TaskE}
    \textcolor{TaskEText}{
        \textbf{PET$\rightarrow$CT}
    }
}
\\

&
\cellcolor{TaskA}\textcolor{TaskAText}{PSNR$\uparrow$} &
\cellcolor{TaskA}\textcolor{TaskAText}{SSIM$\uparrow$} &
\cellcolor{TaskA}\textcolor{TaskAText}{FID$\downarrow$} &

\cellcolor{TaskB}\textcolor{TaskBText}{PSNR$\uparrow$} &
\cellcolor{TaskB}\textcolor{TaskBText}{SSIM$\uparrow$} &
\cellcolor{TaskB}\textcolor{TaskBText}{FID$\downarrow$} &

\cellcolor{TaskC}\textcolor{TaskCText}{PSNR$\uparrow$} &
\cellcolor{TaskC}\textcolor{TaskCText}{SSIM$\uparrow$} &
\cellcolor{TaskC}\textcolor{TaskCText}{FID$\downarrow$} &

\cellcolor{TaskD}\textcolor{TaskDText}{PSNR$\uparrow$} &
\cellcolor{TaskD}\textcolor{TaskDText}{SSIM$\uparrow$} &
\cellcolor{TaskD}\textcolor{TaskDText}{FID$\downarrow$} &

\cellcolor{TaskE}\textcolor{TaskEText}{PSNR$\uparrow$} &
\cellcolor{TaskE}\textcolor{TaskEText}{SSIM$\uparrow$} &
\cellcolor{TaskE}\textcolor{TaskEText}{FID$\downarrow$}
\\

\midrule

I$^{2}$SB~\citep{pmlr-v202-liu23ai}
& 20.27 & 0.689 & 105.8
& 22.71 & 0.730 & 47.7
& 17.94 & 0.642 & 58.4
& 26.04 & 0.917 & 53.6
& 23.25 & 0.889 & 92.9
\\

DBIM~\citep{ICLR2025_cb8a878d}
& 20.53 & 0.697 & 99.5
& 22.87 & 0.731 & 45.1
& 18.19 & 0.654 & 55.0
& 25.97 & 0.920 & 54.4
& 23.53 & 0.895 & 88.3
\\

selfRDB~\citep{ARSLAN2025103747}
& 20.81 & 0.708 & 93.6
& 23.19 & 0.740 & 39.2
& 18.48 & 0.670 & 51.3
& 26.08 & 0.923 & 51.1
& 23.67 & 0.901 & 83.7
\\

DM-SAM~\citep{PANG2026114148}
& 21.09 & 0.712 & 91.8
& 23.31 & 0.741 & 39.8
& 18.87 & 0.679 & \textbf{47.4}
& 26.72 & 0.938 & 49.6
& 24.16 & 0.908 & \textbf{72.1}
\\

CRSG~\citep{11559110}
& 20.62 & 0.694 & 97.3
& 22.78 & 0.732 & 42.4
& 18.61 & 0.668 & 50.1
& 26.85 & 0.937 & 51.7
& 23.98 & 0.903 & 78.2
\\

\midrule

\rowcolor{tableblue!50}
Fixed-$K$ Refine
& 21.08 & 0.712 & 91.0
& 23.54 & 0.751 & 37.3
& 18.72 & 0.677 & 50.6
& 27.46 & 0.942 & 50.6
& 24.30 & 0.909 & 74.5
\\

\rowcolor{tablepurple!50}
Post-hoc Stop
& 21.16 & \textbf{0.718} & 89.8
& 23.50 & 0.748 & 36.2
& 18.84 & 0.683 & 48.9
& 27.39 & 0.944 & 49.8
& 24.35 & 0.909 & 74.9
\\

\rowcolor{tablerose!50}
\textbf{\streamrefine}
& \textbf{21.28} & 0.716 & \textbf{86.9}
& \textbf{23.63} & \textbf{0.753} & \textbf{34.8}
& \textbf{18.92} & \textbf{0.686} & 47.8
& \textbf{27.65} & \textbf{0.950} & \textbf{47.5}
& \textbf{24.46} & \textbf{0.912} & 72.7
\\

\bottomrule
\end{tabular}
}
\vspace{-8pt}
\label{tab:synthrad_autopet}
\end{table}

In this section, we conduct experiments to answer the following four
research questions (RQs):

\begin{rqone}{
Does \streamrefine improve translation quality and the quality--efficiency trade-off?
\S\ref{sec:exp_performance}
}
We compare translation performance, anatomy-related performance, and inference efficiency against representative translation methods and matched internal baselines.
\end{rqone}

\begin{rqtwo}{
Are the key design choices of \streamrefine necessary?
\S\ref{sec:exp_ablation}
}
We use a \emph{One-step} reference and a $2\times2$ ablation to isolate the effects of \emph{Continue-to-Check} and \emph{anatomy-aware stopping} on translation quality, downstream segmentation, and refinement efficiency.
\end{rqtwo}

\begin{rqthree}{
Does occasional continuation improve later refinements?
\S\ref{sec:exp_phenomenon}
}
We compare different \cont{continuation} variants at the same refinement depths and with matched prefixes to isolate improvements in later refinements.
\end{rqthree}

\begin{rqfour}{
Does \streamrefine learn when further refinement is worthwhile?
\S\ref{sec:exp_mechanism}
}
We compare \emph{predicted} and \emph{hindsight benefit}, analyze stopping regret on shared trajectories, and investigate how anatomy-aware stopping affects downstream performance.
\end{rqfour}

\subsection{Experimental Setup}
\label{sec:exp_setup}

\textbf{Datasets}. We conduct experiments on three medical imaging datasets. BraTS 2024~\citep{de20242024} contains multi-modal brain MRI, including T1c, T1n, T2w, and T2f. SynthRAD 2025~\citep{https://doi.org/10.1002/mp.17981} includes paired MRI and CT as well as CBCT and CT scans from head-and-neck and abdominal regions. AutoPET~\citep{dexl2026autopet3} consists of paired PET and CT scans spanning the brain, pelvis, and abdomen. Additional information is provided in Appendix~\ref{app:dataset}.

\textbf{Implementation Details}. 
We adapt the self-generated rollout and DMD~\citep{NEURIPS2024_54dcf253, Yin_2024_CVPR} objective of Self Forcing ~\citep{NEURIPS2025_f4823f83} to 3D refinement and use a frozen VidTok-KL tokenizer~\citep{tang2024vidtok} with an $8\times8\times4$ compression ratio for 3D volumes. The Causal DiT is adapted with 3D patchification and 3D RoPE, with 4 denoising steps per refinement state. For each task, a pretrained conditional non-AR model initializes the refiner and serves as the frozen DMD teacher. We set $K_{\max}=4$, $\lambda_a=1.0$, $\lambda_c=0.1$, $\lambda_{\mathrm{aux}}=0.2$, and $\epsilon=0.15$, and train on aligned $192\times192\times96$ crops. Full-volume inference uses sliding windows and KV caching. For sliding-window inference, stopping is determined jointly at the volume level.
Further details are presented in Appendix~\ref{app:imple}.

\textbf{Comparison Methods.}
We compare \streamrefine with representative translation baselines and two matched internal baselines using the same backbone. Specifically, 
\textbf{\emph{Fixed-K Refine}} executes the full fixed horizon
$K=K_{\max}=4$ for all cases, while \textbf{\emph{Post-hoc Stop}} learns stopping only after a full-horizon refiner has been trained and frozen.
This comparison distinguishes gains from adaptive stopping alone from those of jointly learning when to stop and how to refine further.

\begin{table}[t]
\centering
\setlength{\tabcolsep}{1.0mm}
\renewcommand\arraystretch{1.0}
\caption{\textbf{Tumor-ROI reconstruction and downstream tumor segmentation on BraTS 2024}.}
\vspace{-8pt}
\resizebox{\linewidth}{!}{
\begin{tabular}{lccc|ccc|ccc|ccc|ccc}
\toprule

\multirow{2}{*}{\textbf{Methods}}

& \multicolumn{3}{c|}{
    \cellcolor{TaskA}
    \textcolor{TaskAText}{
        \textbf{T2w$\rightarrow$T2f}
    }
}

& \multicolumn{3}{c|}{
    \cellcolor{TaskB}
    \textcolor{TaskBText}{
        \textbf{T1c$\rightarrow$T1n}
    }
}

& \multicolumn{3}{c|}{
    \cellcolor{TaskC}
    \textcolor{TaskCText}{
        \textbf{T2f$\rightarrow$T2w}
    }
}

& \multicolumn{3}{c|}{
    \cellcolor{TaskD}
    \textcolor{TaskDText}{
        \textbf{T1n$\rightarrow$T2w}
    }
}

& \multicolumn{3}{c}{
    \cellcolor{TaskE}
    \textcolor{TaskEText}{
        \textbf{T1n$\rightarrow$T1c}
    }
}
\\

&
\cellcolor{TaskA}\textcolor{TaskAText}{PSNR$\uparrow$} &
\cellcolor{TaskA}\textcolor{TaskAText}{SSIM$\uparrow$} &
\cellcolor{TaskA}\textcolor{TaskAText}{Dice$\uparrow$} &

\cellcolor{TaskB}\textcolor{TaskBText}{PSNR$\uparrow$} &
\cellcolor{TaskB}\textcolor{TaskBText}{SSIM$\uparrow$} &
\cellcolor{TaskB}\textcolor{TaskBText}{Dice$\uparrow$} &

\cellcolor{TaskC}\textcolor{TaskCText}{PSNR$\uparrow$} &
\cellcolor{TaskC}\textcolor{TaskCText}{SSIM$\uparrow$} &
\cellcolor{TaskC}\textcolor{TaskCText}{Dice$\uparrow$} &

\cellcolor{TaskD}\textcolor{TaskDText}{PSNR$\uparrow$} &
\cellcolor{TaskD}\textcolor{TaskDText}{SSIM$\uparrow$} &
\cellcolor{TaskD}\textcolor{TaskDText}{Dice$\uparrow$} &

\cellcolor{TaskE}\textcolor{TaskEText}{PSNR$\uparrow$} &
\cellcolor{TaskE}\textcolor{TaskEText}{SSIM$\uparrow$} &
\cellcolor{TaskE}\textcolor{TaskEText}{Dice$\uparrow$}
\\

\midrule

I$^2$SB~\citep{pmlr-v202-liu23ai}
& 17.92 & 0.651 & 0.737
& 20.56 & 0.778 & 0.802
& 18.84 & 0.697 & 0.758
& 18.67 & 0.695 & 0.767
& 19.23 & 0.671 & 0.751
\\

DBIM~\citep{ICLR2025_cb8a878d}
& 17.81 & 0.645 & 0.740
& 20.88 & 0.789 & 0.816
& 19.10 & 0.709 & 0.772
& 18.93 & 0.702 & 0.762
& 19.51 & 0.681 & 0.769
\\

selfRDB~\citep{ARSLAN2025103747}
& 18.15 & 0.668 & 0.761
& 21.12 & 0.795 & 0.825
& 19.42 & 0.719 & 0.791
& 19.28 & 0.711 & 0.786
& 19.86 & 0.692 & 0.788
\\

DM-SAM~\citep{PANG2026114148}
& 18.28 & 0.663 & 0.754
& 21.46 & 0.803 & 0.833
& 19.71 & 0.727 & 0.803
& 19.49 & 0.719 & 0.797
& 20.02 & 0.699 & 0.794
\\

CRSG~\citep{11559110}
& 18.03 & 0.665 & 0.749
& 21.57 & 0.801 & 0.837
& 19.58 & 0.724 & 0.798
& 19.56 & 0.716 & 0.801
& 20.07 & 0.692 & 0.782
\\

\midrule

\rowcolor{tableblue!50}
Fixed-$K$ Refine
& 18.21 & 0.668 & 0.763
& 21.38 & 0.801 & 0.833
& 19.76 & 0.725 & 0.801
& 19.59 & 0.722 & 0.801
& 20.18 & 0.696 & 0.802
\\

\rowcolor{tablepurple!50}
Post-hoc Stop
& 18.25 & 0.664 & 0.760
& 21.49 & 0.800 & 0.838
& 19.73 & 0.730 & 0.807
& 19.52 & 0.719 & 0.808
& 20.10 & 0.696 & 0.797
\\

\rowcolor{tablerose!50}
\textbf{\streamrefine}
& \textbf{18.37} & \textbf{0.674} & \textbf{0.768}
& \textbf{21.68} & \textbf{0.805} & \textbf{0.845}
& \textbf{19.89} & \textbf{0.735} & \textbf{0.815}
& \textbf{19.68} & \textbf{0.726} & \textbf{0.812}
& \textbf{20.21} & \textbf{0.701} & \textbf{0.807}
\\

\bottomrule
\end{tabular}
}
\vspace{-6pt}
\label{tab:brats24_anatomy}
\end{table}

\begin{figure*}[t]
\centering
\includegraphics[width=1.00\linewidth]{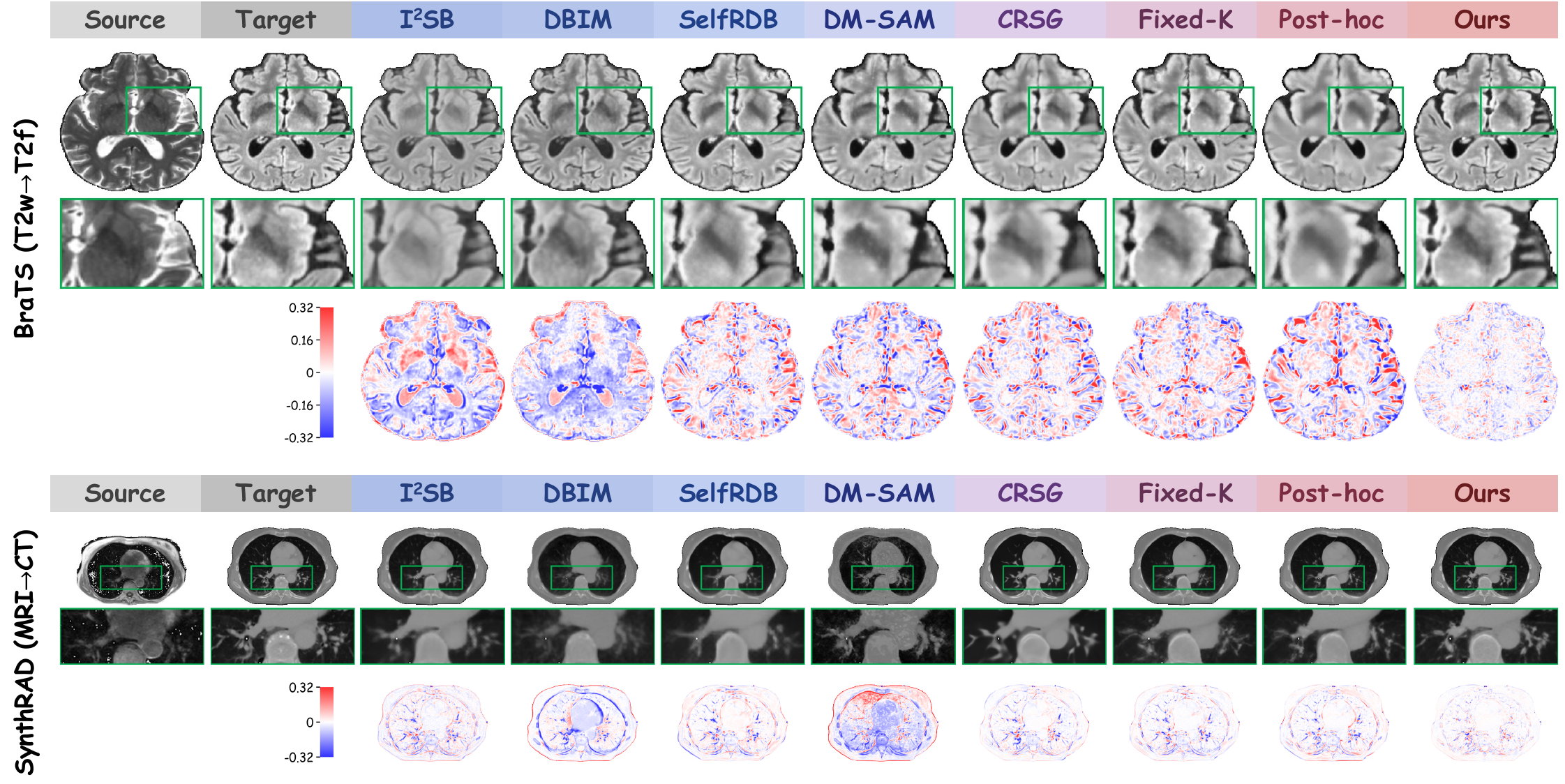}
\vspace{-16pt}
\caption{\textbf{Qualitative results} on BraTS T2w\(\rightarrow\)T2f and SynthRAD MRI\(\rightarrow\)CT cases, shown from top to bottom, with corresponding error maps below.}
\vspace{-4pt}
\label{fig:qualitative}
\end{figure*}

\subsection{\textcolor{StreamBlue!88!black}{Main Results (RQ1)}}
\label{sec:exp_performance}

\textbf{Translation Performance.}
Across Tables~\ref{tab:brats24} and~\ref{tab:synthrad_autopet}, \streamrefine performs strongly across most tasks and metrics. 
Its modest but consistent gains over the two internal baselines support jointly learning when to stop and how to refine further. 
Fig.~\ref{fig:qualitative} compares representative cases with zoomed regions and corresponding error maps.
\streamrefine more closely matches the target appearance with reduced errors across different translation tasks.
Statistical significance and multi-seed results are provided in Appendix~\ref{app:exp}.


\textbf{Anatomy-Related Performance.}
We assess anatomy-related performance using ROI reconstruction and downstream segmentation.
For downstream evaluation, a multimodal UNet~\citep{ronneberger2015u,isensee2021nnu} uses the three available real modalities and the synthesized target modality, with Dice reported as the segmentation metric.
\streamrefine consistently improves both measures across all tasks in Table~\ref{tab:brats24_anatomy}. Please refer to Appendix~\ref{app:exp_roi} for more results.

\begin{figure*}[t]
\centering
\includegraphics[width=1.00\linewidth]{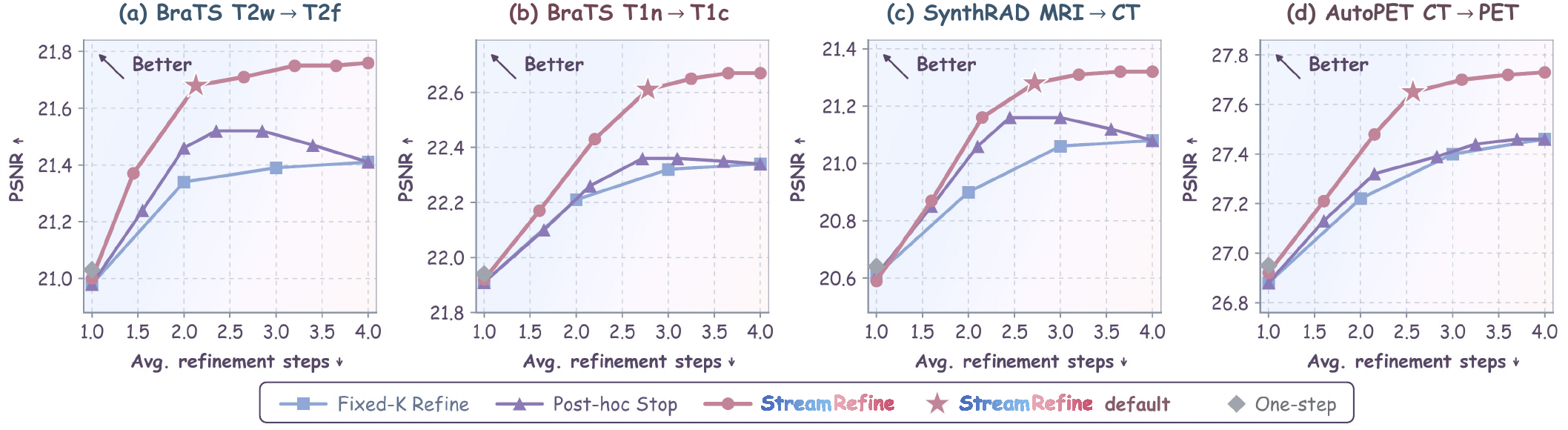}
\vspace{-16pt}
\caption{\textbf{Quality--efficiency trade-offs.}
PSNR is plotted against the average number of refinement steps.
Stars mark the default \streamrefine settings, and diamonds denote \emph{One-step} references.}
\vspace{-4pt}
\label{fig:quality_efficiency}
\end{figure*}

\textbf{Quality--Efficiency Trade-off.}
Under matched total training budgets, we vary the inference horizon of \emph{Fixed-$K$ Refine} from one to four steps and sweep the stopping thresholds of \emph{Post-hoc Stop} and \streamrefine without retraining.
Across the four tasks in Fig.~\ref{fig:quality_efficiency}, \streamrefine generally achieves higher PSNR at similar average step counts. Its default settings capture most of the PSNR gains, with only small improvements from further refinement.

\begin{table}[t]
\centering
\setlength{\tabcolsep}{2.0mm}
\renewcommand\arraystretch{1.00}
\caption{\textbf{Ablation study of the main design choices.} \emph{CtC} denotes \emph{Continue-to-Check}, \emph{Anat. Stop} denotes \emph{anatomy-aware stopping}, and Avg. Steps denotes the average refinement steps at inference.}
\vspace{-8pt}

\resizebox{\linewidth}{!}{
\begin{tabular}{lcc|cccc|cccc}
\toprule

\multirow{2}{*}{\textbf{Methods}}
& \multirow{2}{*}{\textbf{CtC}}
& \multirow{2}{*}{\textbf{Anat. Stop}}
&
\multicolumn{4}{c}{
  \cellcolor{TaskA}
  \textcolor{TaskAText}{\textbf{BraTS T2w$\to$T2f}}
}
&
\multicolumn{4}{c}{
  \cellcolor{TaskD}
  \textcolor{TaskDText}{\textbf{AutoPET CT$\to$PET}}
}
\\

&
&
&
\cellcolor{TaskA}\textcolor{TaskAText}{PSNR$\uparrow$} &
\cellcolor{TaskA}\textcolor{TaskAText}{FID$\downarrow$} &
\cellcolor{TaskA}\textcolor{TaskAText}{Dice$\uparrow$} &
\cellcolor{TaskA}\textcolor{TaskAText}{Avg. Steps$\downarrow$} &

\cellcolor{TaskD}\textcolor{TaskDText}{PSNR$\uparrow$} &
\cellcolor{TaskD}\textcolor{TaskDText}{FID$\downarrow$} &
\cellcolor{TaskD}\textcolor{TaskDText}{Dice$\uparrow$} &
\cellcolor{TaskD}\textcolor{TaskDText}{Avg. Steps$\downarrow$}
\\
\midrule

One-step ($K=1$)
& \xmark
& \xmark
& 21.03 & 58.9 & 0.738 & \textbf{1.00}
& 26.95 & 57.5 & 0.542 & \textbf{1.00}
\\

Naive Stop, image-only
& \xmark
& \xmark
& 21.37 & 47.7 & 0.751 & 1.79
& 27.20 & 53.2 & 0.556 & 1.95
\\

Naive Stop
& \xmark
& \cmark
& 21.40 & 48.6 & 0.759 & 1.68
& 27.36 & 51.8 & 0.573 & 1.97
\\

CtC, image-only
& \cmark
& \xmark
& 21.51 & 46.9 & 0.753 & 2.30
& 27.48 & 50.1 & 0.571 & 2.89
\\

\rowcolor{tablerose!50}
\textbf{\streamrefine}
& \cmark
& \cmark
& \textbf{21.68} & \textbf{43.5} & \textbf{0.768} & 2.13
& \textbf{27.65} & \textbf{47.5} & \textbf{0.580} & 2.57
\\

\bottomrule
\end{tabular}
}

\vspace{-2pt}
\label{tab:ablation}
\end{table}

\subsection{\textcolor{StreamLightBlue!70!black}{Ablation Studies (RQ2)}}
\label{sec:exp_ablation}

We evaluate \emph{Continue-to-Check} and \emph{anatomy-aware stopping} with a $2\times2$ ablation on BraTS T2w$\rightarrow$T2f and AutoPET CT$\rightarrow$PET, using \emph{One-step ($K=1$)} as a reference. 
Results in Table~\ref{tab:ablation} show that \emph{CtC} consistently improves translation quality over naive stopping across both datasets, while anatomy-aware stopping brings clearer gains in downstream Dice. Combining both gives the best overall performance while using fewer refinement steps than \emph{CtC} with \emph{image-only stopping}.

\subsection{\textcolor{StreamLightPink!70!black}{Learning Beyond Proposed Stops (RQ3)}}
\label{sec:exp_phenomenon}

\begin{figure*}[t]
\centering
\includegraphics[width=1.00\linewidth]{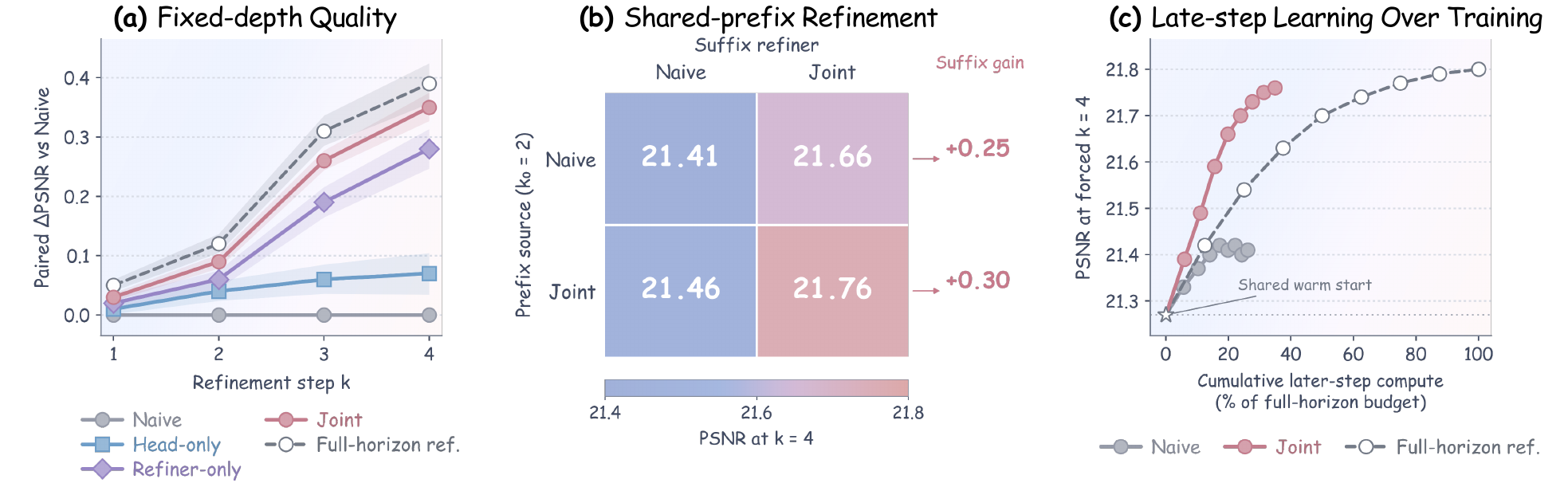}
\vspace{-16pt}
\caption{\textbf{Why does \cont{continuation} help later refinement?}
\textbf{(a)} At the same refinement depths, continuation improves later-step quality, especially with direct refiner supervision.
\textbf{(b)} With the first two states fixed as the prefix, \emph{Joint} still produces stronger later refinements.
\textbf{(c)} \emph{Joint} approaches \emph{full-horizon} quality with substantially less later-step training compute.}
\vspace{-4pt}
\label{fig:mechanism_refine}
\end{figure*}

\begin{figure*}[t]
\centering
\includegraphics[width=1.00\linewidth]{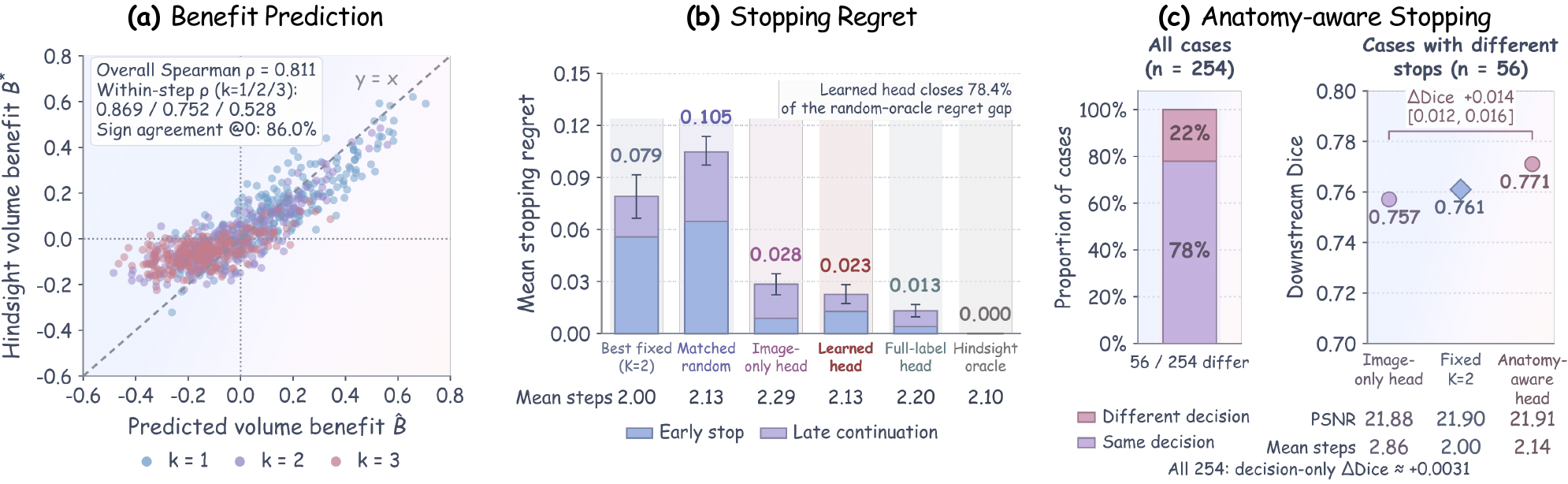}
\vspace{-16pt}
\caption{\textbf{How does \streamrefine learn when to \stopc{stop}?}
\textbf{(a)} \emph{Predicted benefit} agrees with \emph{hindsight benefit} across cases and refinement steps.
\textbf{(b)} On the same completed held-out trajectories, the learned
head has lower stopping regret than fixed, random, and image-only rules, and approaches a full-label head trained with complete
trajectory supervision.
\textbf{(c)} On cases where the two heads choose different stops,
\emph{anatomy-aware stopping} improves downstream Dice and also outperforms always stopping at $K=2$.}
\vspace{-12pt}
\label{fig:mechanism_stop}
\end{figure*}

We study later-refinement learning on BraTS T2w$\rightarrow$T2f,
asking whether \cont{continuation} improves later refinements beyond \stopc{stopping} decisions. All variants share the same warm start, training setup, and number of optimization updates.
\textbf{\emph{Naive}} uses no continuation,
\textbf{\emph{Head-only}} uses it only for head supervision, and
\textbf{\emph{Refiner-only}} uses it only for later-refiner training.
\textbf{\emph{Joint}} (\streamrefine) uses both, with
\textbf{\emph{Full-horizon}} training as a reference.

\textbf{Do later refinements improve?}
We disable stopping and evaluate all variants at the same refinement depths on the same cases (Fig.~\ref{fig:mechanism_refine}(a)).
At $k=4$, PSNR gains over \emph{Naive} are 0.07, 0.28, and 0.35 for \emph{Head-only}, \emph{Refiner-only}, and \emph{Joint}, respectively, compared with 0.39 for \emph{full-horizon} training.
\emph{Joint} therefore recovers about 90\% of the \emph{full-horizon} improvement.
The \emph{Head-only} and \emph{Refiner-only} gains are also numerically close to additive, suggesting that improved stopping feedback and direct later-refiner supervision provide largely complementary benefits.

\textbf{Do gains come only from better prefixes?}
We treat the first two refinement states as the \emph{prefix}, i.e., the preceding history for later refinement, and independently swap the prefix and suffix refiner (Fig.~\ref{fig:mechanism_refine}(b)).
Changing the suffix refiner contributes about 0.25--0.30 in PSNR, while changing the prefix contributes only 0.05--0.10.
This suggests that most of the gain comes from stronger later refinements rather than better preceding states.

\textbf{Can we approach full-horizon quality efficiently?}
We next measure progress against cumulative later-step training compute. \emph{Joint} reaches a PSNR of 21.76, within 0.04 of the 21.80 \emph{full-horizon} reference, while using only 35\% of its later-step training compute (Fig.~\ref{fig:mechanism_refine}(c)).
\emph{Naive} instead plateaus at 21.41 as later states receive limited training, whereas \emph{Joint} continues improving beyond the shared warm start. This indicates that \cont{occasional continuation} captures most of the \emph{full-horizon} later-refinement gain without training every trajectory to the maximum depth.


\begin{streamhighlight}{}
\cont{Occasional continuation} helps the model learn better later refinements,
while using much less later-step training compute than full-horizon training.
\end{streamhighlight}


\subsection{\textcolor{StreamRed!88!black}{Learning When to Stop (RQ4)}}
\label{sec:exp_mechanism}

We examine whether the learned head chooses useful \stopc{stopping} points.
For quantitative analysis on BraTS T2w$\rightarrow$T2f, we freeze the refiner,
complete held-out trajectories to $K_{\max}=4$ offline, and apply all
stopping rules to the same volume-level states.

\textbf{Can the head tell when to continue?}
We compare predicted and hindsight \emph{Continue Benefit} at $k=1,2,3$
on the same completed trajectories (Fig.~\ref{fig:mechanism_stop}(a)).
They show strong overall agreement ($\rho=0.811$), which remains within
each step ($\rho=0.869/0.752/0.528$ for $k=1/2/3$).
Their signs also agree in 86.0\% of cases, indicating consistent
\cont{continue}-or-\stopc{stop} decisions.

\textbf{Does learning improve stopping decisions?}
We measure stopping regret, the extra cost relative to the best stop found from the completed trajectory.
The learned head achieves much lower regret than \emph{matched-random stopping} (0.023 vs.\ 0.105) at the same average of 2.13 steps, and also improves over \emph{fixed $K=2$} (0.079) (Fig.~\ref{fig:mechanism_stop}(b)).
It closes about 78\% of the random-to-oracle regret gap and approaches
the full-label head (0.013), which uses complete trajectory labels
during training. Consistently, stops that still leave positive \emph{hindsight benefit} decrease from 43.6\% to 23.9\% for \emph{image-only stopping} and from 36.4\% to 18.9\% for \emph{anatomy-aware stopping} (Appendix~\ref{app:stopping}).

\textbf{Why include anatomy in stopping?}
The \emph{anatomy-aware} and \emph{image-only} heads choose different stops for 56 of 254 cases (Fig.~\ref{fig:mechanism_stop}(c)).
On these cases, \emph{anatomy-aware stopping} improves Dice from 0.757 to 0.771 with fewer steps, and also exceeds \emph{fixed $K=2$} (0.761) at similar PSNR.
Across all cases, changing the stop alone gives about $+0.003$ Dice, smaller than the $+0.015$ overall gain in Table~\ref{tab:ablation}, indicating an additional training-time effect.

\begin{figure*}[t]
\centering
\includegraphics[width=1.00\linewidth]{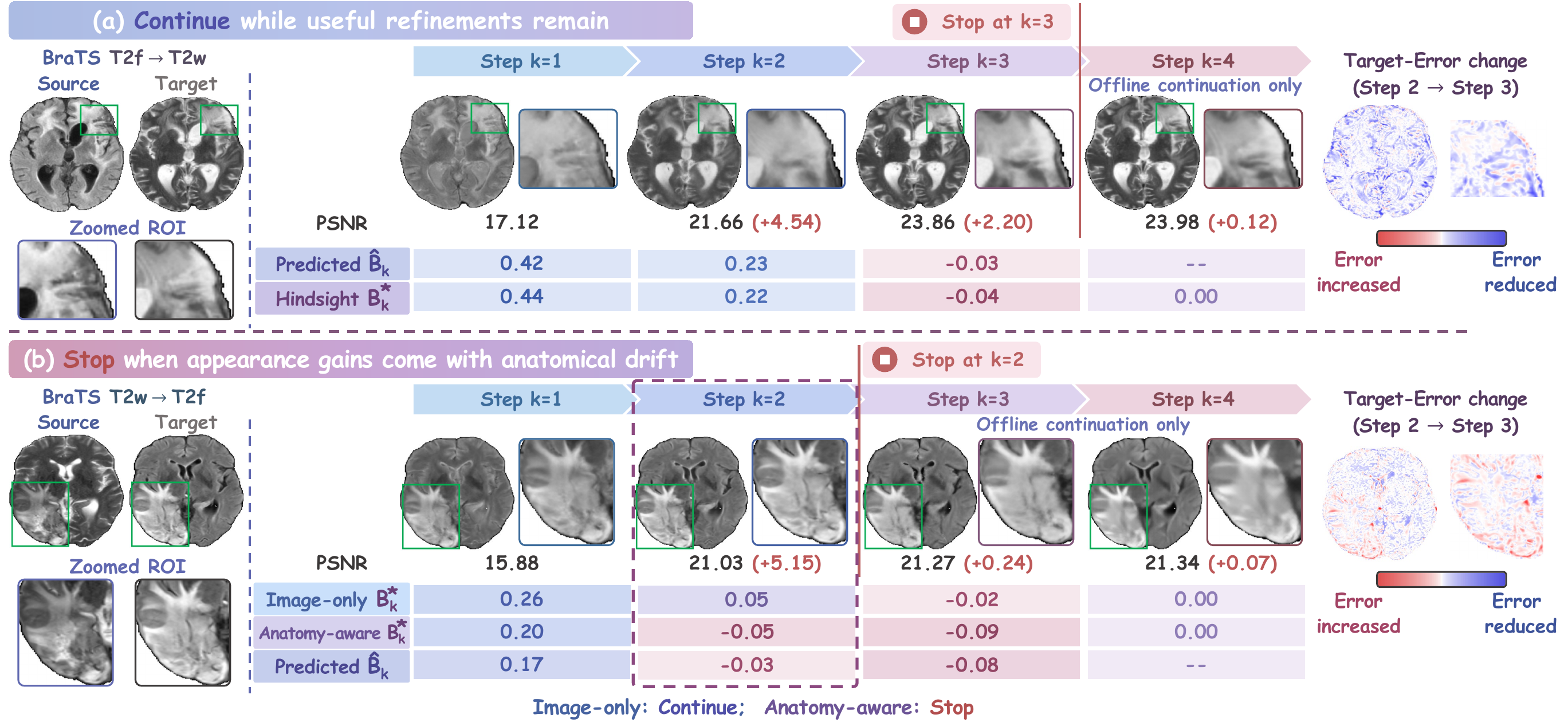}
\vspace{-16pt}
\caption{\textbf{Visualization of \stopc{stopping} decisions.} \textbf{In (a)}, \streamrefine stops at $k=3$ when both \emph{predicted} and \emph{hindsight benefits} become non-positive. \textbf{In (b)}, Step 3 slightly improves PSNR, but the \emph{anatomy-aware benefit} is already negative at \(k=2\), leading to an earlier stop.}
\vspace{-12pt}
\label{fig:qualitative_stop}
\end{figure*}

Qualitative examples in Fig.~\ref{fig:qualitative_stop} illustrate how \streamrefine adapts its \stopc{stopping} decisions to the remaining refinement value. Case (a) \cont{continues} while later corrections remain useful, whereas case (b) \stopc{stops} earlier when a small PSNR gain is accompanied by anatomical drift.


\emph{Overall}, Secs.~\ref{sec:exp_phenomenon} and~\ref{sec:exp_mechanism} help explain the gain in Table~\ref{tab:brats24}.
At forced $k=4$, the \emph{CtC}-trained refiner reaches 21.76 PSNR,
compared with 21.41 for the compute-matched \emph{Fixed-K Refine}.
Adaptive stopping then removes 47\% of refinement steps with only a
0.08 decrease, retaining a 0.27 gain at 2.13 steps.
In contrast, \emph{Post-hoc Stop} only selects among states of a fixed
refiner.

\begin{streamhighlight}
Learned \stopc{stopping} makes better use of refinement steps, while
\emph{anatomy-aware} decisions help avoid unnecessary anatomical changes.
\end{streamhighlight}

\section{Conclusion}
\label{sec:conclusion}

We propose \streamrefinecolor, a framework for learning when to \stopc{stop} iterative 3D medical image translation without sacrificing the learning of later refinements. Its \cont{Continue-to-Check} training \cont{occasionally continues} beyond \stopc{proposed stops}, allowing the same trajectories to improve later refinement and supervise when further refinement remains worthwhile.
Across diverse translation tasks, \streamrefine improves the quality--efficiency trade-off, while our analyses show that continuation strengthens later refinements and supports more effective stopping decisions. We hope this work helps illuminate how adaptive stopping can be learned together with iterative refinement in medical image translation.

\subsubsection*{AI Use Statement}
Generative AI tools were used to aid and polish manuscript writing, support literature retrieval and discovery, including identifying relevant related work, and provide assistance during research ideation and experimental development. All AI-assisted suggestions and outputs were independently reviewed and verified by the authors. The research ideas, methodological design, experimental results, and scientific claims were developed and validated by the authors, who take full responsibility for the final content of the paper.


\bibliography{iclr2027_conference}
\bibliographystyle{iclr2027_conference}

\clearpage
\clearpage

\begin{center}
    {\LARGE\bfseries Appendix Contents}
\end{center}

{
\hypersetup{linktoc=page}
\startcontents[appendix]
\printcontents[appendix]{l}{1}{\setcounter{tocdepth}{2}}
}

\clearpage

\appendix
\section*{Appendix}

\section{Datasets}
\label{app:dataset}

\textbf{BraTS 2024.}
Our BraTS 2024~\citep{de20242024} experiments combine three cohorts, namely post-treatment adult glioma (GLI), brain metastases (MET), and pediatric brain tumors (PED).
For each subject, four co-registered MRI modalities are available, including T1n, T1c, T2w, and T2f, along with tumor annotations.
These annotations are excluded from translation training and used only for ROI-based and downstream evaluation.
We randomly divide the subjects into training and validation sets using a 9:1 ratio.

\textbf{SynthRAD 2025.}
We use the head-and-neck and abdominal subsets of the multi-center SynthRAD 2025 dataset~\citep{https://doi.org/10.1002/mp.17981}.
The dataset contains paired MRI--CT and CBCT--CT scans prepared for radiotherapy applications.
Following the released preprocessing, the paired scans are spatially aligned and form corresponding 3D source and target volumes for our translation tasks.
We adopt the official training and validation partitions.

\textbf{AutoPET.}
AutoPET~\citep{dexl2026autopet3} contains paired whole-body PET and CT scans together with tumor-lesion annotations.
We construct CT$\rightarrow$PET and PET$\rightarrow$CT translation tasks from the paired volumes, which span anatomical regions such as the brain, pelvis, and abdomen. The lesion annotations are not used during translation training and are retained only for ROI-based and downstream evaluation. We use the official training and validation splits.

Dataset splits and subject counts for all translation tasks are provided in Table~\ref{tab:dataset_statistics}. 
A subject-disjoint subset of the training data is held out for model selection and hyperparameter tuning, whereas the validation subjects reported in the table are reserved exclusively for final evaluation. 
All model and hyperparameter settings are finalized before evaluation on the validation set.

\begin{table}[h]
\centering
\caption{\textbf{Summary of datasets and translation tasks.}
We report the number of subjects used for training and validation for each task.}
\setlength{\tabcolsep}{2.0mm}
\resizebox{0.75\linewidth}{!}{
\begin{tabular}{cccc}
\toprule
\textbf{Dataset} & \textbf{Translation Direction} & \textbf{Training} & \textbf{Validation} \\
\midrule

\multirow{5}{*}{\shortstack{BraTS 2024\\\citep{de20242024}}}
& T2w$\rightarrow$T2f & 2,280 & 254 \\
& T1c$\rightarrow$T1n & 2,280 & 254 \\
& T2f$\rightarrow$T2w & 2,280 & 254 \\
& T1n$\rightarrow$T2w & 2,280 & 254 \\
& T1n$\rightarrow$T1c & 2,280 & 254 \\

\midrule

\multirow{3}{*}{\shortstack{SynthRAD 2025\\\citep{https://doi.org/10.1002/mp.17981}}}
& MRI$\rightarrow$CT & 407 & 106 \\
& CT$\rightarrow$MRI & 407 & 106 \\
& CBCT$\rightarrow$CT & 622 & 152 \\

\midrule

\multirow{2}{*}{\shortstack{AutoPET\\\citep{dexl2026autopet3}}}
& CT$\rightarrow$PET & 1,279 & 323 \\
& PET$\rightarrow$CT & 1,279 & 323 \\

\bottomrule
\end{tabular}
}
\label{tab:dataset_statistics}
\end{table}

\section{Additional Method Details}
\label{app:train_detail}

\subsection{3D Stream Refinement Architecture}
\label{app:stream_arch}
Our backbone follows the self-generated AR rollout of
Self Forcing~\citep{NEURIPS2025_f4823f83}, adapted from video generation to volumetric refinement. Instead of generating video frames, \streamrefine autoregressively generates a sequence of complete 3D latent states. During training and inference, each refinement state is conditioned on the source volume and the model's own previously generated states, matching the self-rollout setting used at inference.

We use a frozen VidTok-KL tokenizer~\citep{tang2024vidtok} to represent each medical volume as a continuous 3D latent tensor. The tokenizer's temporal dimension is interpreted as anatomical depth only for volumetric encoding; autoregression is performed along the refinement axis rather than along anatomical slices. For our main setting, a $192\times192\times96$ image crop is compressed to a $24\times24\times24$ latent crop with 16 channels.

The refiner $G_\theta$ is implemented as a shared 3D Causal DiT. Each latent state is divided into $2\times2\times2$ 3D patches, and three-dimensional rotary positional embeddings encode their locations along the depth, height, and width axes. Spatial tokens within the current 3D state are modeled jointly, while causal dependence is maintained across refinement states so that state $k$ only uses the source and history $z_{<k}$. The same model parameters are shared across all refinement steps.

For each refinement step, we define the flow starting point as
\begin{equation}
a_k =
\begin{cases}
\eta, & k=1,\\
\operatorname{sg}(z_{k-1}), & k\geq2,
\end{cases}
\end{equation}
where $\eta\sim\mathcal{N}(0,I)$ and $\operatorname{sg}(\cdot)$ denotes
stop-gradient. The first state is therefore generated from noise, while
each subsequent state starts from the previous prediction and directly
refines it toward the target rather than regenerating it from scratch.
Training and inference use the same starting point $a_k$, with inference
following the same four-step Euler solver for rectified flow~\citep{liu2023flow, lipman2023flow}.

For state $\mathbf{z}_k$, the feature $\mathbf{h}_k$ is obtained from the final normalized hidden tokens of the current refinement state after the 3D Causal DiT. These tokens already incorporate the previous refinement states through causal self-attention and the source volume through source cross-attention. We apply validity-weighted mean pooling over the current-state tokens, where each token is weighted by the valid fraction of its 3D patch. The pooled feature is detached and passed through a lightweight LayerNorm--Linear head to predict $\widehat B_k$, so the stopping loss updates only the head parameters.

\subsection{Pair-Invariant Relations as a Structural Proxy}
\label{app:pir}

PIR measures structural change using local relations that are shared by a paired source and target. Since the two volumes are spatially aligned, anatomical structure should remain similar across modalities even when image appearance changes. PIR therefore compares relations between nearby latent features rather than their absolute values.

Let $\mathbf{z}_s$ and $\mathbf{z}_t$ denote the frozen tokenizer latents of the paired source and target, and let $\mathbf{z}_k$ denote a predicted refinement state. For a latent position $i$ and spatial offset $\delta$, we define the local relation
\begin{equation}
    r_{i,\delta}(z)
    =
    \cos\!\left(\mathbf{z}_i, \mathbf{z}_{i+\delta}\right),
\end{equation}
where the cosine similarity measures how similar the feature vectors are at two nearby locations. We use a small fixed set of offsets
$\Delta=\{(2,0,0),(0,1,0),(0,0,1)\}$ in $(D,H,W)$ order, where the two-step depth offset compensates for the smaller compression ratio along depth.

Not all local relations are equally preserved across modalities. We therefore assign each relation a reliability weight based on its agreement between the paired source and target,
\begin{equation}
    w_{i,\delta}
    =
    \left(
    1-\frac{1}{2}
    \left|
    r_{i,\delta}(\mathbf{z}_s)-r_{i,\delta}(\mathbf{z}_t)
    \right|
    \right)^2.
\end{equation}
Relations that are already similar between the source and target receive larger weights, while modality-dependent relations are downweighted.

The PIR structural error of refinement state $\mathbf{z}_k$ is then
\begin{equation}
\label{eq:pir}
    A_k
    =
    \frac{1}{|\mathcal{E}|}
    \sum_{(i,\delta)\in\mathcal{E}}
    w_{i,\delta}
    \left|
    r_{i,\delta}(z_k)-r_{i,\delta}(\mathbf{z}_t)
    \right|,
\end{equation}
where $\mathcal{E}$ contains valid neighboring pairs within the anatomical region. Because PIR emphasizes local relations that remain consistent across the paired modalities, a larger $A_k$ indicates that the prediction has moved further away from these shared structural relations, providing a proxy for anatomical drift. By construction, $A(\mathbf{z}_t)=0$.

PIR is computed without gradient and is used only to construct the stopping target in Sec.~\ref{sec:continue_benefit}; it does not directly supervise the refiner.

\subsection{Refiner Training Objective}
\label{app:refiner_loss}

Given the step-specific starting point $a_k$ defined in Appendix~\ref{app:stream_arch}, the target latent $y$, and flow time $t\in[0,1]$, we construct
\begin{equation}
\label{eq:refiner_v}
y_t^{(k)}=(1-t)a_k+t y,
\qquad
v_k^*=y-a_k.
\end{equation}
Conditioned on the source and previous refinement states, $G_\theta$ predicts $\hat v_k$ and is optimized with
\begin{equation}
    \ell_k^{\mathrm{flow}}
    =
    \left\|
        \hat v_k-v_k^*
    \right\|_{\mathcal{M}}^2,
\end{equation}
where $\mathcal{M}$ denotes the valid latent region. We additionally form the corresponding target estimate
\begin{equation}
    \hat y_k = y_t^{(k)} + (1-t)\hat v_k
\end{equation}
and encourage it to match the paired target with
\begin{equation}
    \ell_k^{\mathrm{lat}}
    =
    \left\|
        \hat y_k-y
    \right\|_{\mathcal{M},1}.
\end{equation}

The paired refinement objective is

\begin{equation}
\label{eq:refiner_loss}
    \ell_k^{\mathrm{ref}}
    =
    \ell_k^{\mathrm{flow}}
    +
    \ell_k^{\mathrm{lat}}.
\end{equation}
This loss trains the model to improve each refinement state. In contrast, PIR is used only to determine whether further refinement is worthwhile and is not included in $\ell_k^{\mathrm{ref}}$.

We additionally apply the DMD objective~\citep{NEURIPS2024_54dcf253, Yin_2024_CVPR} of CausVid~\citep{Yin_2025_CVPR} and Self Forcing~\citep{NEURIPS2025_f4823f83} to each generated state \(z_k\). A frozen teacher estimates the source-conditioned target-volume score, while a shared fake-score network estimates the generated-volume score conditioned on the source and refinement index \(k\). Both networks use the same Gaussian corruption schedule. Their score difference provides the DMD generator update through the standard stop-gradient surrogate. The fake-score network is trained separately using denoising supervision on detached generated states. DMD is evaluated on the self-generated states \(z_k\). The paired refinement loss in Eqs.~\ref{eq:refiner_v}-\ref{eq:refiner_loss} uses a separate random-time flow-regression evaluation with the same starting state and generated history.

\subsection{Reach Correction}
\label{app:reach_correction}

The reach correction follows directly from the continuation rule.
Conditioning on the current model and all rollout randomness except
the continuation draw $S$, let $\mathcal{T}$ denote the corresponding
potential \emph{full-horizon} trajectory and $\hat{\tau}$ its first proposed stop. Let $R_k\in\{0,1\}$ indicate whether refinement state $k$ is executed. States up to $\hat{\tau}$ are always reached, while later states are reached only when continuation is selected. Therefore,
\begin{equation}
    p_k
    =
    \Pr_S(R_k=1\mid\mathcal{T})
    =
    \begin{cases}
        1, & k\leq\hat{\tau},\\
        \epsilon, & k>\hat{\tau}.
    \end{cases}
\end{equation}
Weighting an observed loss by its inverse reach probability gives
\begin{equation}
    \mathbb{E}_S\left[
        \frac{R_k}{p_k}\ell_k^{\mathrm{ref}}
        \,\middle|\,\mathcal{T}
    \right]
    =
    \ell_k^{\mathrm{ref}}.
\end{equation}
Thus, later states receive weight $1/\epsilon$ when executed, while
earlier states keep unit weight. This recovers each state's expected
loss contribution for the current rollout under the same
stop-gradient convention as \emph{full-horizon} training. The proposed stop, reach probabilities, and sampling weights are treated as constants during backpropagation.

Benefit-head supervision is handled similarly, but its target $B_k^*$
requires a complete trajectory. A trajectory that naturally reaches
$K_{\max}$ receives unit weight, while an early-stopping trajectory
completed through \emph{Continue-to-Check} receives weight
$1/\epsilon$. If an early stop is not overridden, the complete benefit
target is unavailable and no head loss is applied. Accordingly,
\begin{equation}
    w_{\mathrm{stop}}
    =
    \begin{cases}
        1, & \hat{\tau}=K_{\max},\\
        1/\epsilon, &
        \hat{\tau}<K_{\max}\ \text{and continuation is selected},\\
        0, & \text{otherwise}.
    \end{cases}
\end{equation}
The resulting head loss is
\begin{equation}
\mathcal{L}_{\mathrm{stop}}
=
\frac{w_{\mathrm{stop}}}{K_{\max}-1}
\sum_{k=1}^{K_{\max}-1}
\ell_k^{\mathrm{stop}} .
\end{equation}
The refiner loss is
\begin{equation}
    \mathcal{L}_{\mathrm{ref}}
    =
    \frac{1}{K_{\max}}
    \sum_{k=1}^{K_{\max}}
    \frac{R_k}{p_k}\ell_k^{\mathrm{ref}}.
\end{equation}
\begin{equation}
\mathcal L_{\mathrm{DMD}}
=
\frac{1}{K_{\max}}
\sum_{k=1}^{K_{\max}}
\frac{R_k}{p_k}
\ell^{\mathrm{DMD}}_k.
\end{equation}
This averages the reweighted losses over the fixed refinement horizon.
For the default $\epsilon=0.15$, continued states receive weight
$1/\epsilon\approx6.67$. This inverse weighting increases sampling
variance for sparsely reached later states, while preserving their
conditional expected contribution. In practice, we use the fixed
$K_{\max}$ normalization above together with global gradient clipping
at $1.0$ as described in Appendix~\ref{app:train_infer}.

\subsection{Benefit Scale Calibration}
\label{app:benefit_calibration}

We estimate $s_L$ and $s_A$ from \emph{fixed-horizon} training trajectories.
For each metric, we collect its values across cases and refinement states and use the 75th percentile of its absolute deviation from the median as the scale, with a minimum value of $10^{-6}$. The resulting scales are computed once and kept fixed when constructing \emph{Continue Benefit}.

\section{More Implementation Details}
\label{app:imple}

\subsection{Volume Latent Generation}
\label{app:latent_cache}

Before stream AR training, we use the frozen non-causal VidTok-KL-488-16chn tokenizer~\citep{tang2024vidtok} to precompute full-volume continuous latent representations for all modalities. We extract the deterministic posterior mean, yielding 16-channel latents without stochastic sampling. Each modality is encoded and cached independently, while all modalities from the same case share spatial preprocessing, spatial grids, padding, and tile coordinates to preserve voxel-wise correspondence, with intensity normalization performed separately for each modality. Full-volume latents are constructed through overlapping tiled encoding with 25\% overlap, followed by weighted blending of the tile-wise posterior means. Each cache stores the resulting continuous latent tensor, together with latent-space validity and anatomy masks and spatial metadata. During autoregressive training, spatially aligned, fixed-size source–target latent windows are sampled from these cached representations, avoiding repeated execution of the VidTok encoder.

\subsection{Training and Inference Details}
\label{app:train_infer}

\begin{table}[t]
\centering
\caption{\textbf{Preprocessing settings across datasets and imaging modalities.}
$P_q$ refers to the $q$th percentile calculated separately for each volume and modality, while $P_q^{+}$ denotes the corresponding percentile over positive-valued voxels.}
\setlength{\tabcolsep}{1.0mm}
\renewcommand{\arraystretch}{1.05}
\resizebox{\linewidth}{!}{%
\begin{tabular}{l*{4}{>{\centering\arraybackslash}p{1.0cm}}*{5}{c}}
\toprule
\textbf{Dataset}
& \multicolumn{4}{c}{\textbf{BraTS 2024}}
& \multicolumn{3}{c}{\textbf{SynthRAD 2025}}
& \multicolumn{2}{c}{\textbf{AutoPET}} \\
\cmidrule(lr){2-5}
\cmidrule(lr){6-8}
\cmidrule(lr){9-10}
\textbf{Modality}
& T1n & T1c & T2w & T2f
& CT & CBCT & MRI
& CT & PET \\
\midrule

Spatial orientation
& \multicolumn{4}{c}{RAS}
& \multicolumn{3}{c}{RAS}
& \multicolumn{2}{c}{RAS} \\

Spatial spacing
& \multicolumn{4}{c}{Determined by volume resizing}
& \multicolumn{3}{c}{Original spacing}
& \multicolumn{2}{c}{Original spacing} \\

Foreground criterion
& \multicolumn{4}{c}{$x>0$}
& $x>-950$ & $x>-950$ & $x>0$
& $x>-950$ & $x>0$ \\

Clipping range
& \multicolumn{4}{c}{$[P_{0.5},P_{99.5}]$}
& $[-1000,1000]$ & $[-1000,1000]$ & $[P_{0.5}^{+},P_{99.5}^{+}]$
& $[-1000,1000]$ & $[P_{0.5}^{+},P_{99.5}^{+}]$ \\

Intensity scaling
& \multicolumn{4}{c}{$[-1,1]$}
& \multicolumn{3}{c}{$[-1,1]$}
& \multicolumn{2}{c}{$[-1,1]$} \\

Spatial resizing
& \multicolumn{4}{c}{$256\times256\times128$}
& \multicolumn{3}{c}{No fixed resizing; variable size}
& \multicolumn{2}{c}{No fixed resizing; variable size} \\

Data augmentation
& \multicolumn{4}{c}{Random rotations and flips}
& \multicolumn{3}{c}{Random rotations and flips}
& \multicolumn{2}{c}{Random rotations and flips} \\

\bottomrule
\end{tabular}
}
\label{tab:preprocessing}
\end{table}

\textbf{Data Preprocessing.}
We adopt dataset-specific preprocessing to account for differences in image intensity distributions and spatial resolution across modalities, with the detailed settings summarized in Table~\ref{tab:preprocessing}.
For BraTS 2024~\citep{de20242024}, each volume is resampled to a common size of $256\times256\times128$.
In contrast, SynthRAD 2025~\citep{https://doi.org/10.1002/mp.17981} and AutoPET~\citep{dexl2026autopet3} exhibit considerable variation in native volume size across subjects, so we retain their original full-volume dimensions rather than enforcing a fixed spatial shape.
For every paired sample, the source and target images are kept on an identical spatial grid during preprocessing to maintain voxel-wise correspondence.

\textbf{Tokenization and Stream Generation.}
We use the frozen non-causal VidTok-KL~\citep{tang2024vidtok} tokenizer and cached posterior-mean latents described in Appendix~\ref{app:latent_cache}.
Its compression ratio of $(8,8,4)$ in $(H,W,D)$ maps each
$192\times192\times96$ image crop to a $24\times24\times24$
latent grid with 16 channels. The 3D Causal DiT operates on $2\times2\times2$ latent patches, conditioned on the source and previously generated refinement states. We use $K_{\max}=4$ with four Euler integration steps per state. The first state starts from Gaussian noise~\citep{liu2023flow, lipman2023flow}, while subsequent states refine the detached previous prediction.

\textbf{Pretraining and initialization.}
For each task, we pretrain a source-conditioned non-AR 3D diffusion model on paired training volumes using the same tokenizer and spatial conditioning setup. Its checkpoint initializes the compatible parameters of the AR refiner and the fake-score network, and a frozen copy serves as the DMD teacher. The shared full-horizon warm start adapts the refiner to its own generated histories using paired refinement supervision before Continue-to-Check is activated. All internal variants use the same teacher and initialization. During post-training, generator and fake-score updates alternate, while the benefit head is optimized using \(\mathcal L_{\mathrm{stop}}\) on detached features.

\textbf{Optimization.}
We jointly train the refiner and benefit head for 100k optimization
steps using AdamW with $(\beta_1,\beta_2)=(0.9,0.95)$.
The learning rate increases to $5\times10^{-5}$ during warmup
and then follows a cosine decay schedule.
We use bfloat16 mixed precision and clip the global gradient norm
to $1.0$.
Batch sizes are 6, 8, and 6 for BraTS 2024, SynthRAD 2025,
and AutoPET, respectively. All experiments are conducted on a single NVIDIA GeForce RTX 5090 GPU. Dataset-specific model configurations are summarized in Table~\ref{tab:ar_configuration}.

\textbf{Inference.}
For all datasets, whole-volume synthesis uses sliding windows of
$192\times192\times96$ voxels, corresponding to
$24\times24\times24$ latent windows, with 25\% overlap.
Within each window, KV caching reuses source and refinement-history
features during flow integration.
At each refinement step, overlapping predictions are fused using
Gaussian-weighted blending to form a complete latent volume.
The fused state supplies the history for subsequent refinement,
with the stopping decision shared across the volume as detailed below.
The final latent volume is decoded by the frozen VidTok decoder.
Inference requires neither paired targets, PIR computation,
nor \emph{Continue-to-Check} exploration.

\textbf{Volume-level Stopping.}
For volumes that require sliding-window inference, we use a single
stopping decision for the entire volume rather than stopping each window
independently. At refinement step $k$, all windows are advanced
synchronously and their latent predictions are blended into a global
volume state. Let $\widehat B_{k,w}$ denote the benefit predicted for
window $w$. We aggregate the window scores as
\begin{equation}
\label{eqn:volume_stop}
    \widehat B_k^{\mathrm{vol}}
    =
    \frac{\sum_w \omega_w \widehat B_{k,w}}
         {\sum_w \omega_w},
\end{equation}
where $\omega_w$ is the validity- and overlap-aware weight of window $w$.
The whole volume stops when
$\widehat B_k^{\mathrm{vol}}\leq 0$ or $k=K_{\max}$; otherwise, the fused global state is used for the next refinement step. This synchronized decision keeps all windows at the same refinement depth and avoids inconsistencies caused by independently stopping overlapping windows. This aggregation serves as a practical surrogate for synchronized volume-level stopping rather than an exact evaluation of the fused-volume \emph{hindsight benefit}; its interpretation and limitations are discussed in Appendix~\ref{app:volume_stopping_interpretation}.

\begin{table}[t]
\centering
\caption{\textbf{Dataset-specific configurations} of the \streamrefine architecture, training procedure, and inference protocol.}
\setlength{\tabcolsep}{2.5mm}
\renewcommand{\arraystretch}{1.05}
\resizebox{0.95\linewidth}{!}{
\begin{tabular}{lccc}
\toprule
\textbf{Setting} & \textbf{BraTS 2024} & \textbf{SynthRAD 2025} & \textbf{AutoPET} \\
\midrule
\rowcolor{tablegray!80}
\multicolumn{4}{c}{\textit{Model Configurations}} \\
Layers         & 12 & 8 & 8 \\
Hidden dim       & 512 & 384 & 512 \\
Attention heads       & 8 & 8 & 8 \\
Patch size         & $2\times2\times2$ & $2\times2\times2$ & $2\times2\times2$ \\
$K_{\max}$        & 4 & 4 & 4 \\
Diffusion steps      & 4 & 4 & 4 \\
Parameters   & 51.19M & 19.39M & 34.37M \\
FLOPs      & 1734.8G & 711.2G & 1158.5G \\

\midrule
\rowcolor{tablegray!80}
\multicolumn{4}{c}{\textit{Training Settings}} \\
Optimizer  & AdamW & AdamW & AdamW  \\
Learning rate  & $5\mathrm{e}{-5}$ & $5\mathrm{e}{-5}$ & $5\mathrm{e}{-5}$  \\
$(\beta_1,\beta_2)$  & $(0.9, 0.95)$ & $(0.9, 0.95)$ & $(0.9, 0.95)$  \\
Learning rate schedule  & Warmup cosine & Warmup cosine & Warmup cosine  \\
Batch size  & 6 & 8 & 6  \\
Training steps  & 100k & 100k & 100k \\
Gradient clipping  & 1.0 & 1.0 & 1.0  \\
Precision  & bfloat16  & bfloat16 & bfloat16  \\
Training crop size    & $192\times192\times96$ & $192\times192\times96$ & $192\times192\times96$  \\
Latent window size  & $24\times24\times24$ & $24\times24\times24$ & $24\times24\times24$  \\

\midrule
\rowcolor{tablegray!80}
\multicolumn{4}{c}{\textit{Inference Settings}} \\
Inference protocol  & Sliding window inference & Sliding window inference & Sliding window inference  \\
Inference window size  & $192\times192\times96$ & $192\times192\times96$ & $192\times192\times96$  \\
Inference overlap  & 0.25 & 0.25 & 0.25  \\

\bottomrule
\end{tabular}
}
\label{tab:ar_configuration}
\end{table}

\subsection{Tokenizer Reconstruction Performance}
\label{app:tokenize_rec}

We use the publicly released VidTok-KL checkpoint
\href{https://huggingface.co/microsoft/VidTok/blob/main/checkpoints/vidtok_kl_noncausal_488_16chn.ckpt}
{\texttt{vidtok\_kl\_noncausal\_488\_16chn}}~\citep{tang2024vidtok} as the frozen visual tokenizer throughout all experiments.
As shown in Table~\ref{tab:vidtok_rec}, VidTok achieves consistently high reconstruction fidelity across all datasets and modalities, with PSNR ranging from $37.05$ to $40.68$ dB and SSIM from $0.969$ to $0.986$. The corresponding MAE remains low ($0.006$--$0.013$), indicating that the tokenizer preserves both image appearance and structural content well across heterogeneous medical imaging modalities.
These results support the use of the frozen VidTok latent space for subsequent medical image translation and iterative refinement.

\begin{table}[t]
\centering
\caption{\textbf{Reconstruction performance} of the VidTok tokenizer across different datasets and modalities. Averages are computed over all evaluated volumes before rounding.}
\setlength{\tabcolsep}{2.0mm}
\renewcommand{\arraystretch}{1.0}
\resizebox{0.60\linewidth}{!}{
\begin{tabular}{llccc}
\toprule
\textbf{Dataset} &
\textbf{Modality} &
PSNR$\uparrow$ &
SSIM$\uparrow$ &
MAE$\downarrow$ \\
\midrule

\multirow{5}{*}{BraTS 2024}
& T1n & 37.05 & 0.974 & 0.013 \\
& T1c & 37.67 & 0.981 & 0.013 \\
& T2w & 38.65 & 0.986 & 0.010 \\
& T2f & 37.45 & 0.978 & 0.013 \\
& Avg & 37.71 & 0.979 & 0.012 \\

\midrule

\multirow{4}{*}{SynthRAD 2025}
& MRI  & 38.07 & 0.973 & 0.013 \\
& CT   & 40.68 & 0.982 & 0.009 \\
& CBCT & 40.43 & 0.969 & 0.010 \\
& Avg  & 40.07 & 0.976 & 0.010 \\

\midrule

\multirow{3}{*}{AutoPET}
& CT  & 40.49 & 0.981 & 0.006 \\
& PET & 38.99 & 0.986 & 0.007 \\
& Avg & 39.74 & 0.983 & 0.007 \\

\bottomrule
\end{tabular}
}
\label{tab:vidtok_rec}
\end{table}

\subsection{Interpretation of Volume-Level Stopping}
\label{app:volume_stopping_interpretation}

\textbf{Volume-level aggregation.}
Eq.~\ref{eqn:volume_stop} aggregates crop-level benefit predictions
into a single stopping decision for the whole volume.
This keeps overlapping windows at the same refinement depth and
allows the fused state to be used consistently in the next step.
Because the crop-level benefit includes a maximum over future
refinement depths, this aggregation is a practical synchronized
stopping rule rather than an exact fused-volume utility.

To see the distinction, let
$\alpha_w=\omega_w/\sum_u\omega_u$ be the normalized window weight,
and let $g_{k,w,j}$ denote the net benefit of continuing window $w$
from step $k$ to a common future depth $j$:
\begin{equation}
g_{k,w,j}
=
(\bar L_{k,w}-\bar L_{j,w})
-\lambda_a(\bar A_{j,w}-\bar A_{k,w})
-\lambda_c(j-k).
\end{equation}
Then
\begin{equation}
\sum_w \alpha_w
\max_{k<j\le K_{\max}} g_{k,w,j}
\;\ge\;
\max_{k<j\le K_{\max}}
\sum_w \alpha_w g_{k,w,j}.
\end{equation}
The left side allows each window to favor a different future depth,
whereas the right side uses one shared depth for the volume.
The two coincide when the relevant windows favor the same future
depth, and the discrepancy grows when their refinement preferences
differ. Since the weights are normalized, it is not determined by
the number of windows alone, although more heterogeneous regions can
increase the disagreement.

\textbf{Relation to stopping evaluation.}
This comparison only clarifies the effect of aggregating crop-level
benefits; losses measured after overlapping windows are fused need
not be exactly additive across crops.
In practice, Sec.~\ref{sec:exp_mechanism} evaluates stopping on
shared volume-level trajectories.
The \emph{predicted} and \emph{hindsight benefits} obtain a correlation of $0.811$ with $86.0\%$ sign agreement, while the learned rule reduces stopping regret from $0.105$ for matched-random stopping to $0.023$.
These results support the use of Eq.~\ref{eqn:volume_stop} as a
practical volume-level stopping rule. Appendix~\ref{app:exp_sliding_window} further quantifies the aggregation gap and its effect on stopping decisions.

\section{Further Experimental Results}
\label{app:exp}

\subsection{Statistical Significance of Main Results}
\label{app:exp_significance}

Tables~\ref{tab:brats24_subject_stat} and~\ref{tab:synthrad_autopet_subject_stat} report subject-level variability together with paired statistical comparisons for the main results. Across the three datasets, the paired tests broadly agree with the performance trends in Tables~\ref{tab:brats24} and~\ref{tab:synthrad_autopet}, with \streamrefine showing consistent PSNR improvements and comparable or improved SSIM across most tasks. This provides additional subject-level support for the main quantitative results.

\begin{table}[t]
\centering
\setlength{\tabcolsep}{1.5mm}
\renewcommand\arraystretch{1.10}
\caption{\textbf{Subject-level statistical analysis on BraTS 2024}. 
We report the mean performance with subject-level standard deviations for five translation tasks.
Asterisks indicate statistically significant differences between each competing method and \streamrefine based on two-sided paired Wilcoxon signed-rank tests: 
$^{*}p<0.05$, $^{**}p<0.01$, and $^{***}p<0.001$. 
Subscripts denote subject-level standard deviations.}

\resizebox{\linewidth}{!}{
\begin{tabular}{lcccccc}
\toprule

\multirow{2}{*}{\textbf{Methods}}
&
\multicolumn{2}{c}{
  \cellcolor{TaskA}
  \textcolor{TaskAText}{\textbf{T2w$\to$T2f}}
}
&
\multicolumn{2}{c}{
  \cellcolor{TaskB}
  \textcolor{TaskBText}{\textbf{T1c$\to$T1n}}
}
&
\multicolumn{2}{c}{
  \cellcolor{TaskC}
  \textcolor{TaskCText}{\textbf{T2f$\to$T2w}}
}
\\

&
\cellcolor{TaskA}\textcolor{TaskAText}{PSNR$\uparrow$} &
\cellcolor{TaskA}\textcolor{TaskAText}{SSIM$\uparrow$} &

\cellcolor{TaskB}\textcolor{TaskBText}{PSNR$\uparrow$} &
\cellcolor{TaskB}\textcolor{TaskBText}{SSIM$\uparrow$} &

\cellcolor{TaskC}\textcolor{TaskCText}{PSNR$\uparrow$} &
\cellcolor{TaskC}\textcolor{TaskCText}{SSIM$\uparrow$}
\\
\midrule

I$^2$SB~\citep{pmlr-v202-liu23ai}
& \statcellgray{20.88}{***}{2.18} & \statcellgray{0.656}{***}{0.05}
& \statcellgray{24.72}{***}{2.03} & \statcellgray{0.821}{***}{0.04}
& \statcellgray{22.12}{***}{1.85} & \statcellgray{0.735}{***}{0.03}
\\

DBIM~\citep{ICLR2025_cb8a878d}
& \statcellgray{21.08}{***}{2.06} & \statcellgray{0.664}{***}{0.05}
& \statcellgray{24.97}{***}{1.97} & \statcellgray{0.827}{***}{0.04}
& \statcellgray{22.31}{***}{2.21} & \statcellgray{0.742}{***}{0.04}
\\

selfRDB~\citep{ARSLAN2025103747}
& \statcellgray{21.42}{***}{1.77} & \statcellgray{0.674}{***}{0.04}
& \statcellgray{25.16}{***}{1.98} & \statcellgray{0.834}{***}{0.05}
& \statcellgray{22.48}{***}{1.93} & \statcellgray{0.748}{***}{0.04}
\\

DM-SAM~\citep{PANG2026114148}
& \statcellgray{21.35}{***}{1.93} & \statcellgray{0.671}{***}{0.04}
& \statcellgray{25.23}{**}{1.72} & \statcellgray{0.832}{**}{0.03}
& \statcellgray{22.94}{**}{2.07} & \statcellgray{0.771}{***}{0.05}
\\

CRSG~\citep{11559110}
& \statcellgray{21.19}{**}{2.13} & \statcellgray{0.670}{*}{0.06}
& \statcellgray{25.31}{**}{2.16} & \statcellgray{0.834}{**}{0.04}
& \statcellgray{22.77}{***}{1.89} & \statcellgray{0.762}{***}{0.03}
\\

\midrule

\rowcolor{tableblue!50}
Fixed-$K$ Refine
& \statcellblue{21.41}{***}{2.02} & \statcellblue{0.679}{**}{0.04}
& \statcellblue{25.52}{***}{1.96} & \statcellblue{0.835}{***}{0.05}
& \statcellblue{22.89}{**}{2.18} & \statcellblue{0.766}{***}{0.04}
\\

\rowcolor{tablepurple!50}
Post-hoc Stop
& \statcellpurple{21.52}{**}{2.25} & \statcellpurple{0.678}{**}{0.04}
& \statcellpurple{25.64}{***}{2.23} & \statcellpurple{0.840}{*}{0.05}
& \statcellpurple{23.02}{***}{2.11} & \statcellpurple{0.769}{***}{0.05}
\\

\rowcolor{tablerose!50}
\textbf{\streamrefine}
& \textbf{\ourcellrose{21.68}{2.19}} & \textbf{\ourcellrose{0.681}{0.05}}
& \textbf{\ourcellrose{25.76}{2.36}} & \textbf{\ourcellrose{0.841}{0.06}}
& \textbf{\ourcellrose{23.14}{2.04}} & \textbf{\ourcellrose{0.776}{0.06}}
\\

\bottomrule
\end{tabular}
}

\vspace{2mm}

\resizebox{0.75\linewidth}{!}{
\begin{tabular}{lcccc}
\toprule

\multirow{2}{*}{\textbf{Methods}}
&
\multicolumn{2}{c}{
  \cellcolor{TaskD}
  \textcolor{TaskDText}{\textbf{T1n$\to$T2w}}
}
&
\multicolumn{2}{c}{
  \cellcolor{TaskE}
  \textcolor{TaskEText}{\textbf{T1n$\to$T1c}}
}
\\

&
\cellcolor{TaskD}\textcolor{TaskDText}{PSNR$\uparrow$} &
\cellcolor{TaskD}\textcolor{TaskDText}{SSIM$\uparrow$} &

\cellcolor{TaskE}\textcolor{TaskEText}{PSNR$\uparrow$} &
\cellcolor{TaskE}\textcolor{TaskEText}{SSIM$\uparrow$}
\\
\midrule

I$^2$SB~\citep{pmlr-v202-liu23ai}
& \statcellgray{22.25}{***}{2.29} & \statcellgray{0.739}{***}{0.04}
& \statcellgray{21.44}{***}{2.44} & \statcellgray{0.681}{***}{0.06}
\\

DBIM~\citep{ICLR2025_cb8a878d}
& \statcellgray{22.46}{***}{1.97} & \statcellgray{0.746}{***}{0.05}
& \statcellgray{21.76}{***}{2.12} & \statcellgray{0.688}{***}{0.05}
\\

selfRDB~\citep{ARSLAN2025103747}
& \statcellgray{22.68}{**}{2.19} & \statcellgray{0.761}{**}{0.05}
& \statcellgray{22.03}{***}{2.30} & \statcellgray{0.695}{***}{0.06}
\\

DM-SAM~\citep{PANG2026114148}
& \statcellgray{22.83}{***}{2.16} & \statcellgray{0.766}{***}{0.04}
& \statcellgray{22.08}{*}{2.43} & \statcellgray{0.697}{**}{0.04}
\\

CRSG~\citep{11559110}
& \statcellgray{22.78}{***}{2.28} & \statcellgray{0.759}{***}{0.04}
& \statcellgray{21.85}{**}{2.55} & \statcellgray{0.691}{***}{0.05}
\\

\midrule

\rowcolor{tableblue!50}
Fixed-$K$ Refine
& \statcellblue{23.25}{*}{2.42} & \statcellblue{0.779}{***}{0.03}
& \statcellblue{22.34}{***}{1.95} & \statcellblue{0.702}{***}{0.04}
\\

\rowcolor{tablepurple!50}
Post-hoc Stop
& \statcellpurple{23.18}{**}{1.86} & \statcellpurple{0.779}{***}{0.04}
& \statcellpurple{22.36}{***}{2.12} & \statcellpurple{0.700}{***}{0.03}
\\

\rowcolor{tablerose!50}
\textbf{\streamrefine}
& \textbf{\ourcellrose{23.31}{1.90}} & \textbf{\ourcellrose{0.778}{0.04}}
& \textbf{\ourcellrose{22.61}{2.38}} & \textbf{\ourcellrose{0.704}{0.04}}
\\

\bottomrule
\end{tabular}
}

\label{tab:brats24_subject_stat}
\end{table}

\begin{table}[t]
\centering
\setlength{\tabcolsep}{1.5mm}
\renewcommand\arraystretch{1.10}
\caption{\textbf{Subject-level statistical analysis on SynthRAD 2025 and AutoPET}. 
We report the mean performance with subject-level standard deviations for five translation tasks.
Asterisks indicate statistically significant differences between each competing method and \streamrefine based on two-sided paired Wilcoxon signed-rank tests:
$^{*}p<0.05$, $^{**}p<0.01$, and $^{***}p<0.001$.
Subscripts denote subject-level standard deviations.}

\resizebox{\linewidth}{!}{
\begin{tabular}{lcccccc}
\toprule

\multirow{3}{*}{\textbf{Methods}}
&
\multicolumn{6}{c}{
    \cellcolor{TaskB}
    \textcolor{TaskBText}{
        \textbf{SynthRAD 2025}
    }
}
\\

&
\multicolumn{2}{c}{
  \cellcolor{TaskA}
  \textcolor{TaskAText}{\textbf{MRI$\to$CT}}
}
&
\multicolumn{2}{c}{
  \cellcolor{TaskB}
  \textcolor{TaskBText}{\textbf{CBCT$\to$CT}}
}
&
\multicolumn{2}{c}{
  \cellcolor{TaskC}
  \textcolor{TaskCText}{\textbf{CT$\to$MRI}}
}
\\

&
\cellcolor{TaskA}\textcolor{TaskAText}{PSNR$\uparrow$} &
\cellcolor{TaskA}\textcolor{TaskAText}{SSIM$\uparrow$} &

\cellcolor{TaskB}\textcolor{TaskBText}{PSNR$\uparrow$} &
\cellcolor{TaskB}\textcolor{TaskBText}{SSIM$\uparrow$} &

\cellcolor{TaskC}\textcolor{TaskCText}{PSNR$\uparrow$} &
\cellcolor{TaskC}\textcolor{TaskCText}{SSIM$\uparrow$}
\\
\midrule

I$^{2}$SB~\citep{pmlr-v202-liu23ai}
& \statcellgray{20.27}{***}{1.82} & \statcellgray{0.689}{***}{0.07}
& \statcellgray{22.71}{***}{2.32} & \statcellgray{0.730}{***}{0.06}
& \statcellgray{17.94}{***}{2.11} & \statcellgray{0.642}{***}{0.06}
\\

DBIM~\citep{ICLR2025_cb8a878d}
& \statcellgray{20.53}{***}{2.29} & \statcellgray{0.697}{***}{0.06}
& \statcellgray{22.87}{***}{2.16} & \statcellgray{0.731}{**}{0.04}
& \statcellgray{18.19}{***}{1.98} & \statcellgray{0.654}{***}{0.03}
\\

selfRDB~\citep{ARSLAN2025103747}
& \statcellgray{20.81}{***}{1.95} & \statcellgray{0.708}{**}{0.08}
& \statcellgray{23.19}{*}{1.98} & \statcellgray{0.740}{**}{0.08}
& \statcellgray{18.48}{***}{1.83} & \statcellgray{0.670}{**}{0.05}
\\

DM-SAM~\citep{PANG2026114148}
& \statcellgray{21.09}{***}{2.20} & \statcellgray{0.712}{***}{0.06}
& \statcellgray{23.31}{**}{1.87} & \statcellgray{0.741}{***}{0.07}
& \statcellgray{18.87}{*}{2.10} & \statcellgray{0.679}{***}{0.04}
\\

CRSG~\citep{11559110}
& \statcellgray{20.62}{**}{2.06} & \statcellgray{0.694}{***}{0.07}
& \statcellgray{22.78}{***}{1.74} & \statcellgray{0.732}{***}{0.05}
& \statcellgray{18.61}{***}{2.09} & \statcellgray{0.668}{***}{0.05}
\\

\midrule

\rowcolor{tableblue!50}
Fixed-$K$ Refine
& \statcellblue{21.08}{***}{2.40} & \statcellblue{0.712}{**}{0.05}
& \statcellblue{23.54}{***}{2.19} & \statcellblue{0.751}{***}{0.04}
& \statcellblue{18.72}{**}{1.91} & \statcellblue{0.677}{**}{0.05}
\\

\rowcolor{tablepurple!50}
Post-hoc Stop
& \statcellpurple{21.16}{**}{2.31} & \statcellpurple{0.718}{**}{0.06}
& \statcellpurple{23.50}{***}{2.24} & \statcellpurple{0.748}{***}{0.04}
& \statcellpurple{18.84}{***}{2.20} & \statcellpurple{0.683}{**}{0.05}
\\

\rowcolor{tablerose!50}
\textbf{\streamrefine}
& \textbf{\ourcellrose{21.28}{2.19}} & \textbf{\ourcellrose{0.716}{0.06}}
& \textbf{\ourcellrose{23.63}{2.34}} & \textbf{\ourcellrose{0.753}{0.05}}
& \textbf{\ourcellrose{18.92}{2.04}} & \textbf{\ourcellrose{0.686}{0.07}}
\\

\bottomrule
\end{tabular}
}

\vspace{2mm}

\resizebox{0.75\linewidth}{!}{
\begin{tabular}{lcccc}
\toprule

\multirow{3}{*}{\textbf{Methods}}
&
\multicolumn{4}{c}{
    \cellcolor{TaskDEMid}
    \textcolor{TaskDEMidText}{
        \textbf{AutoPET}
    }
}
\\

&
\multicolumn{2}{c}{
  \cellcolor{TaskD}
  \textcolor{TaskDText}{\textbf{CT$\to$PET}}
}
&
\multicolumn{2}{c}{
  \cellcolor{TaskE}
  \textcolor{TaskEText}{\textbf{PET$\to$CT}}
}
\\

&
\cellcolor{TaskD}\textcolor{TaskDText}{PSNR$\uparrow$} &
\cellcolor{TaskD}\textcolor{TaskDText}{SSIM$\uparrow$} &

\cellcolor{TaskE}\textcolor{TaskEText}{PSNR$\uparrow$} &
\cellcolor{TaskE}\textcolor{TaskEText}{SSIM$\uparrow$}
\\
\midrule

I$^{2}$SB~\citep{pmlr-v202-liu23ai}
& \statcellgray{26.04}{***}{1.25} & \statcellgray{0.917}{**}{0.02}
& \statcellgray{23.25}{***}{0.92} & \statcellgray{0.889}{***}{0.02}
\\

DBIM~\citep{ICLR2025_cb8a878d}
& \statcellgray{25.97}{***}{1.39} & \statcellgray{0.920}{***}{0.03}
& \statcellgray{23.53}{***}{1.07} & \statcellgray{0.895}{***}{0.03}
\\

selfRDB~\citep{ARSLAN2025103747}
& \statcellgray{26.08}{***}{1.51} & \statcellgray{0.923}{**}{0.03}
& \statcellgray{23.67}{**}{1.01} & \statcellgray{0.901}{***}{0.02}
\\

DM-SAM~\citep{PANG2026114148}
& \statcellgray{26.72}{**}{1.42} & \statcellgray{0.938}{***}{0.03}
& \statcellgray{24.16}{**}{1.19} & \statcellgray{0.908}{*}{0.03}
\\

CRSG~\citep{11559110}
& \statcellgray{26.85}{***}{1.27} & \statcellgray{0.937}{**}{0.02}
& \statcellgray{23.98}{**}{1.12} & \statcellgray{0.903}{**}{0.02}
\\

\midrule

\rowcolor{tableblue!50}
Fixed-$K$ Refine
& \statcellblue{27.46}{**}{1.29} & \statcellblue{0.942}{**}{0.02}
& \statcellblue{24.30}{***}{1.03} & \statcellblue{0.909}{***}{0.02}
\\

\rowcolor{tablepurple!50}
Post-hoc Stop
& \statcellpurple{27.39}{***}{1.46} & \statcellpurple{0.944}{***}{0.03}
& \statcellpurple{24.35}{***}{1.10} & \statcellpurple{0.909}{***}{0.02}
\\

\rowcolor{tablerose!50}
\textbf{\streamrefine}
& \textbf{\ourcellrose{27.65}{1.38}} & \textbf{\ourcellrose{0.950}{0.02}}
& \textbf{\ourcellrose{24.46}{0.95}} & \textbf{\ourcellrose{0.912}{0.02}}
\\

\bottomrule
\end{tabular}
}

\label{tab:synthrad_autopet_subject_stat}
\end{table}

\subsection{Multi-seed Robustness Analysis}
\label{app:exp_seed}

\begin{table}[t]
\centering
\setlength{\tabcolsep}{1.2mm}
\renewcommand\arraystretch{1.10}
\caption{\textbf{Multi-seed robustness analysis on BraTS 2024}. 
We report the mean performance over three independent training runs, with subscripts denoting standard deviations across seeds.}

\resizebox{\linewidth}{!}{
\begin{tabular}{lccccccccc}
\toprule

\multirow{2}{*}{\textbf{Methods}}
&
\multicolumn{3}{c}{
    \cellcolor{TaskA}
    \textcolor{TaskAText}{
        \textbf{T2w$\rightarrow$T2f}
    }
}
&
\multicolumn{3}{c}{
    \cellcolor{TaskB}
    \textcolor{TaskBText}{
        \textbf{T1c$\rightarrow$T1n}
    }
}
&
\multicolumn{3}{c}{
    \cellcolor{TaskC}
    \textcolor{TaskCText}{
        \textbf{T2f$\rightarrow$T2w}
    }
}
\\

&
\cellcolor{TaskA}\textcolor{TaskAText}{PSNR$\uparrow$} &
\cellcolor{TaskA}\textcolor{TaskAText}{SSIM$\uparrow$} &
\cellcolor{TaskA}\textcolor{TaskAText}{FID$\downarrow$} &

\cellcolor{TaskB}\textcolor{TaskBText}{PSNR$\uparrow$} &
\cellcolor{TaskB}\textcolor{TaskBText}{SSIM$\uparrow$} &
\cellcolor{TaskB}\textcolor{TaskBText}{FID$\downarrow$} &

\cellcolor{TaskC}\textcolor{TaskCText}{PSNR$\uparrow$} &
\cellcolor{TaskC}\textcolor{TaskCText}{SSIM$\uparrow$} &
\cellcolor{TaskC}\textcolor{TaskCText}{FID$\downarrow$}
\\
\midrule

\rowcolor{tableblue!50}
Fixed-$K$ Refine
& \seedcellblue{21.39}{0.17} & \seedcellblue{0.678}{0.005} & \seedcellblue{47.5}{1.1}
& \seedcellblue{25.49}{0.21} & \seedcellblue{0.835}{0.004} & \seedcellblue{33.2}{0.8}
& \seedcellblue{22.93}{0.21} & \seedcellblue{0.765}{0.005} & \seedcellblue{34.4}{1.0}
\\

\rowcolor{tablepurple!50}
Post-hoc Stop
& \seedcellpurple{21.55}{0.18} & \seedcellpurple{0.679}{0.003} & \seedcellpurple{44.6}{0.8}
& \seedcellpurple{25.66}{0.19} & \seedcellpurple{0.840}{0.005} & \seedcellpurple{30.8}{1.3}
& \seedcellpurple{23.06}{0.15} & \seedcellpurple{0.771}{0.003} & \seedcellpurple{33.9}{0.9}
\\

\rowcolor{tablerose!50}
\textbf{\streamrefine}
& \textbf{\seedcellrose{21.71}{0.20}} & \textbf{\seedcellrose{0.682}{0.004}} & \textbf{\seedcellrose{43.1}{1.1}}
& \textbf{\seedcellrose{25.75}{0.17}} & \textbf{\seedcellrose{0.841}{0.003}} & \textbf{\seedcellrose{31.5}{0.9}}
& \textbf{\seedcellrose{23.17}{0.16}} & \textbf{\seedcellrose{0.778}{0.004}} & \textbf{\seedcellrose{31.6}{1.3}}
\\

\bottomrule
\end{tabular}
}

\vspace{2mm}

\resizebox{0.75\linewidth}{!}{
\begin{tabular}{lcccccc}
\toprule

\multirow{2}{*}{\textbf{Methods}}
&
\multicolumn{3}{c}{
    \cellcolor{TaskD}
    \textcolor{TaskDText}{
        \textbf{T1n$\rightarrow$T2w}
    }
}
&
\multicolumn{3}{c}{
    \cellcolor{TaskE}
    \textcolor{TaskEText}{
        \textbf{T1n$\rightarrow$T1c}
    }
}
\\

&
\cellcolor{TaskD}\textcolor{TaskDText}{PSNR$\uparrow$} &
\cellcolor{TaskD}\textcolor{TaskDText}{SSIM$\uparrow$} &
\cellcolor{TaskD}\textcolor{TaskDText}{FID$\downarrow$} &

\cellcolor{TaskE}\textcolor{TaskEText}{PSNR$\uparrow$} &
\cellcolor{TaskE}\textcolor{TaskEText}{SSIM$\uparrow$} &
\cellcolor{TaskE}\textcolor{TaskEText}{FID$\downarrow$}
\\
\midrule

\rowcolor{tableblue!50}
Fixed-$K$ Refine
& \seedcellblue{23.22}{0.22} & \seedcellblue{0.777}{0.004} & \seedcellblue{34.0}{0.8}
& \seedcellblue{22.36}{0.17} & \seedcellblue{0.703}{0.004} & \seedcellblue{41.4}{1.0}
\\

\rowcolor{tablepurple!50}
Post-hoc Stop
& \seedcellpurple{23.20}{0.16} & \seedcellpurple{0.778}{0.004} & \seedcellpurple{32.5}{0.8}
& \seedcellpurple{22.36}{0.19} & \seedcellpurple{0.702}{0.005} & \seedcellpurple{42.1}{1.3}
\\

\rowcolor{tablerose!50}
\textbf{\streamrefine}
& \textbf{\seedcellrose{23.34}{0.15}} & \textbf{\seedcellrose{0.779}{0.003}} & \textbf{\seedcellrose{31.7}{1.2}}
& \textbf{\seedcellrose{22.61}{0.21}} & \textbf{\seedcellrose{0.705}{0.004}} & \textbf{\seedcellrose{39.0}{1.1}}
\\

\bottomrule
\end{tabular}
}
\label{tab:brats24_multiseed}
\end{table}

We repeat training with three independent seeds for all five BraTS 2024~\citep{de20242024} translation tasks, with results summarized in Table~\ref{tab:brats24_multiseed}.
Across seeds, \streamrefine maintains stable performance with only modest variation in PSNR, SSIM, and FID.
The three-seed averages also closely match the main results, indicating that the observed performance is not sensitive to training randomness.

\subsection{Tumor- and Lesion-ROI Evaluation}
\label{app:exp_roi}

\begin{figure*}[t]
\centering
\includegraphics[width=1.00\linewidth]{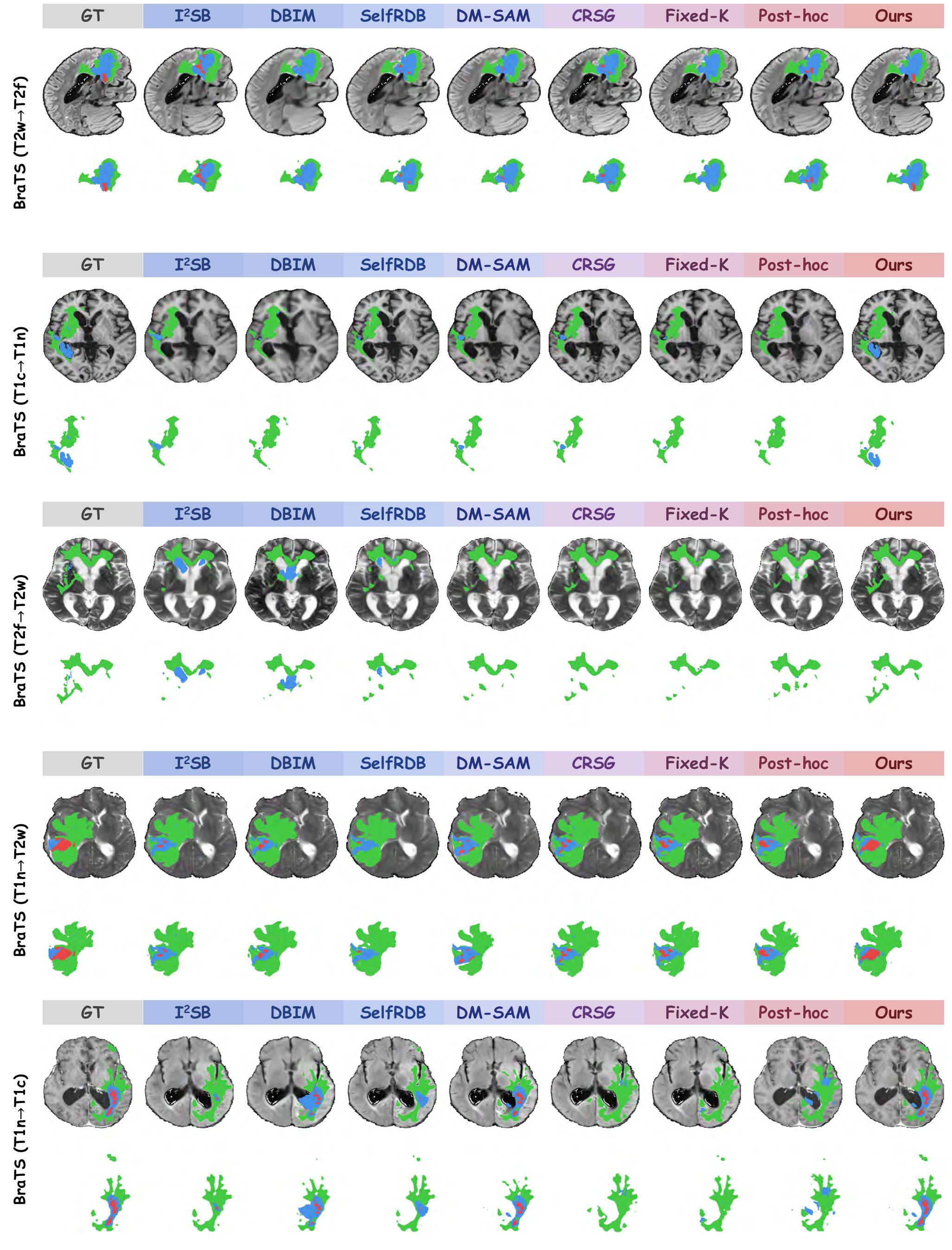}
\caption{\textbf{Qualitative comparison of downstream tumor segmentation on BraTS 2024.}
From top to bottom: T2w$\rightarrow$T2f, T1c$\rightarrow$T1n, T2f$\rightarrow$T2w, T1n$\rightarrow$T2w, and T1n$\rightarrow$T1c. Segmentation overlays and corresponding masks are shown for each method.}
\label{fig:qualitative_seg}
\end{figure*}

Tables~\ref{tab:brats24_anatomy_stat} and~\ref{tab:autopet_lesion_stat} provide
subject-level analyses of tumor- and lesion-ROI reconstruction together with downstream segmentation on BraTS 2024~\citep{de20242024} and AutoPET~\citep{dexl2026autopet3}.
Across the evaluated tasks, \streamrefine generally achieves stronger ROI PSNR/SSIM and Dice, with many of the paired differences reaching statistical significance.
The qualitative comparisons in Fig.~\ref{fig:qualitative_seg} further illustrate the downstream tumor segmentation results across all five BraTS translation tasks.
These findings provide additional evidence that the observed translation gains extend to anatomy-related regions and downstream evaluation.

\begin{table}[t]
\centering
\setlength{\tabcolsep}{1.5mm}
\renewcommand\arraystretch{1.10}
\caption{\textbf{Subject-level statistical analysis of tumor-ROI reconstruction and downstream tumor segmentation on BraTS 2024}. 
We report the mean performance with subject-level standard deviations for five translation tasks.
Asterisks indicate statistically significant differences between each competing method and \streamrefine based on two-sided paired Wilcoxon signed-rank tests:
$^{*}p<0.05$, $^{**}p<0.01$, and $^{***}p<0.001$.
Subscripts denote subject-level standard deviations.}

\resizebox{\linewidth}{!}{
\begin{tabular}{lccccccccc}
\toprule

\multirow{2}{*}{\textbf{Methods}}
&
\multicolumn{3}{c}{
    \cellcolor{TaskA}
    \textcolor{TaskAText}{
        \textbf{T2w$\rightarrow$T2f}
    }
}
&
\multicolumn{3}{c}{
    \cellcolor{TaskB}
    \textcolor{TaskBText}{
        \textbf{T1c$\rightarrow$T1n}
    }
}
&
\multicolumn{3}{c}{
    \cellcolor{TaskC}
    \textcolor{TaskCText}{
        \textbf{T2f$\rightarrow$T2w}
    }
}
\\

&
\cellcolor{TaskA}\textcolor{TaskAText}{PSNR$\uparrow$} &
\cellcolor{TaskA}\textcolor{TaskAText}{SSIM$\uparrow$} &
\cellcolor{TaskA}\textcolor{TaskAText}{Dice$\uparrow$} &

\cellcolor{TaskB}\textcolor{TaskBText}{PSNR$\uparrow$} &
\cellcolor{TaskB}\textcolor{TaskBText}{SSIM$\uparrow$} &
\cellcolor{TaskB}\textcolor{TaskBText}{Dice$\uparrow$} &

\cellcolor{TaskC}\textcolor{TaskCText}{PSNR$\uparrow$} &
\cellcolor{TaskC}\textcolor{TaskCText}{SSIM$\uparrow$} &
\cellcolor{TaskC}\textcolor{TaskCText}{Dice$\uparrow$}
\\
\midrule

I$^2$SB~\citep{pmlr-v202-liu23ai}
& \statcellgray{17.92}{***}{3.05} & \statcellgray{0.651}{***}{0.10} & \statcellgray{0.737}{***}{0.10}
& \statcellgray{20.56}{***}{2.84} & \statcellgray{0.778}{***}{0.09} & \statcellgray{0.802}{***}{0.11}
& \statcellgray{18.84}{***}{3.14} & \statcellgray{0.697}{***}{0.11} & \statcellgray{0.758}{***}{0.12}
\\

DBIM~\citep{ICLR2025_cb8a878d}
& \statcellgray{17.81}{***}{3.39} & \statcellgray{0.645}{***}{0.15} & \statcellgray{0.740}{***}{0.13}
& \statcellgray{20.88}{***}{3.44} & \statcellgray{0.789}{***}{0.12} & \statcellgray{0.816}{***}{0.11}
& \statcellgray{19.10}{***}{3.16} & \statcellgray{0.709}{***}{0.13} & \statcellgray{0.772}{***}{0.09}
\\

selfRDB~\citep{ARSLAN2025103747}
& \statcellgray{18.15}{**}{2.98} & \statcellgray{0.668}{*}{0.09} & \statcellgray{0.761}{**}{0.12}
& \statcellgray{21.12}{***}{3.11} & \statcellgray{0.795}{***}{0.07} & \statcellgray{0.825}{***}{0.12}
& \statcellgray{19.42}{***}{2.97} & \statcellgray{0.719}{***}{0.08} & \statcellgray{0.791}{***}{0.12}
\\

DM-SAM~\citep{PANG2026114148}
& \statcellgray{18.28}{**}{3.09} & \statcellgray{0.663}{***}{0.12} & \statcellgray{0.754}{***}{0.13}
& \statcellgray{21.46}{**}{3.31} & \statcellgray{0.803}{*}{0.11} & \statcellgray{0.833}{**}{0.08}
& \statcellgray{19.71}{***}{3.35} & \statcellgray{0.727}{**}{0.12} & \statcellgray{0.803}{***}{0.09}
\\

CRSG~\citep{11559110}
& \statcellgray{18.03}{***}{2.72} & \statcellgray{0.665}{**}{0.09} & \statcellgray{0.749}{***}{0.12}
& \statcellgray{21.57}{*}{2.69} & \statcellgray{0.801}{*}{0.09} & \statcellgray{0.837}{**}{0.09}
& \statcellgray{19.58}{***}{3.19} & \statcellgray{0.724}{***}{0.10} & \statcellgray{0.798}{***}{0.10}
\\

\midrule

\rowcolor{tableblue!50}
Fixed-$K$ Refine
& \statcellblue{18.21}{***}{3.33} & \statcellblue{0.668}{*}{0.13} & \statcellblue{0.763}{**}{0.14}
& \statcellblue{21.38}{***}{3.57} & \statcellblue{0.801}{**}{0.12} & \statcellblue{0.833}{***}{0.12}
& \statcellblue{19.76}{***}{3.52} & \statcellblue{0.725}{***}{0.11} & \statcellblue{0.801}{***}{0.13}
\\

\rowcolor{tablepurple!50}
Post-hoc Stop
& \statcellpurple{18.25}{***}{3.07} & \statcellpurple{0.664}{***}{0.11} & \statcellpurple{0.760}{***}{0.13}
& \statcellpurple{21.49}{***}{3.24} & \statcellpurple{0.800}{***}{0.10} & \statcellpurple{0.838}{***}{0.10}
& \statcellpurple{19.73}{***}{3.30} & \statcellpurple{0.730}{**}{0.08} & \statcellpurple{0.807}{***}{0.10}
\\

\rowcolor{tablerose!50}
\textbf{\streamrefine}
& \textbf{\ourcellrose{18.37}{3.29}} & \textbf{\ourcellrose{0.674}{0.09}} & \textbf{\ourcellrose{0.768}{0.12}}
& \textbf{\ourcellrose{21.68}{3.45}} & \textbf{\ourcellrose{0.805}{0.13}} & \textbf{\ourcellrose{0.845}{0.10}}
& \textbf{\ourcellrose{19.89}{3.60}} & \textbf{\ourcellrose{0.735}{0.11}} & \textbf{\ourcellrose{0.815}{0.11}}
\\

\bottomrule
\end{tabular}
}

\vspace{2mm}

\resizebox{0.75\linewidth}{!}{
\begin{tabular}{lcccccc}
\toprule

\multirow{2}{*}{\textbf{Methods}}
&
\multicolumn{3}{c}{
    \cellcolor{TaskD}
    \textcolor{TaskDText}{
        \textbf{T1n$\rightarrow$T2w}
    }
}
&
\multicolumn{3}{c}{
    \cellcolor{TaskE}
    \textcolor{TaskEText}{
        \textbf{T1n$\rightarrow$T1c}
    }
}
\\

&
\cellcolor{TaskD}\textcolor{TaskDText}{PSNR$\uparrow$} &
\cellcolor{TaskD}\textcolor{TaskDText}{SSIM$\uparrow$} &
\cellcolor{TaskD}\textcolor{TaskDText}{Dice$\uparrow$} &

\cellcolor{TaskE}\textcolor{TaskEText}{PSNR$\uparrow$} &
\cellcolor{TaskE}\textcolor{TaskEText}{SSIM$\uparrow$} &
\cellcolor{TaskE}\textcolor{TaskEText}{Dice$\uparrow$}
\\
\midrule

I$^2$SB~\citep{pmlr-v202-liu23ai}
& \statcellgray{18.67}{***}{2.97} & \statcellgray{0.695}{***}{0.08} & \statcellgray{0.767}{***}{0.13}
& \statcellgray{19.23}{***}{2.74} & \statcellgray{0.671}{***}{0.10} & \statcellgray{0.751}{***}{0.12}
\\

DBIM~\citep{ICLR2025_cb8a878d}
& \statcellgray{18.93}{***}{3.37} & \statcellgray{0.702}{***}{0.13} & \statcellgray{0.762}{***}{0.15}
& \statcellgray{19.51}{***}{3.11} & \statcellgray{0.681}{***}{0.12} & \statcellgray{0.769}{***}{0.13}
\\

selfRDB~\citep{ARSLAN2025103747}
& \statcellgray{19.28}{***}{3.08} & \statcellgray{0.711}{***}{0.11} & \statcellgray{0.786}{***}{0.12}
& \statcellgray{19.86}{***}{3.23} & \statcellgray{0.692}{***}{0.10} & \statcellgray{0.788}{***}{0.11}
\\

DM-SAM~\citep{PANG2026114148}
& \statcellgray{19.49}{***}{3.17} & \statcellgray{0.719}{*}{0.10} & \statcellgray{0.797}{***}{0.13}
& \statcellgray{20.02}{***}{3.00} & \statcellgray{0.699}{*}{0.09} & \statcellgray{0.794}{***}{0.13}
\\

CRSG~\citep{11559110}
& \statcellgray{19.56}{**}{3.02} & \statcellgray{0.716}{***}{0.09} & \statcellgray{0.801}{***}{0.10}
& \statcellgray{20.07}{***}{2.89} & \statcellgray{0.692}{**}{0.08} & \statcellgray{0.782}{***}{0.12}
\\

\midrule

\rowcolor{tableblue!50}
Fixed-$K$ Refine
& \statcellblue{19.59}{**}{3.48} & \statcellblue{0.722}{*}{0.13} & \statcellblue{0.801}{***}{0.12}
& \statcellblue{20.18}{*}{2.79} & \statcellblue{0.696}{**}{0.10} & \statcellblue{0.802}{**}{0.14}
\\

\rowcolor{tablepurple!50}
Post-hoc Stop
& \statcellpurple{19.52}{***}{2.90} & \statcellpurple{0.719}{**}{0.10} & \statcellpurple{0.808}{*}{0.11}
& \statcellpurple{20.10}{***}{3.06} & \statcellpurple{0.696}{**}{0.11} & \statcellpurple{0.797}{***}{0.15}
\\

\rowcolor{tablerose!50}
\textbf{\streamrefine}
& \textbf{\ourcellrose{19.68}{3.24}} & \textbf{\ourcellrose{0.726}{0.12}} & \textbf{\ourcellrose{0.812}{0.13}}
& \textbf{\ourcellrose{20.21}{3.10}} & \textbf{\ourcellrose{0.701}{0.10}} & \textbf{\ourcellrose{0.807}{0.12}}
\\

\bottomrule
\end{tabular}
}

\label{tab:brats24_anatomy_stat}
\end{table}

\begin{table}[t]
\centering
\setlength{\tabcolsep}{1.5mm}
\renewcommand\arraystretch{1.0}
\caption{\textbf{Subject-level statistical analysis of lesion-ROI reconstruction and downstream lesion segmentation on AutoPET}. 
We report the mean performance with subject-level standard deviations for two translation tasks.
Asterisks indicate statistically significant differences between each competing method and \streamrefine based on two-sided paired Wilcoxon signed-rank tests:
$^{*}p<0.05$, $^{**}p<0.01$, and $^{***}p<0.001$.
Subscripts denote subject-level standard deviations.}

\resizebox{0.85\linewidth}{!}{
\begin{tabular}{lcccccc}
\toprule

\multirow{2}{*}{\textbf{Methods}}
&
\multicolumn{3}{c}{
    \cellcolor{TaskD}
    \textcolor{TaskDText}{
        \textbf{CT$\rightarrow$PET}
    }
}
&
\multicolumn{3}{c}{
    \cellcolor{TaskE}
    \textcolor{TaskEText}{
        \textbf{PET$\rightarrow$CT}
    }
}
\\

&
\cellcolor{TaskD}\textcolor{TaskDText}{PSNR$\uparrow$} &
\cellcolor{TaskD}\textcolor{TaskDText}{SSIM$\uparrow$} &
\cellcolor{TaskD}\textcolor{TaskDText}{Dice$\uparrow$} &

\cellcolor{TaskE}\textcolor{TaskEText}{PSNR$\uparrow$} &
\cellcolor{TaskE}\textcolor{TaskEText}{SSIM$\uparrow$} &
\cellcolor{TaskE}\textcolor{TaskEText}{Dice$\uparrow$}
\\
\midrule

I$^2$SB~\citep{pmlr-v202-liu23ai}
& \statcellgray{17.05}{***}{1.43}
& \statcellgray{0.892}{***}{0.03}
& \statcellgray{0.551}{***}{0.13}
& \statcellgray{17.26}{***}{1.46}
& \statcellgray{0.773}{***}{0.02}
& \statcellgray{0.572}{***}{0.14}
\\

DBIM~\citep{ICLR2025_cb8a878d}
& \statcellgray{16.89}{***}{1.50}
& \statcellgray{0.894}{***}{0.02}
& \statcellgray{0.542}{***}{0.17}
& \statcellgray{17.37}{***}{1.38}
& \statcellgray{0.782}{***}{0.03}
& \statcellgray{0.569}{***}{0.15}
\\

selfRDB~\citep{ARSLAN2025103747}
& \statcellgray{17.29}{***}{1.36}
& \statcellgray{0.907}{**}{0.03}
& \statcellgray{0.567}{*}{0.14}
& \statcellgray{17.52}{***}{1.60}
& \statcellgray{0.782}{**}{0.04}
& \statcellgray{0.582}{***}{0.13}
\\

DM-SAM~\citep{PANG2026114148}
& \statcellgray{17.36}{***}{1.54}
& \statcellgray{0.905}{***}{0.03}
& \statcellgray{0.560}{***}{0.15}
& \statcellgray{17.84}{***}{1.47}
& \statcellgray{0.785}{***}{0.03}
& \statcellgray{0.592}{**}{0.15}
\\

CRSG~\citep{11559110}
& \statcellgray{17.51}{***}{1.34}
& \statcellgray{0.913}{**}{0.02}
& \statcellgray{0.565}{***}{0.16}
& \statcellgray{17.79}{***}{1.27}
& \statcellgray{0.788}{***}{0.02}
& \statcellgray{0.586}{**}{0.13}
\\

\midrule

\rowcolor{tableblue!50}
Fixed-$K$ Refine
& \statcellblue{17.68}{*}{1.53}
& \statcellblue{0.912}{}{0.03}
& \statcellblue{0.571}{*}{0.14}
& \statcellblue{18.00}{***}{1.49}
& \statcellblue{0.787}{*}{0.02}
& \statcellblue{0.593}{**}{0.14}
\\

\rowcolor{tablepurple!50}
Post-hoc Stop
& \statcellpurple{17.62}{**}{1.49}
& \statcellpurple{0.911}{*}{0.02}
& \statcellpurple{0.574}{}{0.14}
& \statcellpurple{18.03}{*}{1.35}
& \statcellpurple{0.789}{}{0.03}
& \statcellpurple{0.596}{*}{0.14}
\\

\rowcolor{tablerose!50}
\textbf{\streamrefine}
& \textbf{\ourcellrose{17.82}{1.39}}
& \textbf{\ourcellrose{0.915}{0.03}}
& \textbf{\ourcellrose{0.580}{0.15}}
& \textbf{\ourcellrose{18.14}{1.54}}
& \textbf{\ourcellrose{0.794}{0.03}}
& \textbf{\ourcellrose{0.601}{0.13}}
\\

\bottomrule
\end{tabular}
}

\label{tab:autopet_lesion_stat}
\end{table}

\subsection{Additional Qualitative Results}
\label{app:exp_vis}

\begin{figure*}[t]
\centering
\includegraphics[width=1.00\linewidth]{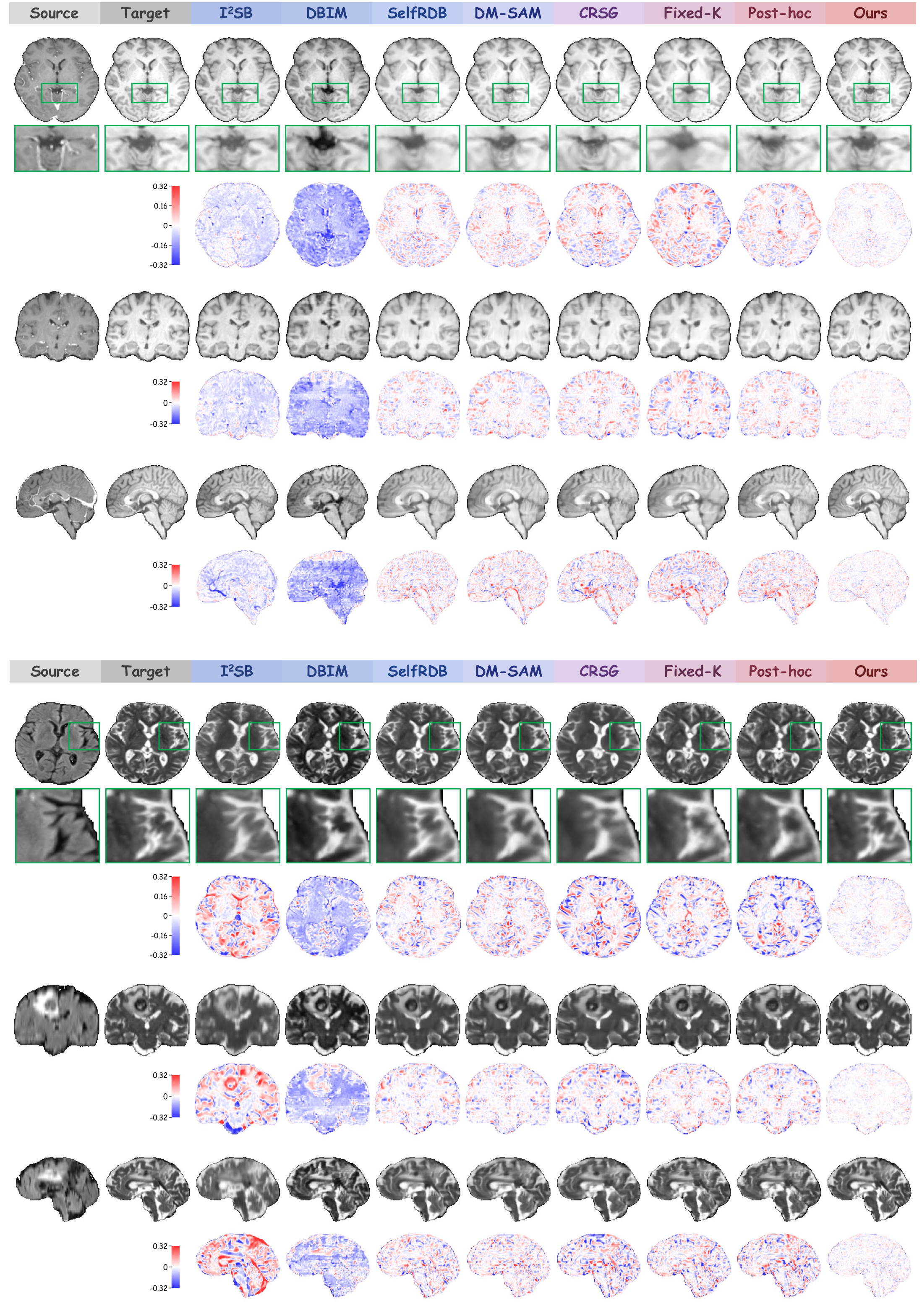}
\caption{\textbf{Additional qualitative comparisons} on BraTS 2024 T1c$\rightarrow$T1n (upper) and T2f$\rightarrow$T2w (lower), showing axial, coronal, and sagittal views from top to bottom with corresponding error maps.}
\label{fig:qualitative_brats1}
\end{figure*}

\begin{figure*}[t]
\centering
\includegraphics[width=1.00\linewidth]{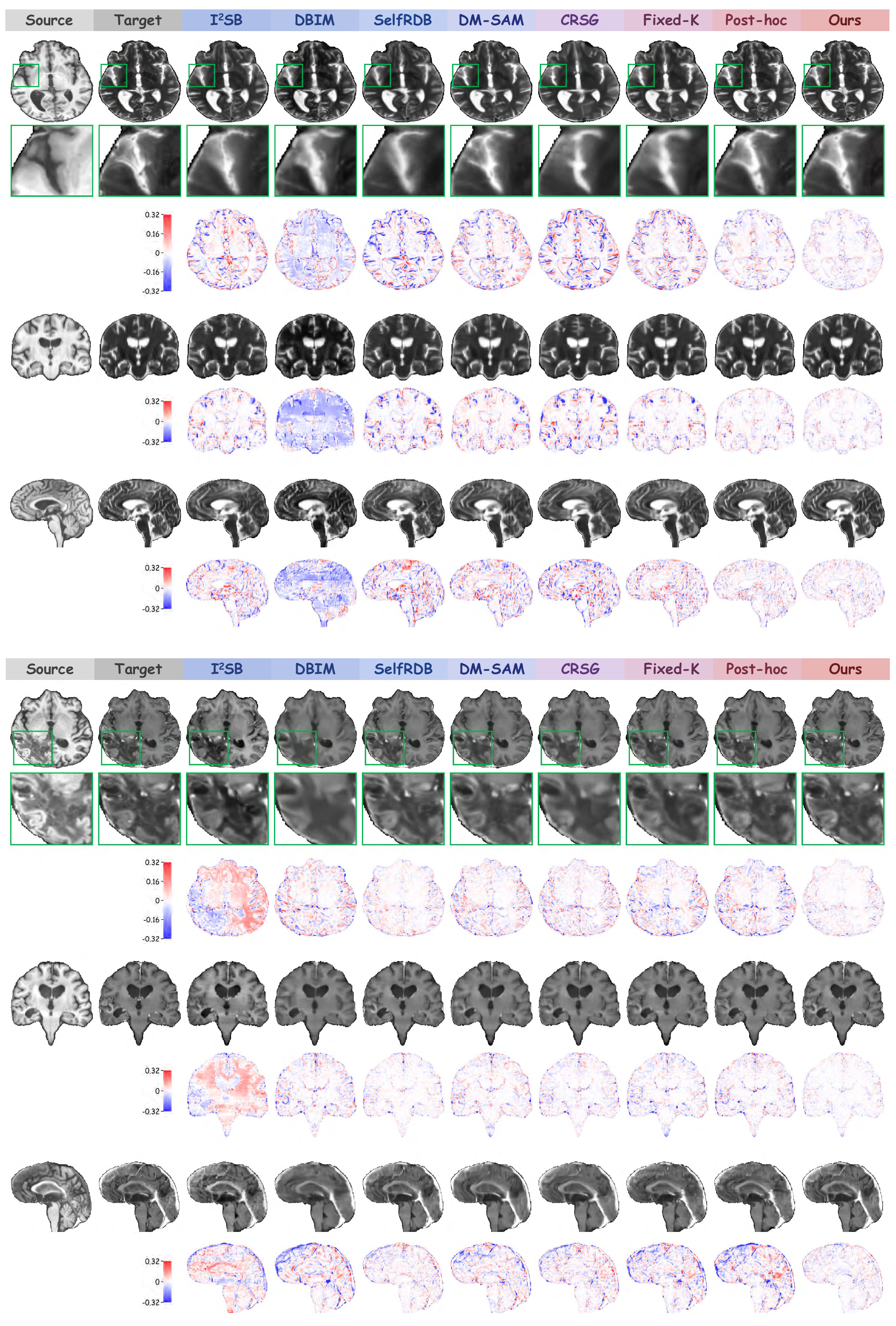}
\caption{\textbf{Additional qualitative comparisons} on BraTS 2024 T1n$\rightarrow$T2w (upper) and T1n$\rightarrow$T1c (lower), showing axial, coronal, and sagittal views from top to bottom with corresponding error maps.}
\label{fig:qualitative_brats2}
\end{figure*}

\begin{figure*}[t]
\centering
\includegraphics[width=1.00\linewidth]{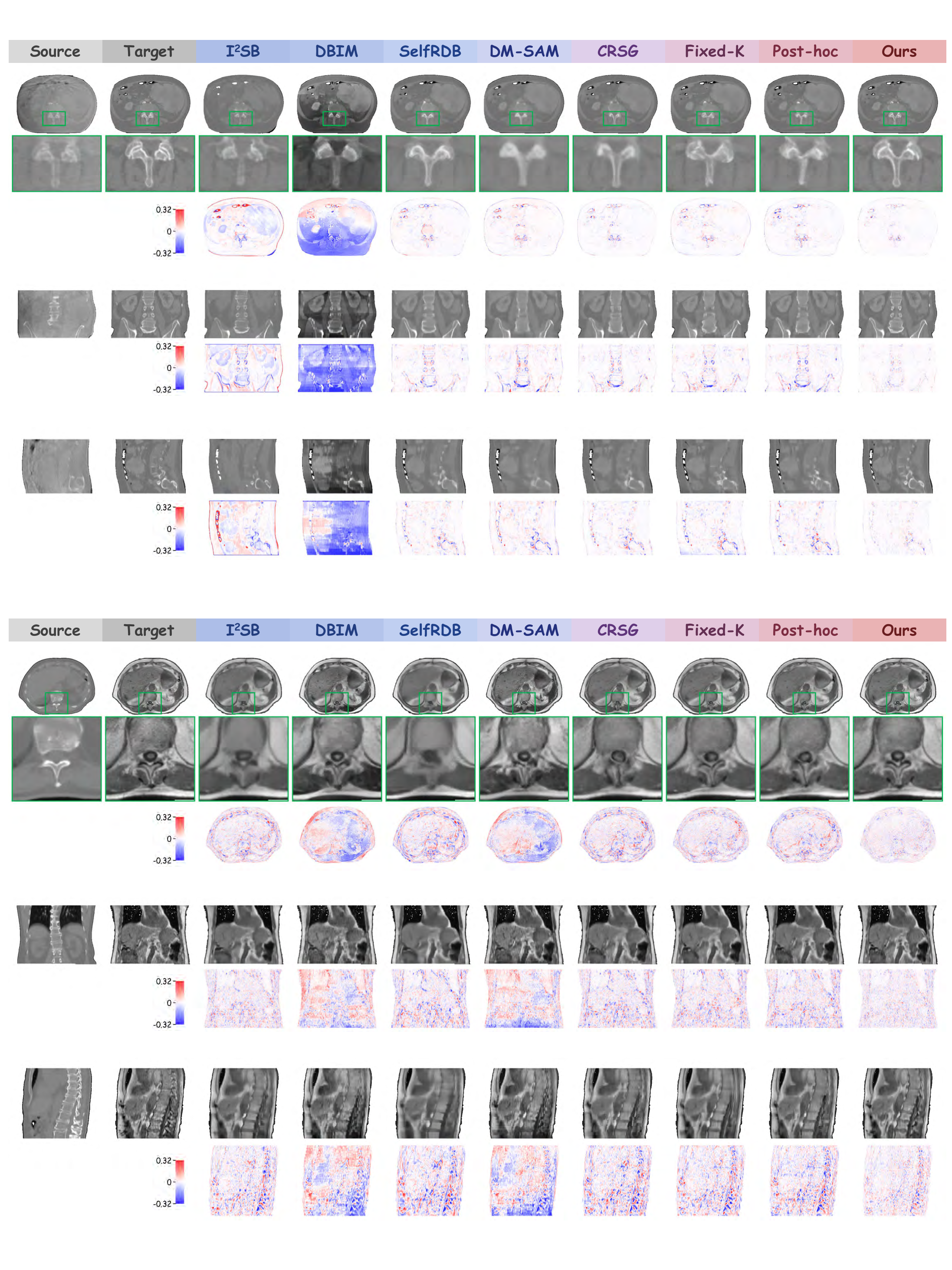}
\caption{\textbf{Additional qualitative comparisons} on SynthRAD 2025 CBCT$\rightarrow$CT (upper) and CT$\rightarrow$MRI (lower), showing axial, coronal, and sagittal views from top to bottom with corresponding error maps.}
\label{fig:qualitative_synthrad}
\end{figure*}

\begin{figure*}[t]
\centering
\includegraphics[width=1.00\linewidth]{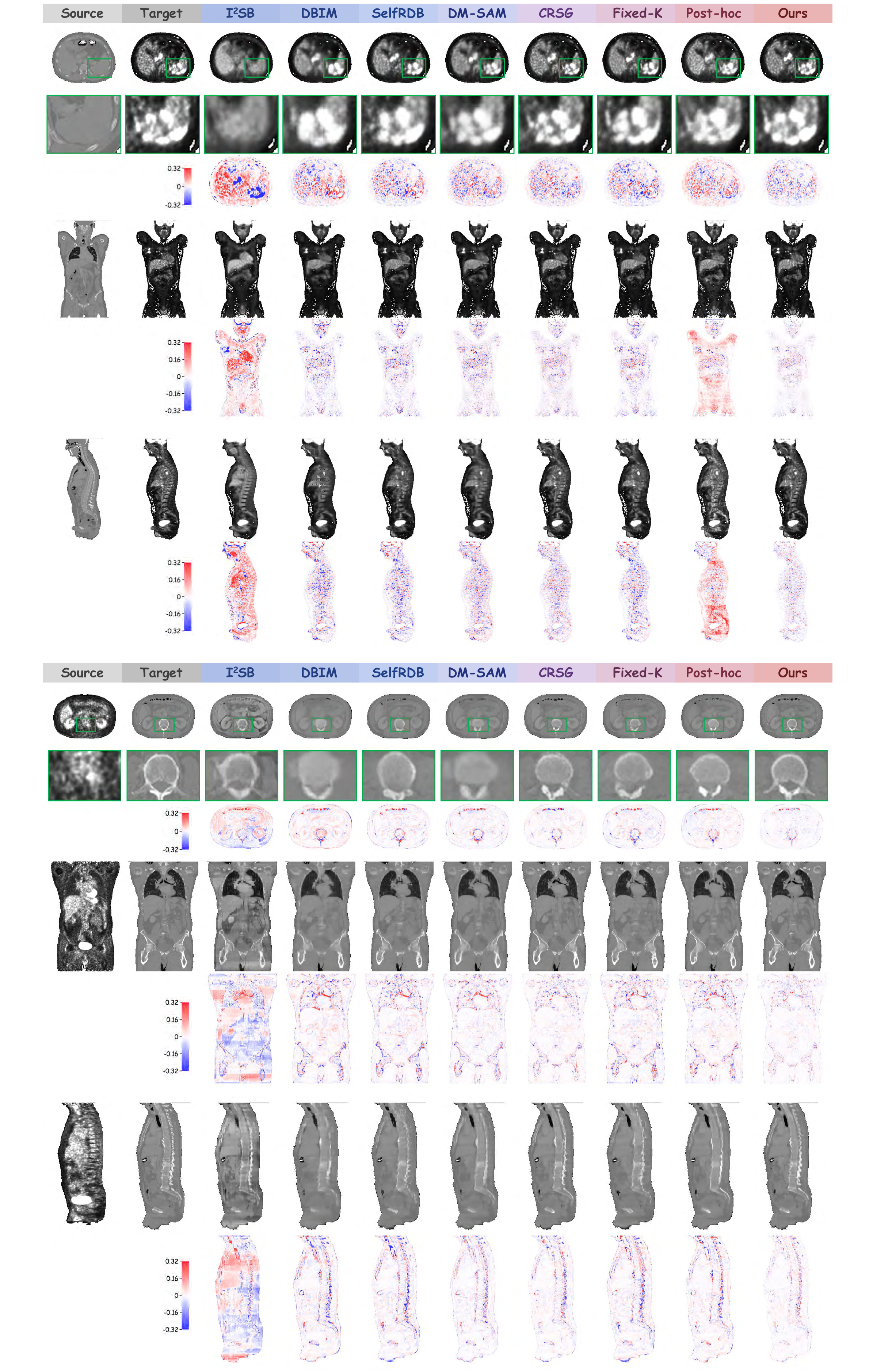}
\caption{\textbf{Additional qualitative comparisons} on AutoPET CT$\rightarrow$PET (upper) and PET$\rightarrow$CT (lower), showing axial, coronal, and sagittal views from top to bottom with corresponding error maps.}
\label{fig:qualitative_autopet}
\end{figure*}

Figs.~\ref{fig:qualitative_brats1}--\ref{fig:qualitative_autopet} extend the qualitative comparison to the remaining translation tasks across BraTS 2024~\citep{de20242024}, SynthRAD 2025~\citep{https://doi.org/10.1002/mp.17981}, and AutoPET~\citep{dexl2026autopet3}. For each task, we provide axial, coronal, and sagittal views together with corresponding error maps.
Across the selected cases, \streamrefine generally produces predictions closer to the target appearance with reduced localized errors. These examples complement the quantitative results and illustrate the cross-dataset behavior of \streamrefine across different translation directions.

\subsection{Additional Ablation Studies}
\label{app:exp_ablation}

\begin{table}[t]
\centering
\setlength{\tabcolsep}{1.8mm}
\renewcommand\arraystretch{1.00}
\caption{\textbf{Additional ablation studies.}
We further examine design choices in training, stopping, and refinement. Avg. Steps denotes the average refinement steps at inference.}
\resizebox{\linewidth}{!}{
\begin{tabular}{l|cccc|cccc}
\toprule

\multirow{2}{*}{\textbf{Variants}}
&
\multicolumn{4}{c}{
  \cellcolor{TaskA}
  \textcolor{TaskAText}{\textbf{BraTS T2w$\to$T2f}}
}
&
\multicolumn{4}{c}{
  \cellcolor{TaskD}
  \textcolor{TaskDText}{\textbf{AutoPET CT$\to$PET}}
}
\\

&
\cellcolor{TaskA}\textcolor{TaskAText}{PSNR$\uparrow$} &
\cellcolor{TaskA}\textcolor{TaskAText}{FID$\downarrow$} &
\cellcolor{TaskA}\textcolor{TaskAText}{Dice$\uparrow$} &
\cellcolor{TaskA}\textcolor{TaskAText}{Avg. Steps$\downarrow$} &

\cellcolor{TaskD}\textcolor{TaskDText}{PSNR$\uparrow$} &
\cellcolor{TaskD}\textcolor{TaskDText}{FID$\downarrow$} &
\cellcolor{TaskD}\textcolor{TaskDText}{Dice$\uparrow$} &
\cellcolor{TaskD}\textcolor{TaskDText}{Avg. Steps$\downarrow$}
\\
\midrule

\rowcolor{tablegray!70}
\multicolumn{9}{c}{\textit{Training Strategy}} \\

w/o Refiner Reach Correction
& 21.51 & 45.9 & 0.761 & 2.05
& 27.45 & 49.7 & 0.575 & 2.39
\\

Full Continuation ($\epsilon=1$)
& \textbf{21.70} & 44.1 & \textbf{0.770} & 2.02
& 27.58 & 48.9 & \textbf{0.580} & 2.46
\\

\rowcolor{tablegray!70}
\multicolumn{9}{c}{\textit{Benefit Design}} \\

Next-step Benefit
& 21.41 & 48.0 & 0.755 & \textbf{1.90}
& 27.55 & 47.8 & 0.570 & 2.28
\\

w/o Compute Cost ($\lambda_c=0$)
& 21.65 & 43.9 & 0.768 & 2.81
& 27.62 & \textbf{47.0} & 0.578 & 3.06
\\

\rowcolor{tablegray!70}
\multicolumn{9}{c}{\textit{Alternative Design}} \\

Anatomy in Refiner Loss
& 21.53 & 47.1 & 0.752 & 2.40
& 27.49 & 50.6 & 0.573 & 2.82
\\

Fixed Horizon ($K=2$)
& 21.34 & 49.0 & 0.757 & 2.00
& 27.23 & 53.2 & 0.568 & \textbf{2.00}
\\

\midrule

\rowcolor{tablerose!50}
\textbf{\streamrefine}
& 21.68 & \textbf{43.5} & 0.768 & 2.13
& \textbf{27.65} & 47.5 & \textbf{0.580} & 2.57
\\

\bottomrule
\end{tabular}
}
\label{tab:additional_ablation}
\end{table}

\textbf{Effect of additional design choices.}
We further examine several design choices of \streamrefine,
including reach correction, continuation frequency, the definition of
\emph{Continue Benefit}, computation cost, the use of the anatomy proxy, and the refinement horizon. All variants otherwise follow the same training and evaluation settings as the main ablation study.

\begin{itemize}

\item \textbf{w/o Refiner Reach Correction.}
We remove the inverse-reach weighting for refinement losses after the proposed stop, while keeping \emph{Continue-to-Check} and the stopping-head weighting unchanged.
This tests whether correcting the lower observation frequency of later refinements is useful.

\item \textbf{Full Continuation ($\epsilon=1$).}
All training trajectories continue to $K_{\max}$, so later refinements and the benefit head receive \emph{full-horizon} supervision.
Inference remains adaptive and uses the learned stopping head as in \streamrefine.

\item \textbf{Next-step Benefit.}
We replace the maximum benefit over all future states with the net benefit of only the next refinement state.
This evaluates whether considering delayed improvements across multiple steps is necessary.

\item \textbf{w/o Compute Cost ($\lambda_c=0$).}
We remove the computation-cost term from \emph{Continue Benefit} while keeping the translation and anatomy terms unchanged.
This isolates the role of explicitly penalizing additional refinement steps.

\item \textbf{Anatomy in Refiner Loss.}
We remove the anatomy term from the stopping target and instead use the same structural proxy as an additional refiner regularizer.
This tests whether anatomy is more useful for deciding when to stop or for directly training refinement.

\item \textbf{Fixed Horizon ($K=2$).}
We disable learned stopping and execute exactly two refinement states for every case.
This provides an intermediate\emph{ fixed-horizon} reference between \emph{One-step} translation and the full $K_{\max}=4$ refinement stream.

\end{itemize}

Table~\ref{tab:additional_ablation} further examines several additional design choices. Removing reach correction, using only next-step benefit, or moving anatomy supervision into the refiner generally reduces translation or downstream performance, supporting their current roles in \streamrefine. Full continuation remains competitive with the default setting, suggesting that occasional continuation captures most of the benefit without requiring every trajectory to reach the maximum horizon. Removing the compute cost substantially increases the average refinement steps with little consistent quality gain, while the \emph{fixed-horizon} variant performs worse than adaptive stopping.

\textbf{Sensitivity to $\lambda_a$ and $\lambda_c$.}
Tables~\ref{tab:sens_lambda_a} and~\ref{tab:sens_lambda_c} examine the sensitivity to the anatomy and computation weights.
For $\lambda_a$, moderate values preserve better translation and downstream performance, while larger values lead to earlier stopping and reduced quality.
Increasing $\lambda_c$ consistently reduces the average refinement steps, with overly large values causing a clear performance drop.
Overall, $\lambda_a=1.0$ and $\lambda_c=0.1$ provide a favorable balance between quality, anatomy-related performance, and refinement efficiency.

\begin{table*}[t]
\centering
\setlength{\tabcolsep}{2.4mm}
\renewcommand\arraystretch{1.00}

\begin{minipage}[t]{0.44\textwidth}
\centering
\captionof{table}{\textbf{Sensitivity to the anatomy weight $\lambda_a$}
on BraTS T2w$\to$T2f.}
\resizebox{\linewidth}{!}{
\begin{tabular}{c|ccc}
\toprule

\multirow{2}{*}{$\boldsymbol{\lambda_a}$}
&
\multicolumn{3}{c}{
  \cellcolor{TaskA}
  \textcolor{TaskAText}{\textbf{BraTS T2w$\to$T2f}}
}
\\

&
\cellcolor{TaskA}\textcolor{TaskAText}{PSNR$\uparrow$} &
\cellcolor{TaskA}\textcolor{TaskAText}{Dice$\uparrow$} &
\cellcolor{TaskA}\textcolor{TaskAText}{Avg. Steps$\downarrow$}
\\
\midrule

0.5
& 21.59 & 0.761 & 2.26 \\

\rowcolor{tablerose!50}
\textbf{1.0}
& \textbf{21.68} & \textbf{0.768} & 2.13 \\

2.0
& 21.62 & \textbf{0.768} & 2.01 \\

4.0
& 21.50 & 0.763 & \textbf{1.89} \\

\bottomrule
\end{tabular}
}
\label{tab:sens_lambda_a}
\end{minipage}
\hfill
\begin{minipage}[t]{0.44\textwidth}
\centering
\captionof{table}{\textbf{Sensitivity to the compute-cost weight $\lambda_c$}
on BraTS T2w$\to$T2f.}
\resizebox{\linewidth}{!}{
\begin{tabular}{c|ccc}
\toprule

\multirow{2}{*}{$\boldsymbol{\lambda_c}$}
&
\multicolumn{3}{c}{
  \cellcolor{TaskA}
  \textcolor{TaskAText}{\textbf{BraTS T2w$\to$T2f}}
}
\\

&
\cellcolor{TaskA}\textcolor{TaskAText}{PSNR$\uparrow$} &
\cellcolor{TaskA}\textcolor{TaskAText}{Dice$\uparrow$} &
\cellcolor{TaskA}\textcolor{TaskAText}{Avg. Steps$\downarrow$}
\\
\midrule

0.05
& 21.63 & 0.765 & 2.40 \\

\rowcolor{tablerose!50}
\textbf{0.1}
& \textbf{21.68} & \textbf{0.768} & 2.13 \\

0.2
& 21.48 & 0.765 & 1.90 \\

0.4
& 21.51 & 0.761 & \textbf{1.71} \\

\bottomrule
\end{tabular}
}
\label{tab:sens_lambda_c}
\end{minipage}
\end{table*}

\textbf{Sensitivity to $\epsilon$.}
Table~\ref{tab:sens_epsilon} studies the continuation probability
$\epsilon$ on BraTS T2w$\rightarrow$T2f.
Increasing $\epsilon$ from 0.05 to 0.15 improves both PSNR and Dice,
after which performance largely saturates.
Higher continuation rates provide little consistent quality gain while
increasing training cost.
We therefore use $\epsilon=0.15$ as a practical balance between
performance and training efficiency.

\begin{table}[t]
\centering
\setlength{\tabcolsep}{3.0mm}
\renewcommand\arraystretch{1.00}
\caption{\textbf{Sensitivity to the continuation probability $\epsilon$}
on BraTS T2w$\to$T2f. Avg. Steps denotes the average refinement steps at inference.}
\resizebox{0.45\linewidth}{!}{
\begin{tabular}{c|ccc}
\toprule

\multirow{2}{*}{$\boldsymbol{\epsilon}$}
&
\multicolumn{3}{c}{
  \cellcolor{TaskA}
  \textcolor{TaskAText}{\textbf{BraTS T2w$\to$T2f}}
}
\\

&
\cellcolor{TaskA}\textcolor{TaskAText}{PSNR$\uparrow$} &
\cellcolor{TaskA}\textcolor{TaskAText}{Dice$\uparrow$} &
\cellcolor{TaskA}\textcolor{TaskAText}{Avg. Steps$\downarrow$} 
\\
\midrule

0.05
& 21.48 & 0.757 & \textbf{1.99} \\

0.10
& 21.60 & 0.764 & 2.08 \\

\rowcolor{tablerose!50}
\textbf{0.15}
& \textbf{21.68} & \textbf{0.768} & 2.13   \\

0.20
& 21.66 & \textbf{0.768} & 2.18  \\

0.30
& 21.61 & 0.765 & 2.15  \\

\bottomrule
\end{tabular}
}
\label{tab:sens_epsilon}
\end{table}

\textbf{Sensitivity to \(K_{\max}\).}
Table~\ref{tab:sens_kmax} compares maximum refinement horizons of
4, 6, and 8 on two BraTS translation tasks.
Longer horizons yield modest quality gains, but increasing
$K_{\max}$ from 6 to 8 provides no consistent improvement across
PSNR and Dice.
At $K_{\max}=8$, 82.7\% of T2w$\rightarrow$T2f cases and
74.0\% of T1n$\rightarrow$T1c cases still stop within four steps,
with overall average depths of 2.67 and 3.46, respectively.
These results suggest that longer horizons are used selectively,
while $K_{\max}=4$ remains a practical default that balances
quality and refinement cost.

\begin{table}[t]
\centering
\small
\setlength{\tabcolsep}{1.2mm}
\renewcommand{\arraystretch}{1.08}
\caption{\textbf{Sensitivity to the maximum refinement horizon on BraTS 2024.}
We compare \streamrefine with different maximum horizons.
Avg. Steps denotes the average inference refinement depth.
Stop $\leq4$ and Stop $<6$ report the numbers and percentages of
cases stopping within four steps and before the sixth step,
respectively, among 254 validation subjects.}
\label{tab:sens_kmax}

\resizebox{\linewidth}{!}{
\begin{tabular}{lccccc|ccccc}
\toprule

\multirow{2}{*}{$K_{\max}$}
&
\multicolumn{5}{c}{
    \cellcolor{TaskA}
    \textcolor{TaskAText}{
        \textbf{BraTS T2w$\to$T2f}
    }
}
&
\multicolumn{5}{c}{
    \cellcolor{TaskE}
    \textcolor{TaskEText}{
        \textbf{BraTS T1n$\to$T1c}
    }
}
\\

&
\cellcolor{TaskA}
\textcolor{TaskAText}{PSNR$\uparrow$}
&
\cellcolor{TaskA}
\textcolor{TaskAText}{Dice$\uparrow$}
&
\cellcolor{TaskA}
\textcolor{TaskAText}{
    \shortstack{Avg.\\Steps$\downarrow$}
}
&
\cellcolor{TaskA}
\textcolor{TaskAText}{
    \shortstack{Stop $\leq4$\\$n$ (\%)}
}
&
\cellcolor{TaskA}
\textcolor{TaskAText}{
    \shortstack{Stop $<6$\\$n$ (\%)}
}
&
\cellcolor{TaskE}
\textcolor{TaskEText}{PSNR$\uparrow$}
&
\cellcolor{TaskE}
\textcolor{TaskEText}{Dice$\uparrow$}
&
\cellcolor{TaskE}
\textcolor{TaskEText}{
    \shortstack{Avg.\\Steps$\downarrow$}
}
&
\cellcolor{TaskE}
\textcolor{TaskEText}{
    \shortstack{Stop $\leq4$\\$n$ (\%)}
}
&
\cellcolor{TaskE}
\textcolor{TaskEText}{
    \shortstack{Stop $<6$\\$n$ (\%)}
}
\\

\midrule

\rowcolor{tablerose!50}
\textbf{4}
& 21.68
& 0.768
& \textbf{2.13}
& 254 (100.0)
& 254 (100.0)
& 22.61
& 0.807
& \textbf{2.76}
& 254 (100.0)
& 254 (100.0)
\\

6
& \textbf{21.72}
& \textbf{0.770}
& 2.51
& 217 (85.4)
& 235 (92.5)
& 22.67
& \textbf{0.810}
& 3.29
& 197 (77.6)
& 230 (90.6)
\\

8
& 21.70
& \textbf{0.770}
& 2.67
& 210 (82.7)
& 229 (90.2)
& \textbf{22.69}
& 0.808
& 3.46
& 188 (74.0)
& 223 (87.8)
\\

\bottomrule
\end{tabular}
}
\end{table}

\subsection{Compute-matched Training Budget Comparison}
\label{app:exp_comupted_matched}

We further compare \streamrefine with full-continuation training
under strictly matched training budgets on two representative tasks:
BraTS T2w$\to$T2f and AutoPET CT$\to$PET.
Both methods use the same backbone and training configurations,
with the number of optimization updates adjusted to match total
training GPU-hours within each task.
Full continuation ($\epsilon=1$) always trains to $K_{\max}=4$,
whereas \streamrefine ($\epsilon=0.15$) occasionally continues
beyond proposed stops. Both use learned adaptive stopping at inference. 

Table~\ref{tab:matched_budget} demonstrates that \streamrefine consistently outperforms full continuation under identical training budgets.
It improves PSNR by 0.21 and 0.28 dB on BraTS and AutoPET,
respectively, while also achieving lower FID, higher Dice,
and fewer average inference steps.
These findings suggest that occasional continuation
provides a more effective quality--efficiency trade-off
than full-continuation training under the same training budget.

\begin{table}[t]
\centering
\setlength{\tabcolsep}{1.0mm}
\renewcommand{\arraystretch}{1.00}
\caption{\textbf{Comparison with full-continuation training under matched training budgets.}
Both methods receive the same training GPU-hours within each task.
Updates denotes the number of optimization steps.
Both methods use learned adaptive stopping at inference, and Avg. Steps denotes the average inference refinement depth.}
\resizebox{\linewidth}{!}{
\begin{tabular}{l|cccccc|cccccc}
\toprule

\multirow{2}{*}{\textbf{Method}}
&
\multicolumn{6}{c|}{
    \cellcolor{TaskA}
    \textcolor{TaskAText}{
        \textbf{BraTS T2w$\to$T2f}
    }
}
&
\multicolumn{6}{c}{
    \cellcolor{TaskD}
    \textcolor{TaskDText}{
        \textbf{AutoPET CT$\to$PET}
    }
}
\\

&
\cellcolor{TaskA}
\textcolor{TaskAText}{
    \shortstack{Train\\GPU-h}
}
&
\cellcolor{TaskA}
\textcolor{TaskAText}{Updates}
&
\cellcolor{TaskA}
\textcolor{TaskAText}{PSNR$\uparrow$}
&
\cellcolor{TaskA}
\textcolor{TaskAText}{FID$\downarrow$}
&
\cellcolor{TaskA}
\textcolor{TaskAText}{Dice$\uparrow$}
&
\cellcolor{TaskA}
\textcolor{TaskAText}{
    \shortstack{Avg.\\Steps$\downarrow$}
}
&
\cellcolor{TaskD}
\textcolor{TaskDText}{
    \shortstack{Train\\GPU-h}
}
&
\cellcolor{TaskD}
\textcolor{TaskDText}{Updates}
&
\cellcolor{TaskD}
\textcolor{TaskDText}{PSNR$\uparrow$}
&
\cellcolor{TaskD}
\textcolor{TaskDText}{FID$\downarrow$}
&
\cellcolor{TaskD}
\textcolor{TaskDText}{Dice$\uparrow$}
&
\cellcolor{TaskD}
\textcolor{TaskDText}{
    \shortstack{Avg.\\Steps$\downarrow$}
}
\\

\midrule

Full Continuation ($\epsilon=1$)
& 31.94
& 65.7k
& 21.47
& 46.8
& 0.760
& 2.25
& 29.80
& 69.7k
& 27.37
& 49.9
& 0.573
& 2.69
\\

\rowcolor{tablerose!50}
\textbf{\streamrefine} ($\epsilon=0.15$)
& 31.94
& 100.0k
& \textbf{21.68}
& \textbf{43.5}
& \textbf{0.768}
& \textbf{2.13}
& 29.80
& 100.0k
& \textbf{27.65}
& \textbf{47.5}
& \textbf{0.580}
& \textbf{2.57}
\\

\bottomrule
\end{tabular}
}
\label{tab:matched_budget}
\end{table}

\section{Additional Analysis}
\label{app:analysis}

\subsection{Stopping and Refinement Analysis}
\label{app:stopping_refinement}

\textbf{Refinement-depth heterogeneity.}
For Fig.~\ref{fig:teaser}(b), we use the trained \emph{Fixed-$K$ Refine} model
and force every held-out case to complete all $K_{\max}=4$ refinement
states. For each case $i$, we define its oracle refinement depth as the
earliest state whose PSNR is within $\delta=0.05$ of the best PSNR
along the completed trajectory,
\begin{equation}
k_i^{*}
=
\min\left\{
k:
\mathrm{PSNR}_{i,k}
\ge
\max_{1\le j\le K_{\max}}\mathrm{PSNR}_{i,j}-\delta
\right\}.    
\end{equation}
This tolerance avoids assigning a later step because of negligible PSNR
fluctuations. We report the fraction of cases assigned to each refinement depth separately for every translation task.

\textbf{Later-refinement learning.}
For Fig.~\ref{fig:teaser}(c), we compare \emph{Naive Stop} (Sec.~\ref{sec:exp_ablation}) and \streamrefine under matched total training FLOPs, including refinement, continuation,
benefit-target construction, and stopping-head computation.
Within each seed, both methods share the same initialization,
backbone, and optimizer settings.
At evaluation, stopping is disabled, and both models complete all
four refinement states on the same held-out subjects.
We report the mean and standard deviation across three training seeds.
We additionally report the empirical execution frequencies and
direct-supervision counts for Steps 3 and 4.
An equal-data-exposure comparison is provided in Sec.~\ref{sec:exp_phenomenon}.

\textbf{Training reach under matched compute.}
To examine whether the later-step gains in Fig.~\ref{fig:teaser}(c) arise from additional total computation, we compare \emph{Naive Stop} and \streamrefine under matched training FLOPs.

For this analysis, we additionally log the empirical execution frequency
of each refinement state,
\begin{equation}
r_k^{\mathrm{exec}}
=
\frac{1}{N}\sum_{i=1}^{N}R_{i,k},    
\end{equation}
where $R_{i,k}=1$ if trajectory $i$ executes state $k$.
We also report the number of executed states that receive direct refiner
supervision during optimization.
Both statistics are measured before the inverse-reach reweighting
described in Appendix~\ref{app:reach_correction}.

Table~\ref{tab:training_reach} shows that \emph{Continue-to-Check} increases
the exposure and direct supervision of later refinement states under
the same total training budget, particularly for Steps 3 and 4.
This provides a training-side explanation for the stronger later
refinements observed in Fig.~\ref{fig:teaser}(c). \emph{Head-only} increases the exposure of later states but provides only
limited additional direct refiner supervision, whereas \emph{Refiner-only} substantially increases later-step supervision.
\emph{Joint} combines both effects, providing a training-side explanation for the complementary gains observed in Sec.~\ref{sec:exp_phenomenon}.

\textbf{Hidden continuation benefit.}
For Fig.~\ref{fig:teaser}(d), we use the final \emph{Naive Stop} checkpoints from Sec.~\ref{sec:exp_ablation}.
For \emph{image-only stopping}, both the proposed stop and \emph{hindsight benefit} are computed using the \emph{image-only} utility; for \emph{anatomy-aware stopping}, we use the corresponding \emph{anatomy-aware} setting.
For each held-out case, we record the first proposed early stop
$\hat{\tau}<K_{\max}$ and then complete the same trajectory offline to
$K_{\max}$ without updating the model. We report the fraction of proposed early stops for which $B_{\hat{\tau}}^*>0$.

\begin{table}[t]
\centering
\setlength{\tabcolsep}{2.0mm}
\renewcommand\arraystretch{1.00}
\caption{\textbf{Training reach under matched total compute.}
We compare \emph{Naive Stop}, \emph{Head-only}, \emph{Refiner-only}, and \streamrefine under the same total training FLOPs.
$r_k^{\mathrm{exec}}$ denotes the fraction of training trajectories
that actually execute Step $k$.
Direct Sup. counts the corresponding states receiving direct refiner
supervision before inverse-reach weighting.
Values are averaged over three training seeds.}
\resizebox{0.80\linewidth}{!}{
\begin{tabular}{lcc|cc|cc}
\toprule
\multirow{2}{*}{\textbf{Method}}
& \multirow{2}{*}{\textbf{Train FLOPs}}
& \multirow{2}{*}{\textbf{Updates}}
& \multicolumn{2}{c|}{\textbf{Executed Reach (\%)}}
& \multicolumn{2}{c}{\textbf{Direct Sup. ($\times10^3$)}} \\
& & &
$\mathbf{r_3^{exec}}$ &
$\mathbf{r_4^{exec}}$ &
\textbf{Step 3} &
\textbf{Step 4} \\
\midrule

\rowcolor{tablegray!70}
\multicolumn{7}{c}{\textit{BraTS T2w$\rightarrow$T2f}} \\

Naive Stop
& 1.00$\times$
& 112k
& \statcellgray{31.2}{}{1.0}
& \statcellgray{15.6}{}{0.7}
& \statcellgray{210}{}{7}
& \statcellgray{105}{}{5}
\\

Head-only
& 1.00$\times$
& 106k
& \statcellgray{43.4}{}{1.2}
& \statcellgray{30.0}{}{0.9}
& \statcellgray{213}{}{7}
& \statcellgray{112}{}{5}
\\

Refiner-only
& 1.00$\times$
& 101k
& \statcellgray{40.8}{}{1.1}
& \statcellgray{27.1}{}{0.8}
& \statcellgray{247}{}{7}
& \statcellgray{164}{}{5}
\\

\rowcolor{tablerose!50}
\streamrefine
& 1.00$\times$
& 100k
& \textbf{\ourcellrose{41.6}{1.1}}
& \textbf{\ourcellrose{28.2}{0.9}}
& \textbf{\ourcellrose{250}{7}}
& \textbf{\ourcellrose{169}{5}}
\\

\midrule

\rowcolor{tablegray!70}
\multicolumn{7}{c}{\textit{AutoPET CT$\rightarrow$PET}} \\

Naive Stop
& 1.00$\times$
& 110k
& \statcellgray{35.8}{}{1.2}
& \statcellgray{19.9}{}{0.9}
& \statcellgray{236}{}{8}
& \statcellgray{131}{}{6}
\\

Head-only
& 1.00$\times$
& 104k
& \statcellgray{47.5}{}{1.3}
& \statcellgray{34.1}{}{1.0}
& \statcellgray{239}{}{8}
& \statcellgray{140}{}{6}
\\

Refiner-only
& 1.00$\times$
& 101k
& \statcellgray{44.6}{}{1.2}
& \statcellgray{30.8}{}{0.9}
& \statcellgray{270}{}{8}
& \statcellgray{187}{}{6}
\\

\rowcolor{tablerose!50}
\streamrefine
& 1.00$\times$
& 100k
& \textbf{\ourcellrose{45.4}{1.3}}
& \textbf{\ourcellrose{31.9}{1.0}}
& \textbf{\ourcellrose{272}{8}}
& \textbf{\ourcellrose{191}{6}}
\\

\bottomrule
\end{tabular}
}
\label{tab:training_reach}
\end{table}

\subsection{PIR Agreement with Independent Structural Measures}
\label{app:PIR_validation}

We further examine whether PIR reflects structural changes independently of its use in the stopping target. We perform this validation on three translation tasks across two datasets. For each held-out case, we complete the refinement trajectory to $K_{\max}$ and evaluate PIR error at each refinement state. Following the same downstream evaluation protocol in Sec.~\ref{sec:exp_performance}, we use the same multimodal UNet with the synthesized target and available real modalities to obtain segmentation predictions, which are compared against GT annotations using Dice error ($1-\mathrm{Dice}$) and boundary error (HD95). We then compute Spearman correlations between PIR error and these independent structural measures, both across refinement states and for adjacent-step changes. As shown in Table~\ref{tab:pir_validation}, PIR consistently exhibits moderate positive correlations with both measures across all tasks and evaluation levels. These findings further support the cross-task consistency of PIR as a useful proxy for anatomy-related structural changes during refinement.

\begin{table}[t]
\centering
\setlength{\tabcolsep}{1.5mm}
\renewcommand{\arraystretch}{1.05}
\caption{\textbf{Independent validation of the PIR structural proxy.}
We report Spearman correlations between PIR error and independent segmentation-based structural errors, both across refinement states and for adjacent-step changes. Positive correlations indicate that larger PIR error is associated with greater structural degradation.}
\resizebox{\linewidth}{!}{
\begin{tabular}{l|cc|cc|cc}
\toprule

\multirow{2}{*}{\textbf{Measure}}
&
\multicolumn{2}{c|}{
    \cellcolor{TaskA}
    \textcolor{TaskAText}{
        \textbf{BraTS T2w$\to$T2f}
    }
}
&
\multicolumn{2}{c|}{
    \cellcolor{TaskE}
    \textcolor{TaskEText}{
        \textbf{BraTS T1n$\to$T1c}
    }
}
&
\multicolumn{2}{c}{
    \cellcolor{TaskD}
    \textcolor{TaskDText}{
        \textbf{AutoPET CT$\to$PET}
    }
}
\\

&
\cellcolor{TaskA}
\textcolor{TaskAText}{\shortstack{State-level\\$\rho$}}
&
\cellcolor{TaskA}
\textcolor{TaskAText}{\shortstack{Step-change\\$\rho$}}
&
\cellcolor{TaskE}
\textcolor{TaskEText}{\shortstack{State-level\\$\rho$}}
&
\cellcolor{TaskE}
\textcolor{TaskEText}{\shortstack{Step-change\\$\rho$}}
&
\cellcolor{TaskD}
\textcolor{TaskDText}{\shortstack{State-level\\$\rho$}}
&
\cellcolor{TaskD}
\textcolor{TaskDText}{\shortstack{Step-change\\$\rho$}}
\\

\midrule

\begin{tabular}[c]{@{}l@{}}
Segmentation Dice error\\
$(1-\mathrm{Dice})$
\end{tabular}
& 0.63 & 0.51
& 0.60 & 0.47
& 0.55 & 0.43
\\

Boundary error (HD95)
& 0.68 & 0.54
& 0.64 & 0.51
& 0.60 & 0.48
\\

\bottomrule
\end{tabular}
}
\label{tab:pir_validation}
\end{table}

\subsection{Later-Refinement Analysis Protocol}
\label{app:later_refinement}

We provide additional details of the later-refinement analysis in
Sec.~\ref{sec:exp_phenomenon}, including the compared variants and
evaluation protocol.

\textbf{Training variants.}
We use a shared \emph{full-horizon} warm start and keep the same backbone, optimization settings, and stopping formulation across all variants.

\begin{itemize}

\item \textbf{\emph{Naive}} follows the proposed stop without continuation.

\item \textbf{\emph{Head-only}} uses checked trajectories only for additional benefit-head supervision, whereas \textbf{\emph{Refiner-only}} uses them only to train later refinements.

\item \textbf{\emph{Joint}} (\streamrefine) uses both signals.

\item \textbf{\emph{Full-horizon}} runs every training trajectory to \(K_{\max}\) and serves as a reference.
\end{itemize}

For Head-only, checked states beyond the proposed stop contribute neither paired-refinement nor DMD gradients to the generator.

\textbf{Fixed-depth evaluation.}
All analyses are conducted on BraTS T2w$\rightarrow$T2f.
At evaluation, stopping is disabled and all variants are forced to the same refinement depths on the same held-out cases.
For the shared-prefix analysis, we fix the first two refinement states from \emph{Naive} or \emph{Joint} and compare both refiners on the remaining steps, with final quality evaluated at \(k=4\).

\textbf{Training-progress analysis.}
Starting from the shared warm start, we periodically evaluate forced
\(K_{\max}\)-step quality throughout training.
For Fig.~\ref{fig:mechanism_refine}(c), cumulative later-step refiner
compute counts the actually executed Step-3 and Step-4 states up to
each checkpoint and normalizes them by the corresponding
\emph{full-horizon} budget. The execution frequencies in Table~\ref{tab:training_reach} are averaged over the complete training run. Unless otherwise stated, all variants use the same evaluation subjects, preprocessing, refinement horizon, and generation settings.

\subsection{Stopping Decisions and Hidden Continuation Benefit}
\label{app:stopping}

We provide additional details for the stopping analysis in
Sec.~\ref{sec:exp_mechanism}. All experiments are conducted on
BraTS T2w$\rightarrow$T2f using the same held-out subjects as the
main evaluation.

\textbf{Completed trajectories.}
We freeze the trained refiner and complete every held-out trajectory
to $K_{\max}=4$ offline.
All stopping rules are then applied to the same volume-level states,
so differences reflect stopping decisions rather than different
refinement trajectories. Offline completion is used only for analysis; normal inference still stops when $\widehat B_k^{\mathrm{vol}}\leq0$.

\textbf{Hidden continuation benefit.}
We further quantify how often a proposed early stop still leaves useful
refinement unrealized.
For each method, we record its first proposed stop
$\hat{\tau}<K_{\max}$ and complete the same trajectory offline to
$K_{\max}$ without updating the model.
We define the hidden-positive stop rate as
\begin{equation}
r_{\mathrm{hp}}
=
\Pr\!\left(
B_{\hat{\tau}}^*>0
\mid
\hat{\tau}<K_{\max}
\right),    
\end{equation}
i.e., the fraction of proposed early stops for which further refinement still has positive \emph{hindsight benefit}.
For Fig.~\ref{fig:teaser}(d), we report this quantity for the \emph{Naive Stop} checkpoints.
We additionally compare \emph{Naive Stop} and \streamrefine to measure how much learned stopping reduces such premature decisions.
As reported in Table~\ref{tab:hidden_stop}, compared with \emph{Naive Stop}, \streamrefine substantially reduces the
hidden-positive stop rate under both utilities, from 43.6\% to 23.9\%
for \emph{image-only stopping} and from 36.4\% to 18.9\% for \emph{anatomy-aware stopping}. This indicates that learning from continued trajectories
reduces premature stops where useful refinement still remains.

\begin{table}[t]
\centering
\setlength{\tabcolsep}{3.5mm}
\renewcommand\arraystretch{1.0}
\caption{\textbf{Hidden-positive stop rate on BraTS T2w$\rightarrow$T2f.}
We report the fraction of proposed early stops with positive hindsight
benefit after offline continuation. Lower is better.}
\resizebox{0.65\linewidth}{!}{
\begin{tabular}{lcc}
\toprule
\textbf{Method}
& \textbf{Image-only} $\downarrow$
& \textbf{Anatomy-aware} $\downarrow$ \\
\midrule
Naive Stop      & 43.6\% & 36.4\% \\
\rowcolor{tablerose!50}
\streamrefine   & 23.9\% & 18.9\% \\
\bottomrule
\end{tabular}
}
\label{tab:hidden_stop}
\end{table}

\textbf{Benefit prediction.}
For Fig.~\ref{fig:mechanism_stop}(a), we compare the predicted
volume-level benefit $\widehat B_k^{\mathrm{vol}}$ with the \emph{hindsight benefit} $B_k^{*,\mathrm{vol}}$ for all non-terminal states $k=1,2,3$. Each point corresponds to one volume--step pair from a completed trajectory.

\textbf{Stopping regret.}
For Fig.~\ref{fig:mechanism_stop}(b), all stopping rules are evaluated
on the same completed trajectories using the same image, anatomy,
and computation objective.
Let $j^*$ denote the earliest hindsight-optimal state and $\hat\tau$
the selected stopping step.
We compute stopping regret as the extra objective cost at
$\hat\tau$ relative to $j^*$, and separate it into early stopping
($\hat\tau<j^*$) and late continuation ($\hat\tau>j^*$).
We compare a fixed stop at $K=2$, matched-random stopping, the
\emph{image-only head}, the \emph{anatomy-aware head}, a \emph{full-label head}, and the \emph{hindsight oracle}.
The \emph{full-label head} uses the same frozen refiner and head
architecture, but is trained with complete benefit labels obtained by
running every training trajectory to $K_{\max}$.
It is evaluated on the same completed held-out trajectories and serves
as a reference for complete stopping supervision.
\emph{Matched-random stopping} randomly permutes the learned stopping steps across subjects, preserving the stopping-step distribution and thus the same average computation.

\textbf{Anatomy-aware stopping.}
For Fig.~\ref{fig:mechanism_stop}(c), we first compare the stopping
steps selected by the \emph{image-only} and \emph{anatomy-aware} heads over all 254 subjects. They differ for 56 cases.
We then evaluate downstream Dice, PSNR, and average refinement steps
only on this different-stop subset, using the same downstream
evaluation protocol as in Sec.~\ref{sec:exp_performance}.
For the qualitative examples in Fig.~\ref{fig:qualitative_stop},
states beyond the selected stop are generated offline only to inspect
the consequence of further refinement.

\subsection{Qualitative Analysis of Later-Refinement Learning}
\label{app:qualitative_refine}

\begin{figure*}[t]
\centering
\includegraphics[width=1.00\linewidth]{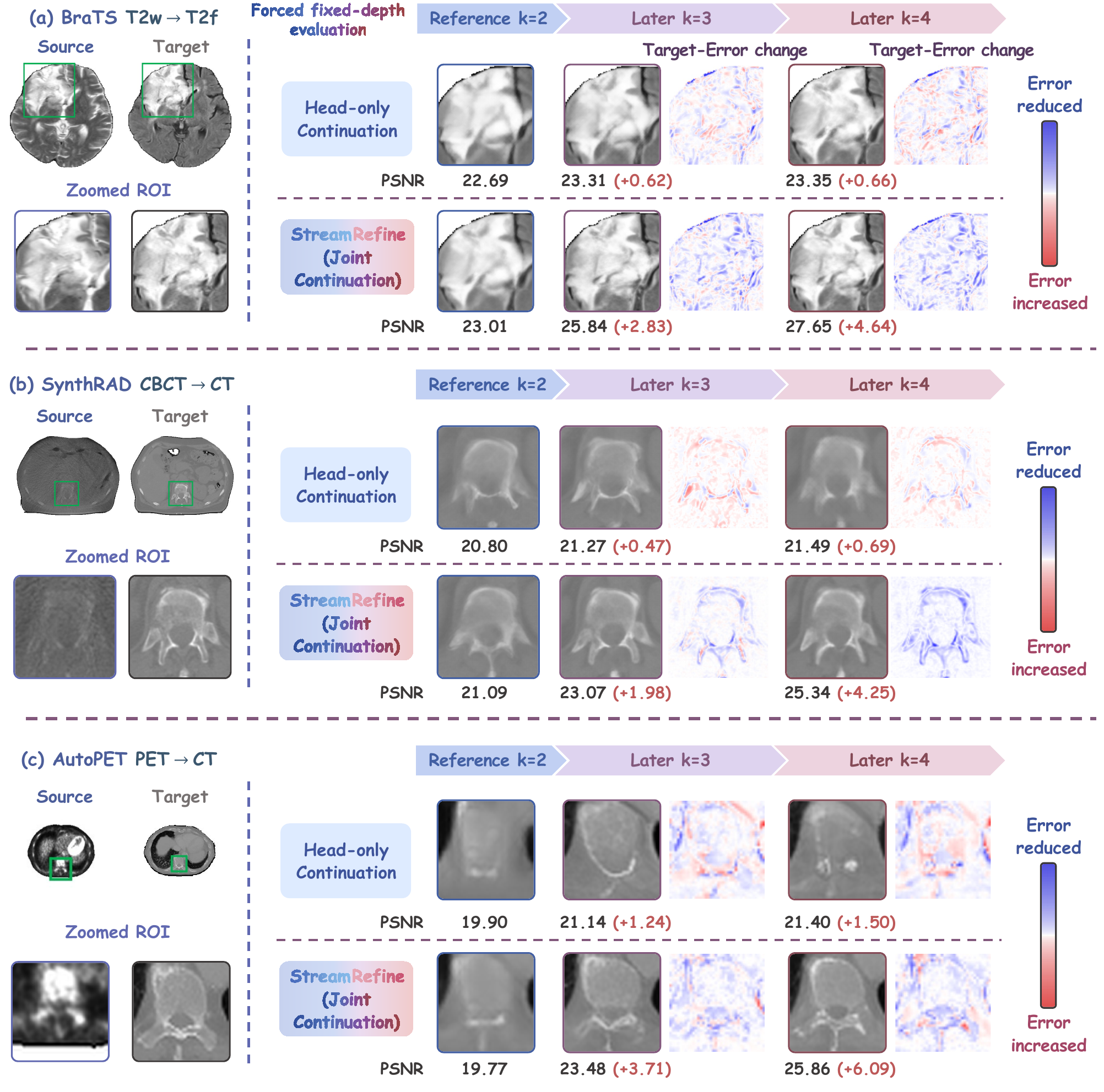}
\caption{\textbf{Qualitative analysis of later-refinement learning across datasets.} 
With stopping disabled, \emph{Head-only continuation} yields limited later-step corrections, whereas \streamrefine produces larger PSNR gains and stronger target-error reduction. Target-error change is measured relative to the \(k=2\) reference state, with blue indicating reduced error and red indicating increased error.}
\label{fig:qualitative_refine}
\end{figure*}

Across examples from all three datasets in Fig.~\ref{fig:qualitative_refine}, \streamrefine makes more useful later-step corrections than \emph{Head-only} continuation, with larger PSNR gains and stronger target-error reduction. This qualitatively supports the role of continuation in training otherwise skipped later refinements.

\subsection{Analysis of Sliding-Window Stopping and Aggregation}
\label{app:exp_sliding_window}

We examine how window-level benefit aggregation affects stopping decisions
and whether independent-window stopping provides a useful alternative. We evaluate BraTS T2w$\to$T2f and AutoPET CT$\to$PET using frozen \streamrefine checkpoints, $K_{\max}=4$, and the default
$192\times192\times96$ sliding windows with 25\% overlap.

\textbf{Aggregation gap and stopping disagreement.}
We complete synchronized refinement trajectories offline and compare two hindsight benefits using the normalized window weights $\alpha_w$ and net benefits $g_{k,w,j}$ defined in Appendix~\ref{app:volume_stopping_interpretation}:
\begin{equation}
\begin{aligned}
B_k^{\mathrm{local}}
&= \sum_w \alpha_w
   \max_{k<j\leq K_{\max}} g_{k,w,j}, \\
B_k^{\mathrm{shared}}
&= \max_{k<j\leq K_{\max}}
   \sum_w \alpha_w g_{k,w,j}, \\
\Delta_k
&= B_k^{\mathrm{local}}-B_k^{\mathrm{shared}} \geq 0.
\end{aligned}
\label{eq:sliding_window_gap}
\end{equation}
We report the mean and 90th percentile of $\Delta_k$ over non-terminal volume--step pairs. Decision disagreement compares the continue/stop decisions at these states, whereas stopping-depth disagreement compares the first non-positive stopping steps, with forced termination at $K_{\max}$. All rules are evaluated on the same trajectories.

As shown in Table~\ref{tab:aggregation_gap}, the aggregation gaps are relatively small, with local-max and shared-depth stopping selecting different depths in at most 10\% of volumes. The learned policy shows moderately higher disagreement, which also reflects benefit-prediction errors. Since $\Delta_k\geq0$, aggregating local maxima may favor additional continuation, while the shared-depth reference isolates this approximation rather than the exact fused-volume utility.

\textbf{Independent-window stopping with cached states.}
Using the same checkpoints, we execute a separate inference rollout in which each window stops when its predicted benefit becomes non-positive. Its final latent prediction is cached and reused, while active windows continue refinement. At each step, updated and cached predictions are combined using the same Gaussian blending, and the fused state supplies the history for subsequent refinement. 

As shown in Table~\ref{tab:independent_stopping}, independent stopping reduces window refinement steps by approximately 11\% with modest latency savings. However, synchronized stopping achieves slightly better reconstruction quality, downstream Dice, and overlap consistency. This suggests that synchronized stopping provides a favorable quality--consistency trade-off, while independent stopping offers additional computational savings.

\begin{table}[t]
\centering
\setlength{\tabcolsep}{1.0mm}
\renewcommand{\arraystretch}{1.05}
\caption{\textbf{Analysis of sliding-window aggregation gaps and stopping disagreements.}
Mean Gap and P90 Gap quantify the difference between aggregated local maxima and the shared-depth hindsight benefit.
Decision Dis. measures the fraction of volume-step decisions that disagree, while Stop Dis. reports the percentage of volumes with different final stopping depths. }

\resizebox{\linewidth}{!}{
\begin{tabular}{l|cccc|cccc}
\toprule

\multirow{2}{*}{\textbf{Comparison}}
&
\multicolumn{4}{c|}{
    \cellcolor{TaskA}
    \textcolor{TaskAText}{
        \textbf{BraTS T2w$\to$T2f}
    }
}
&
\multicolumn{4}{c}{
    \cellcolor{TaskD}
    \textcolor{TaskDText}{
        \textbf{AutoPET CT$\to$PET}
    }
}
\\

&
\cellcolor{TaskA}
\textcolor{TaskAText}{
    \shortstack{Mean\\Gap$\downarrow$}
}
&
\cellcolor{TaskA}
\textcolor{TaskAText}{
    \shortstack{P90\\Gap$\downarrow$}
}
&
\cellcolor{TaskA}
\textcolor{TaskAText}{
    \shortstack{Decision\\Dis. (\%)$\downarrow$}
}
&
\cellcolor{TaskA}
\textcolor{TaskAText}{
    \shortstack{Stop\\Dis. (\%)$\downarrow$}
}
&
\cellcolor{TaskD}
\textcolor{TaskDText}{
    \shortstack{Mean\\Gap$\downarrow$}
}
&
\cellcolor{TaskD}
\textcolor{TaskDText}{
    \shortstack{P90\\Gap$\downarrow$}
}
&
\cellcolor{TaskD}
\textcolor{TaskDText}{
    \shortstack{Decision\\Dis. (\%)$\downarrow$}
}
&
\cellcolor{TaskD}
\textcolor{TaskDText}{
    \shortstack{Stop\\Dis. (\%)$\downarrow$}
}
\\

\midrule

Local-max vs. Shared-depth
& 0.020
& 0.074
& 5.3
& 7.0
& 0.034
& 0.095
& 7.0
& 10.0
\\

\rowcolor{tablerose!50}
\textbf{\streamrefine} vs. Shared-depth
& --
& --
& 13.3
& 15.0
& --
& --
& 15.7
& 18.0
\\

\bottomrule
\end{tabular}
}
\label{tab:aggregation_gap}
\end{table}

\begin{table}[t]
\centering
\setlength{\tabcolsep}{1.0mm}
\renewcommand{\arraystretch}{1.05}
\caption{\textbf{Comparison of synchronized and independent-window stopping.}
Independent stopping freezes and reuses stopped window states while continuing refinement in active windows.
Avg. W-Steps denotes the average number of refinement steps per window. Overlap MAE measures prediction disagreement in overlapping regions before blending, and Latency reports whole-volume inference time. Both strategies use the same trained model without additional training.}

\resizebox{\linewidth}{!}{
\begin{tabular}{l|cccccc|cccccc}
\toprule

\multirow{2}{*}{\textbf{Stopping Strategy}}
&
\multicolumn{6}{c|}{
    \cellcolor{TaskA}
    \textcolor{TaskAText}{
        \textbf{BraTS T2w$\to$T2f}
    }
}
&
\multicolumn{6}{c}{
    \cellcolor{TaskD}
    \textcolor{TaskDText}{
        \textbf{AutoPET CT$\to$PET}
    }
}
\\

&
\cellcolor{TaskA}
\textcolor{TaskAText}{PSNR$\uparrow$}
&
\cellcolor{TaskA}
\textcolor{TaskAText}{
    \shortstack{ROI\\PSNR$\uparrow$}
}
&
\cellcolor{TaskA}
\textcolor{TaskAText}{Dice$\uparrow$}
&
\cellcolor{TaskA}
\textcolor{TaskAText}{
    \shortstack{Avg.\\W-Steps$\downarrow$}
}
&
\cellcolor{TaskA}
\textcolor{TaskAText}{
    \shortstack{Overlap\\MAE$\downarrow$}
}
&
\cellcolor{TaskA}
\textcolor{TaskAText}{
    \shortstack{Latency\\(s)$\downarrow$}
}
&
\cellcolor{TaskD}
\textcolor{TaskDText}{PSNR$\uparrow$}
&
\cellcolor{TaskD}
\textcolor{TaskDText}{
    \shortstack{ROI\\PSNR$\uparrow$}
}
&
\cellcolor{TaskD}
\textcolor{TaskDText}{Dice$\uparrow$}
&
\cellcolor{TaskD}
\textcolor{TaskDText}{
    \shortstack{Avg.\\W-Steps$\downarrow$}
}
&
\cellcolor{TaskD}
\textcolor{TaskDText}{
    \shortstack{Overlap\\MAE$\downarrow$}
}
&
\cellcolor{TaskD}
\textcolor{TaskDText}{
    \shortstack{Latency\\(s)$\downarrow$}
}
\\

\midrule

Independent + Cached States
& 21.60
& 18.30
& 0.763
& \textbf{1.89}
& 0.029
& \textbf{19.7}
& 27.57
& 17.75
& 0.574
& \textbf{2.29}
& 0.038
& \textbf{31.5}
\\

\rowcolor{tablerose!50}
\textbf{\streamrefine} (Synchronized)
& \textbf{21.68}
& \textbf{18.37}
& \textbf{0.768}
& 2.13
& \textbf{0.027}
& 20.8
& \textbf{27.65}
& \textbf{17.82}
& \textbf{0.580}
& 2.57
& \textbf{0.032}
& 33.8
\\

\bottomrule
\end{tabular}
}
\label{tab:independent_stopping}
\end{table}


\subsection{Computational Efficiency Analysis}
\label{app:exp_efficiency}

\textbf{Measurement Setup.}
We evaluate computational efficiency on BraTS 2024 using a single
NVIDIA RTX 5090 GPU with the same precision and implementation settings as the main experiments. Training time is averaged over 200 updates after 20 warm-up iterations, and GPU hours are estimated over 100k updates. Forward FLOPs measure the computation of a fixed model forward and are therefore unchanged by $\epsilon$; differences in executed continuation states are reflected by wall-clock time.

\textbf{Wall-clock Cost of Training.}
Table~\ref{tab:efficiency_training} shows that occasional continuation
adds only modest overhead over training without continuation, increasing time per update from 1.04 to 1.15 seconds.
In contrast, full continuation requires 1.76 seconds per update.
\streamrefine therefore uses only $0.65\times$ the wall-clock cost of full continuation, reducing the estimated 100k-update training cost from 48.89 to 31.94 GPU hours.

\textbf{Inference Cost.}
Table~\ref{tab:efficiency_inference} further demonstrates the practical inference savings from adaptive stopping.
\streamrefine reduces the average refinement depth from 4.00 to 2.13
steps and latency from 31.2 to 20.8 seconds compared with \emph{Fixed-$K$ Refine}, while improving PSNR and downstream Dice.
Peak GPU memory remains unchanged at 12.7 GB across the three settings.

\begin{table}[t]
\centering
\setlength{\tabcolsep}{2.5mm}
\renewcommand{\arraystretch}{1.00}
\caption{\textbf{Training efficiency on BraTS 2024.}
We report forward FLOPs, per-update training time, and estimated GPU hours.
Time/Update is averaged over 200 updates after 20 warm-up iterations, with Relative Time normalized to full continuation and GPU hours estimated over 100k updates.}

\resizebox{0.90\linewidth}{!}{
\begin{tabular}{lccccc}
\toprule
\textbf{Training Setting}
& \shortstack{\textbf{Per-forward FLOPs}\\(G)$\downarrow$}
& \shortstack{\textbf{Time/Update}\\(s)$\downarrow$}
& \shortstack{\textbf{Relative}\\\textbf{Time}$\downarrow$}
& \shortstack{\textbf{GPU h}\\$\downarrow$}
\\
\midrule

No continuation ($\epsilon=0$)
& 1734.8 & \textbf{1.04} & $\boldsymbol{0.59\times}$ & \textbf{28.89} \\

Full continuation ($\epsilon=1$)
& 1734.8 & 1.76 & $1.00\times$ & 48.89 \\

\rowcolor{tablerose!50}
\streamrefine\ ($\epsilon=0.15$)
& 1734.8 & 1.15 & $0.65\times$ & 31.94 \\

\bottomrule
\end{tabular}
}
\label{tab:efficiency_training}
\end{table}

\begin{table}[t]
\centering
\setlength{\tabcolsep}{2.0mm}
\renewcommand{\arraystretch}{1.00}
\caption{\textbf{Whole-volume inference efficiency on BraTS 2024.}
We report inference cost and performance on T2w$\rightarrow$T2f.}

\resizebox{0.85\linewidth}{!}{
\begin{tabular}{lccc|cc@{}}
\toprule

& \multicolumn{3}{c|}{\textbf{Inference Cost}}
& \multicolumn{2}{>{\columncolor{TaskA}}c@{}}{
  \textcolor{TaskAText}{\textbf{BraTS T2w$\to$T2f}}
}
\\
\cmidrule(lr){2-4}
\cmidrule(lr){5-6}

\textbf{Method}
& \shortstack{\textbf{Avg. Refine}\\\textbf{Steps}$\downarrow$}
& \shortstack{\textbf{Latency}\\(s/vol)$\downarrow$}
& \shortstack{\textbf{Peak VRAM}\\(GB)$\downarrow$}

& \multicolumn{1}{|>{\columncolor{TaskA}}c}{
    \raisebox{0.70ex}[0pt][0pt]{
        \textcolor{TaskAText}{\textbf{PSNR}$\uparrow$}
    }
  }

& \multicolumn{1}{>{\columncolor{TaskA}}c@{}}{
    \raisebox{0.70ex}[0pt][0pt]{
        \textcolor{TaskAText}{\textbf{Dice}$\uparrow$}
    }
  }
\\
\midrule

Fixed-K Refine ($K=4$)
& 4.00
& 31.2
& 12.7
& 21.41
& 0.763
\\

Post-hoc Stop
& 2.50
& 24.1
& 12.7
& 21.52
& 0.760
\\

\rowcolor{tablerose!50}
\streamrefine
& \textbf{2.13}
& \textbf{20.8}
& 12.7
& \textbf{21.68}
& \textbf{0.768}
\\

\bottomrule
\end{tabular}
}
\label{tab:efficiency_inference}
\end{table}

\section{Discussion and Limitations}
\label{app:discussion}

\streamrefine learns case-dependent stopping for iterative 3D medical image translation by occasionally continuing beyond proposed stops, allowing the same trajectories to improve later refinements and supervise stopping decisions. While our experiments demonstrate consistent quality--efficiency gains, several limitations remain.

\textbf{Experimental scale.}
All experiments are conducted on a single GPU with moderate-sized models. Although this setting allows us to evaluate \streamrefine across multiple datasets, tasks, and analysis protocols under practical compute budgets, we have not yet studied its behavior with substantially larger backbones, longer training schedules, or multi-GPU training. Evaluating whether the benefits of adaptive stopping and \emph{Continue-to-Check} persist at larger scales is an important direction for future work.

\textbf{Maximum refinement horizon.}
We use $K_{\max}=4$ in the main experiments.
Extending the horizon to 6 and 8 on two BraTS translation tasks yields only modest and task-dependent performance changes.
At $K_{\max}=8$, 82.7\% of T2w$\rightarrow$T2f cases and 74.0\% of T1n$\rightarrow$T1c cases still stop within four steps, suggesting that $K_{\max}=4$ is a practical default but remains restrictive for a subset of cases (Appendix~\ref{app:exp_ablation}).
Longer or dynamically expandable horizons may therefore be useful for tasks with greater refinement needs.

\textbf{Generalization of the PIR structural proxy.}
PIR is a lightweight proxy used only to construct the \emph{anatomy-aware stopping} target. As shown in Appendix~\ref{app:PIR_validation}, PIR exhibits moderate positive correlations with independent segmentation-based structural measures across three translation tasks from two datasets, at both state and step-change levels. Nevertheless, its reliability across broader modalities, anatomical regions, and structural measures remains to be explored.

\textbf{Modest gains and their interpretation.}
Although improvements over matched internal baselines are modest and not uniform across all metrics, \streamrefine achieves a favorable balance among translation fidelity, anatomy-related performance, and inference efficiency (Tables~\ref{tab:brats24}-\ref{tab:brats24_anatomy} and Fig.~\ref{fig:quality_efficiency}). Further analyses in Secs.~\ref{sec:exp_phenomenon}-\ref{sec:exp_mechanism} explain how later-step supervision and adaptive stopping contribute to these gains, supporting the value of the proposed mechanism within the evaluated settings.

\textbf{Paired-data Dependence.} 
\streamrefine currently requires paired source-target data to supervise refinement and construct stopping targets, including the PIR-based structural proxy. This follows the common supervised setting in medical image translation~\citep{10444695, 10944137, ARSLAN2025103747, 11197215, Wu_2026_CVPR, 11322583}. However, extending CtC to weakly paired or unpaired settings would require alternative supervision for continuation benefit and anatomical consistency. We consider this a promising direction for future work.

\end{document}